\documentclass{article}

\usepackage[utf8]{inputenc}
\usepackage[T1]{fontenc}
\usepackage{PRIMEarxiv}
\usepackage{authblk}
\usepackage{amsmath, amssymb, amsfonts, bm}
\usepackage{amsthm}
\usepackage{enumitem} 
\usepackage{graphicx}
\usepackage[section]{placeins}
\usepackage{flafter}
\usepackage{subcaption}
\usepackage{booktabs}
\usepackage{multirow}
\usepackage{longtable}
\usepackage{amsmath, amssymb, amsthm}
\IfFileExists{tablefootnote.sty}{\usepackage{tablefootnote}}{}

\usepackage{tabularx}
\usepackage{colortbl}
\usepackage{adjustbox}
\usepackage{siunitx}
\usepackage{xcolor}
\usepackage{algorithm}
\usepackage[hyperfootnotes=false]{hyperref}
\usepackage{algorithmicx}
\usepackage{algpseudocode}
\usepackage{mathrsfs}
\usepackage{xcolor}
\usepackage{textcomp}
\IfFileExists{comment.sty}{\usepackage{comment}}{}
\usepackage{url}
\usepackage[numbers,sort&compress]{natbib}
\IfFileExists{tcolorbox.sty}{\usepackage{tcolorbox}}{}
\usepackage{fancyhdr}
\usepackage{microtype}
\IfFileExists{appendix.sty}{\usepackage[title]{appendix}}{}
\usepackage{setspace}
\usepackage[left]{lineno}
\usepackage{geometry}
\usepackage[dvipsnames]{xcolor}         
\usepackage{hyperref}
\usepackage{threeparttable}
\usepackage{booktabs}
\usepackage{pifont}                 

\IfFileExists{xurl.sty}{\usepackage{xurl}}{}             
\usepackage{hyperref}         
\hypersetup{
  breaklinks=true,            
  colorlinks=true,            
  urlcolor=blue               
}

\hypersetup{
  colorlinks=true,                      
  citecolor=Blue,                       
  linkcolor=Blue,                       
  urlcolor=Blue                         
}
\microtypecontext{spacing=nonfrench}

\IfFileExists{tcolorbox.sty}{%
  \newenvironment{abstractpanel}{\noindent\begin{tcolorbox}[colback=blue!10!white, colframe=blue!50!black, left=0mm, right=0mm]}{\end{tcolorbox}}%
}{\newenvironment{abstractpanel}{}{}}  
\usepackage{ragged2e}
\usepackage{makecell}
\newcolumntype{Y}{>{\RaggedRight\arraybackslash}X}
\newcolumntype{L}[1]{>{\RaggedRight\arraybackslash}p{#1}}
\newcommand{\yes}{\ensuremath{\checkmark}}
\newcommand{\no}{\ensuremath{\times}}
\newcommand{\dep}{\ensuremath{\checkmark^{\dagger}}}
\newcommand{\vddin}{\texttt{VDD\_IN}}

\graphicspath{{figures/}{../}{../figures/}}

\makeatletter
\newcommand{\fulllabelshim}[2]{\@namedef{r@#1}{{#2}{}{}{}{}}}
\makeatother
\fulllabelshim{subsec:closing_the_gap}{Supplementary Information}
\fulllabelshim{subsec:operation_class_profiling}{Supplementary Information}
\fulllabelshim{sec:deployment_results}{2.1 of the main text}
\fulllabelshim{sec:backend_reachability}{2.4 of the main text}
\fulllabelshim{subsec:closing_the_gap}{2.4 of the main text}
\fulllabelshim{sec:precision_portability}{2.2 of the main text}
\fulllabelshim{subsec:precision_executability}{2.2 of the main text}
\fulllabelshim{sec:telemetry_frontier}{2.1 of the main text}
\fulllabelshim{subsec:jetson_telemetry}{2.1 of the main text}
\fulllabelshim{subsec:deployment_frontiers}{2.1 of the main text}
\fulllabelshim{sec:profiling_runtime_diagnosis}{2.3 of the main text}
\fulllabelshim{subsec:operation_class_profiling}{Methods of the main text}
\usepackage{float}
\usepackage{placeins}
\usepackage{pdflscape}

\newif\ifdraftnotes \draftnotesfalse
\providecommand{\todo}[1]{}
\providecommand{\placeholder}[1]{}
\providecommand{\placeholderfigure}[3]{}

\title{Checkpoint accuracy is insufficient for deployable AI virtual sensing}
\author[1]{Jason Yoo}
\author[1]{William Howes}
\author[4]{Subhankar Sarkar}
\author[1]{Kazuma Kobayashi}
\author[3]{Shailesh Garg}
\author[1,3,4]{Souvik Chakraborty}
\author[1,2]{Syed Bahauddin Alam\textsuperscript{*}}
\affil[1]{Grainger College of Engineering, Nuclear, Plasma \& Radiological Engineering Department, University of Illinois Urbana-Champaign, Urbana, IL, USA}
\affil[2]{National Center for Supercomputing Applications, Urbana, IL, USA}
\affil[3]{Department of Applied Mechanics, Indian Institute of Technology Delhi, New Delhi, India}
\affil[4]{Yardi School of Artificial Intelligence, Indian Institute of Technology Delhi, New Delhi, India}
\affil[*]{Corresponding author: \href{mailto:alams@illinois.edu}{alams@illinois.edu}}

\usepackage{flafter}
\begin{document}
\clearpage
\setcounter{page}{1}
\maketitle
\pagestyle{fancy}

\begin{abstract}
\begin{abstractpanel}
Neural-operator virtual sensors reconstruct fields where instrumentation is sparse or inaccessible, but predictive accuracy is reported at checkpoint level whereas deployment is realized through an execution path. Holding learned weights fixed, we vary precision, backend and runtime configuration across four operator families on an NVIDIA Jetson Orin Nano and a heat-exchanger virtual sensor. At a Darcy workload, the lowest-power path consumes four times the energy per field of a faster path. Half precision reduces cost for some paths, blocks others, and can return partly non-finite fields without an exception. Only one family completes the unmodified ONNX-to-TensorRT route. One allocator setting moves the heat-exchanger sensor from $61$ to $286$--$408$~ms. An exact real-valued Fourier reformulation preserves the learned mapping, opens a previously inaccessible compiled path and runs $1.23\times$ faster than TorchScript. Deployability must therefore be established for the runtime path, not inferred from checkpoint accuracy alone.
\end{abstractpanel}
\end{abstract}

\section{Introduction}
\label{sec:introduction}

Monitoring an energy system requires knowledge of its physical state, but the quantities that determine that state, the temperature, pressure, velocity and stress distributed through a component, often lie where sensors cannot be placed. In nuclear systems the constraint is acute: geometry, radiation, temperature, pressure, cabling and maintenance access limit instrumentation, so an installed monitoring system observes a sparse sample of the fields that govern its operating margins. Virtual sensing addresses this gap by estimating unmeasured states from accessible measurements and operating conditions~\cite{glaessgen2012digitaltwin,tao2019digitaltwin,kobayashi2024digitaltwin,hossain2025virtualsensing}. For spatially distributed systems the consequential task is sparse-to-field reconstruction. Neural operators, which learn mappings between function spaces~\cite{kovachki2021neuraloperator,li2021fno,lu2021deeponet,azizzadenesheli2024neuraloperators}, now support it: MIMONet reconstructs coupled fields from heterogeneous observations~\cite{kobayashi2024virtualsensing}, and VIRSO extends operator virtual sensing to an irregular engineering geometry~\cite{howes2026virso}.

That progress addresses an information-recovery question: whether inaccessible state information can be inferred from what can be measured. It leaves open a separate deployment question: whether the reconstructed field can be delivered at the asset, on each request, within the response-time, energy, memory and numerical constraints of the local platform. Edge execution reduces dependence on remote infrastructure and data transfer~\cite{shi2016edge,satyanarayanan2017edge} but moves the computational burden onto a constrained device beside the process, and in nuclear-equipment condition monitoring this makes the inference engine part of the sensing chain~\cite{alrashdan2024deployment}. The two questions are evaluated on different objects. Field-reconstruction capability is evaluated for a trained checkpoint through held-out predictive error. Deployability is a property of the computation that realizes the checkpoint on a target: the request specification, numerical precision, execution backend, software-runtime configuration and hardware jointly determine which kernels run, which compilers accept the graph, how much memory is allocated, how long each request takes and whether every value of the returned field is finite. The same weights admit many such computations.

Recent work provides methods for efficient field reconstruction, sensor placement and hardware-aware model design. Sparse-field reconstruction models reduce the computational burden of recovering a field from limited observations~\cite{santos2023senseiver}, while differentiable sensing frameworks jointly optimize reconstruction and sensor placement~\cite{liu2025fieldreconstruction}. Hardware-aware quantization shows that latency and resource cost can be optimized when the target edge device enters the model-design problem explicitly~\cite{coelho2021quantization}. In parallel, neural-operator research has clarified the function-space principles required for discretization-consistent learned mappings~\cite{berner2026principled} and has extended local operators beyond forward surrogates to system-level numerical analysis~\cite{fabiani2026local}. Building on these methods, we examine a post-training question: once the learned mapping is fixed, which properties of the deployed sensor are determined by that mapping, and which emerge only from the runtime path that realizes it? A field model can complete a call yet return a partly non-finite field, and different realizations of the same learned mapping can invoke different kernels, libraries and compiler paths. We test the checkpoint-level assumptions in Table~\ref{tab:assumptions} through fixed-checkpoint and matched-workload comparisons.

\begin{table}[!htbp]
\centering
\caption{Deployment assumptions tested by fixed- or matched-checkpoint comparisons. Each row states a proxy that could be used to select a runtime path and the measured outcome that shows where that proxy is insufficient.}
\label{tab:assumptions}
\small
\setlength{\tabcolsep}{4pt}
\renewcommand{\arraystretch}{1.18}
\begin{tabularx}{\linewidth}{@{}p{0.22\linewidth}p{0.15\linewidth}Yl@{}}
\toprule
\textbf{Assumption} & \textbf{Held fixed} & \textbf{Measured outcome} & \textbf{\S} \\
\midrule
Fewer parameters imply lower latency & Workload, backend &
At Burgers $r=2048$ under eager execution, checkpoints with $234$--$242$k tensor entries span $4.8$--$48.1$~ms, a tenfold spread & \ref{sec:inversion} \\
The lowest-power path is also the lowest-energy path & Workload &
At Darcy $141^2$ the lowest module power, $9.49$~W, coincides with $4.0$ times the energy per field of a path drawing $21.53$~W & \ref{sec:inversion} \\
Reduced precision lowers cost & Checkpoint &
Native FP16 lowers DeepONet latency $2.9$-fold and energy $3.1$-fold; no FNO checkpoint--backend pair ($0$ of $54$) executes any half-precision policy; autocast raises the heat-exchanger sensor's energy per field & \ref{sec:precision} \\
Successful execution returns a finite decoded field & Checkpoint, request bank &
WNO FP16 autocast returns without error at every tested Darcy resolution; in the illustrated case $9$--$37\%$ of the field is non-finite across eight inputs & \ref{sec:precision} \\
A validated checkpoint can traverse a standard inference-compiler route without an implementation-specific intervention & Learned weights &
One of four families completes the unmodified ONNX-to-TensorRT route; the others stop at export, a reference library and engine build, and random-weight models of the same shapes stop at the same points & \ref{sec:reach} \\
Runtime configuration is a secondary detail & Checkpoint, task, request bank, protocol &
One allocator setting moves the heat-exchanger sensor from $61$ to $286$--$408$~ms, across an illustrative $100$~ms update budget & \ref{sec:application} \\
\bottomrule
\end{tabularx}
\end{table}

We evaluate four neural-operator families, Fourier (FNO)~\cite{li2021fno}, branch--trunk (DeepONet)~\cite{lu2021deeponet}, wavelet (WNO)~\cite{tripura2023wno} and graph-spectral (Sp$^2$GNO)~\cite{sarkar2025sp2gno}, on an NVIDIA Jetson Orin Nano as the near-asset target, with a GH200 system as a server reference. Burgers and Darcy workloads provide controlled variation of model scale, field resolution and precision. VIRSO supplies an energy-system sensing application: coupled pressure and velocity reconstruction over a $3{,}977$-node heat-exchanger mesh~\cite{howes2026virso}. The models are trained on simulation data; timing, power and memory are measured on physical hardware.

Fixed-checkpoint interventions measure how precision, backend and runtime configuration change numerical admission and cost. Random-weight probes reproduce the observed backend boundaries, while a real-valued Fourier reformulation makes the same learned mapping compilable. Together, these comparisons establish the runtime path as the object of deployment evaluation.

\setcounter{section}{1}
\section{Results}

An accurate virtual-sensing checkpoint does not by itself define a deployable sensing system. We therefore evaluate the complete runtime path
\[
\mathcal{R}
=
\left(
\mathcal{G}_{\theta},
q,
p,
b,
s,
h
\right),
\]
where $\mathcal{G}_{\theta}$ is the retained learned mapping, $q$ is the request specification, $p$ the numerical precision, $b$ the execution backend, $s$ the software-runtime configuration and $h$ the hardware target. A path enters the deployment cost comparison only after it completes execution and returns finite decoded fields on the admission request bank. Difference from a declared FP32 reference is recorded separately, without a threshold (Methods).

Short-run timing summarizes $100$ forward passes; sustained measurements cover $120$~s of continuous inference. Both use preloaded inputs and three repetitions, with measurement boundaries given in Methods.

\FloatBarrier
\subsection{Model-Level Proxies Do Not Specify Deployment Cost}
\label{sec:inversion}
\label{sec:telemetry}

We first test whether simple deployment proxies identify the measured low-cost path. Low operating power does not imply low energy per completed field. At Darcy $141^2$, WNO draws $9.49$\,W, compared with $19.68$--$21.53$\,W for the other families (Table~\ref{tab:operating_envelope}), but its sustained latency is $70.199$\,ms and its energy is $0.668$\,J per inference. FNO draws more than twice the module power yet returns the field sufficiently faster to use $0.167$\,J per inference, approximately one quarter of WNO's energy. Energy per field therefore depends on both module power and achieved throughput. Table~\ref{tab:operating_envelope} places these operating points beside the errors of the selected checkpoints.

\begin{figure}[!htbp]
\centering
\includegraphics[width=\linewidth]{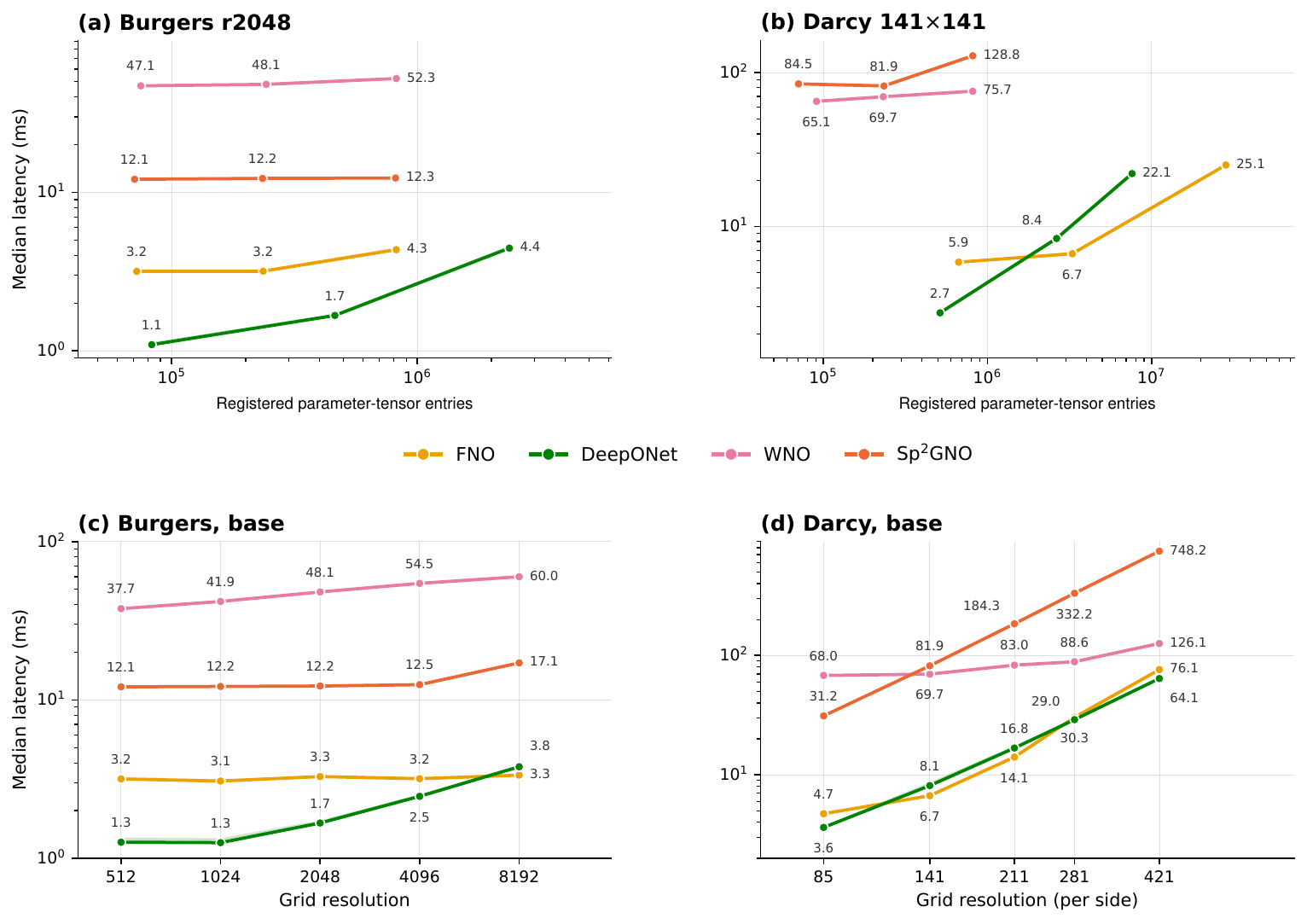}
\caption{\textbf{Model scale and spatial resolution shape the cost of field inference.} \textbf{a},\textbf{b}, Model-scale sweeps at fixed Burgers and Darcy resolutions. \textbf{c},\textbf{d}, Resolution sweeps of base configurations. Values are short-run median latencies averaged over $R=3$ repetitions. FNO and DeepONet use TorchScript, and WNO and Sp$^2$GNO use eager execution. Parameter axes count tensor entries; a complex entry contains two real components. Resolution-specific checkpoints and their predictive errors are reported separately.}
\label{fig:deployment_overview}
\end{figure}

\begin{table}[!htbp]
\centering
\begin{threeparttable}
\caption{Predictive error and operating conditions of the base Darcy $141^2$ checkpoints on Jetson.}
\label{tab:operating_envelope}
\small
\setlength{\tabcolsep}{5pt}
\begin{tabular}{@{}lrrrrrr@{}}
\toprule
Family & \makecell{Held-out\\relative $L_2$} & \makecell{Latency\\(ms)} & \makecell{Power\\(W)} & \makecell{Energy\\(J/field)} & \makecell{Peak CUDA\\(MiB)} & \makecell{Largest field\\under $100$ ms} \\
\midrule
FNO & $1.6\times10^{-2}$ & 7.599 & 21.53 & 0.167 & 50.60 & $421^2$ \\
DeepONet & $7.1\times10^{-2}$ & 8.450 & 21.46 & 0.190 & 59.80 & $421^2$ \\
WNO & $5.2\times10^{-2}$ & 70.199 & 9.49 & 0.668 & 29.43 & $281^2$ \\
Sp$^2$GNO & $9.7\times10^{-3}$ & 82.346 & 19.68 & 1.624 & 229.20 & $141^2$ \\
\bottomrule
\end{tabular}
\begin{tablenotes}[flushleft]\footnotesize
\item FP32, $R=3$. FNO and DeepONet use TorchScript, WNO and Sp$^2$GNO eager. Latency, module power and energy are sustained. CUDA allocation and field limits use short-run measurements. Errors use the first $200$ Darcy test samples with family-specific preprocessing. Resolution rungs have separate checkpoints.
\end{tablenotes}
\end{threeparttable}
\end{table}

Spatial resolution changes which tested configuration fits a response budget (Fig.~\ref{fig:deployment_overview}d). Under an illustrative $100$\,ms inference budget, FNO and DeepONet reach the largest tested Darcy field, $421^2$. WNO remains within the budget through $281^2$, and Sp$^2$GNO through $141^2$. These are resolution-specific checkpoints with separately reported errors. The DeepONet ladder also increases sensor dimension and model capacity.

Checkpoint size alone does not explain the measured response times (Fig.~\ref{fig:deployment_overview}a,b). On Burgers, three base checkpoints have similar reported tensor-entry counts but span $3.2$--$48.1$\,ms under their reported backends. Restricting those three to eager execution gives $4.8$--$48.1$\,ms, retaining a $10.0\times$ spread. Across all four families, including DeepONet, the eager spread is $19.2\times$. At Darcy $141^2$, the two smallest checkpoints are the two slowest in the selected PyTorch paths.

Memory adds a separate constraint. At Darcy $421^2$, the graph path allocates $1{,}954.36$\,MiB of CUDA tensors and reaches $5{,}308$\,MB of system RAM in a separate measurement window. All tested rungs complete without an out-of-memory failure. Latency determines the observed boundary under the illustrative budget, while the memory records quantify the additional demand on the device.

\FloatBarrier
\subsection{Reduced Precision Can Lower Cost or Return Non-Finite Fields}
\label{sec:precision}

\begin{figure}[!htbp]
\centering
\includegraphics[width=\linewidth]{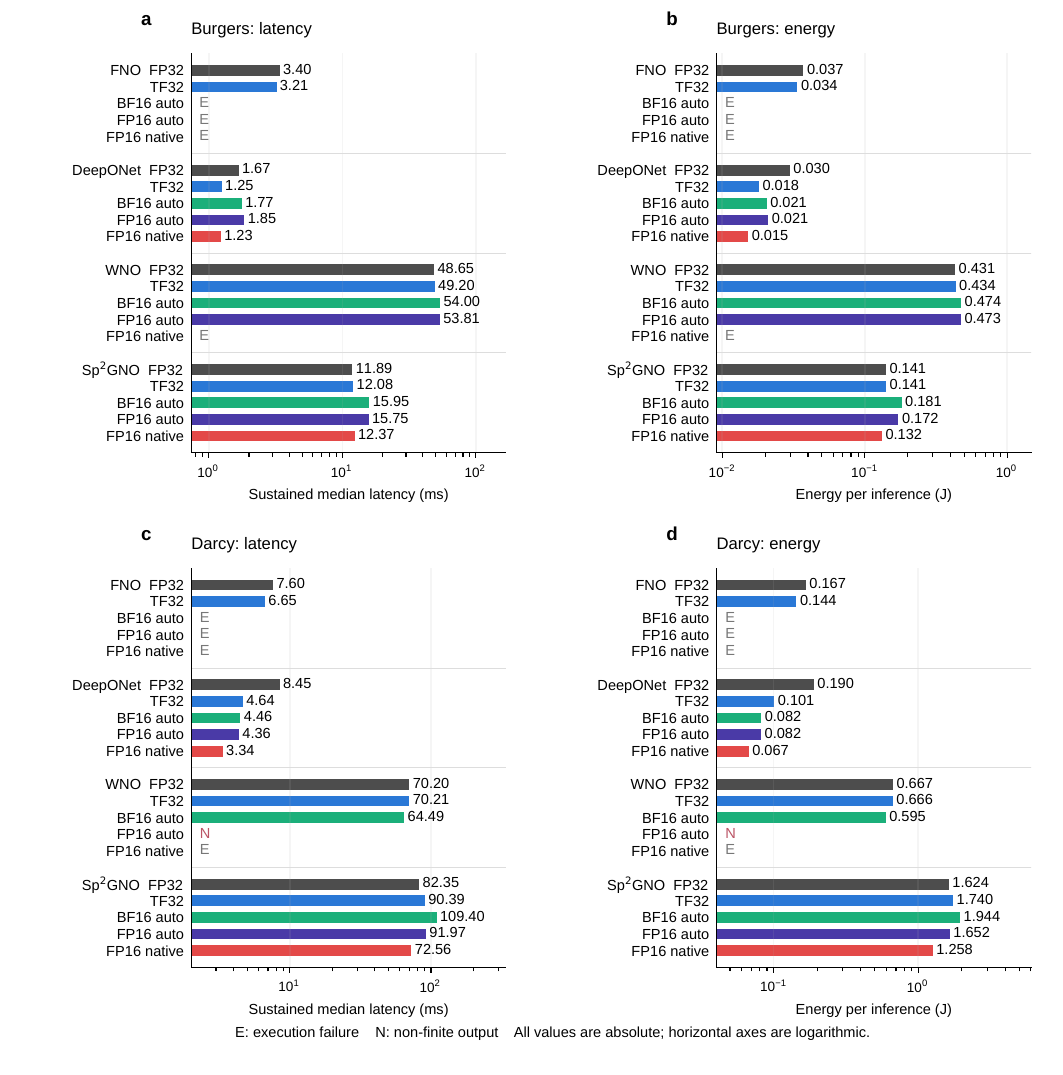}
\caption{\textbf{Absolute latency and energy under whole-path precision policies.} \textbf{a},\textbf{b}, Burgers $r=2048$. \textbf{c},\textbf{d}, Darcy $141^2$. Values average $R=3$ repetitions. Latency is the within-run median, and energy covers sustained inference. Each family--workload group retains the same checkpoint. E denotes execution failure and N denotes non-finite output. Horizontal axes are logarithmic.}
\label{fig:precision_sweep}
\end{figure}

Reduced precision is a common post-training route to lower inference cost, but for scientific field models the relevant endpoint is the complete decoded field rather than successful kernel execution alone. Mixed-precision computation combines arithmetic formats to balance numerical behaviour and computational cost~\cite{kalamkar2019bfloat16,micikevicius2018mixedprecision}. We test TensorFloat-32 (TF32), bfloat16 (BF16) autocast, FP16 autocast and native FP16. Autocast selects lower-precision arithmetic for eligible operations during the forward pass, whereas native FP16 casts the model in advance. TF32 permits reduced-mantissa arithmetic in eligible FP32 operations. We record execution status, output finiteness and perturbation relative to FP32 for each path (Methods). Figure~\ref{fig:precision_sweep} reports the absolute latency and energy of each precision policy. Each workload group retains the same checkpoint, so the comparison identifies execution choices available after training. The normalized comparison is provided in the Supplementary Information.

DeepONet admits all tested policies. Native FP16 reduces its Darcy $281^2$ latency from $29.847$ to $10.242$\,ms and energy from $0.6968$ to $0.2275$\,J, approximately $2.9\times$ and $3.1\times$ improvements. This higher-resolution case is tabulated in Supplementary Note~\ref{app:deeponet_supplementary}. WNO BF16 lowers Darcy energy by $5$--$19\%$ across the resolution ladder, whereas reduced-precision autocast increases energy on its larger Burgers workloads. The heat-exchanger full model also gains no energy benefit from BF16 or FP16 autocast. Precision therefore changes the operating envelope without supplying a universal reduction in cost.

\begin{figure}[!htbp]
\centering
\includegraphics[width=\linewidth]{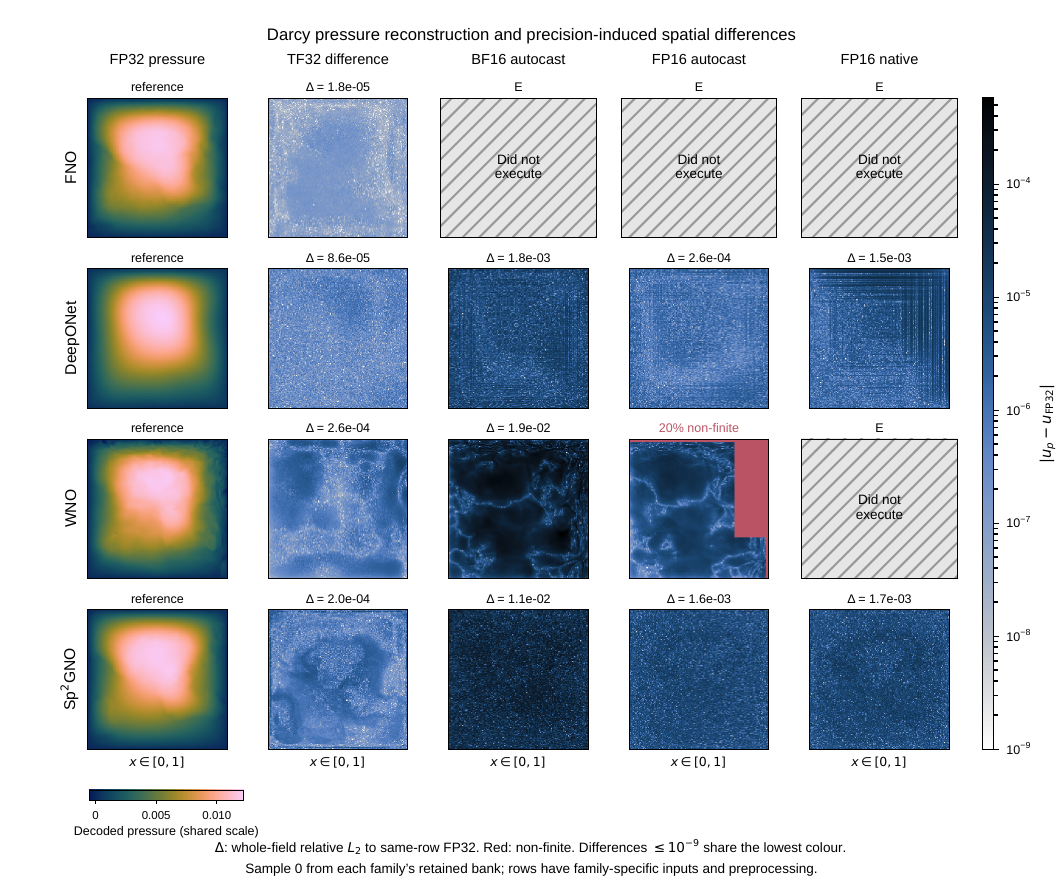}
\caption{\textbf{Spatial consequences of precision changes in Darcy pressure inference.} The first column shows the decoded FP32 pressure. Other columns show absolute differences from that reference at native grid points. Each row uses sample~$0$ from its family-specific request bank. $\Delta$ is the whole-field relative $L_2$ difference, not error against the physical target. Red marks non-finite values, for which $\Delta$ is undefined. Hatching denotes execution failure. Differences at or below $10^{-9}$ share the lowest colour.}
\label{fig:si_precision_admission}
\end{figure}

A completed inference can still return a field containing non-finite values. WNO FP16 autocast produces non-finite values at every tested Darcy resolution, despite returning without a runtime exception. In the representative field of Fig.~\ref{fig:si_precision_admission}, approximately $80\%$ of the domain remains finite. This fraction varies with the input. A perturbation computed only over the finite region would miss the failure of the complete field. The difference maps show why a whole-field numerical check belongs with each latency and energy measurement.

The Fourier and graph paths encounter different precision constraints. None of the $54$ tested FNO checkpoint/backend pairs executes under any of the three half-precision policies. The retained diagnostics separate non-power-of-two transform failures from complex-dtype mismatches and BF16 dispatch rejection~\cite{nvidia_cufft}. Sp$^2$GNO admits the policies on the structured grids, while native FP16 fails on the irregular heat-exchanger path. Native FP16 also fails in WNO before its wavelet transform because an FP32 input reaches an FP16 linear layer. At Darcy $141^2$, dtype repairs allow native FP16 to execute but leave all $200$ decoded fields non-finite. Tracing FP16 autocast on sample~0 identifies coefficient overflow in the final wavelet block: $28$ contraction outputs exceed the FP16 finite range. Keeping only that wavelet block in FP32 restores finite outputs for $200/200$ inputs, with mean FP32-relative difference $0.001624$ and mean error against ground truth $0.052193$, compared with $0.052230$ for strict FP32 (Supplementary Note~\ref{app:wno_minimal_followup}). A matched sustained comparison remeasures FP32 at $66.20$~ms and $0.599$~J per field, BF16 at $61.49$~ms and $0.537$~J, and the recovered FP16 path at $64.98$~ms and $0.570$~J (Supplementary Table~\ref{tab:wno_repair_cost}). All three return $200/200$ finite fields in every repetition. Recovery preserves near-FP32 predictive error, with latency close to the FP32 baseline in this campaign.

\FloatBarrier
\subsection{Executed Mechanisms Differ Across Operator Families}
\label{sec:law}

Kernel profiles~\cite{nvidia_nsight_systems} describe the work executed by each implementation (Fig.~\ref{fig:deployment_kernel_mix}a--d). Dense matrix multiplication is the largest class in DeepONet, convolution in WNO and movement in the plotted structured-grid Sp$^2$GNO cases. The spectral-only heat-exchanger variant instead assigns its largest share to reduction operations. FNO distributes time across transforms, dense products, elementwise operations and movement. This diversity explains why the parameter inventory is an incomplete description of the executed workload.

The backend-matched regression of cross-platform latency against kernel-class shares gives $R^2=0.30$ and a worst held-out error factor of $2.13$ (Supplementary Note~\ref{app:eager_fit}). The profiles identify the executed operations, but this coarse descriptor has limited forecasting accuracy.

\FloatBarrier
\subsection{Fixed Checkpoints Have Different Backend Reachability}
\label{sec:reach}

DeepONet reaches TensorRT through the unmodified ONNX export path, with sustained latency of $0.449$\,ms on Burgers and $4.10$\,ms on Darcy $141^2$, respectively $3.7\times$ and $2.1\times$ faster than TorchScript, and with finite output within $3\times10^{-4}$ relative $L_2$ of the FP32 reference. The TensorRT engines permit TF32; the TorchScript reference uses strict FP32.

Across the corresponding unmodified ONNX--TensorRT probe, the other three implementations reach different boundaries: FNO stops during export, WNO inside the reference transform library, and Sp$^2$GNO during TensorRT engine building. Random-weight instances reproduce these boundaries at the tested shapes, indicating that the observed failures do not depend on the learned parameter values. Sp$^2$GNO nevertheless executes through ONNX Runtime CUDA with essentially unchanged held-out error on the checked Darcy partition; its approximately $35$\,ms exploratory timing follows a different timing protocol and is therefore reported separately. The original \texttt{torch.compile} sweep encountered a common Triton import failure; a compatible-stack follow-up now provides working Inductor comparisons, including explicit WNO eager fallbacks (Supplementary Note~\ref*{app:inductor_minimal_followup}). The full admission matrix and diagnostics remain in the Supplementary Information.

\begin{figure}[!htbp]
\centering
\includegraphics[width=\linewidth]{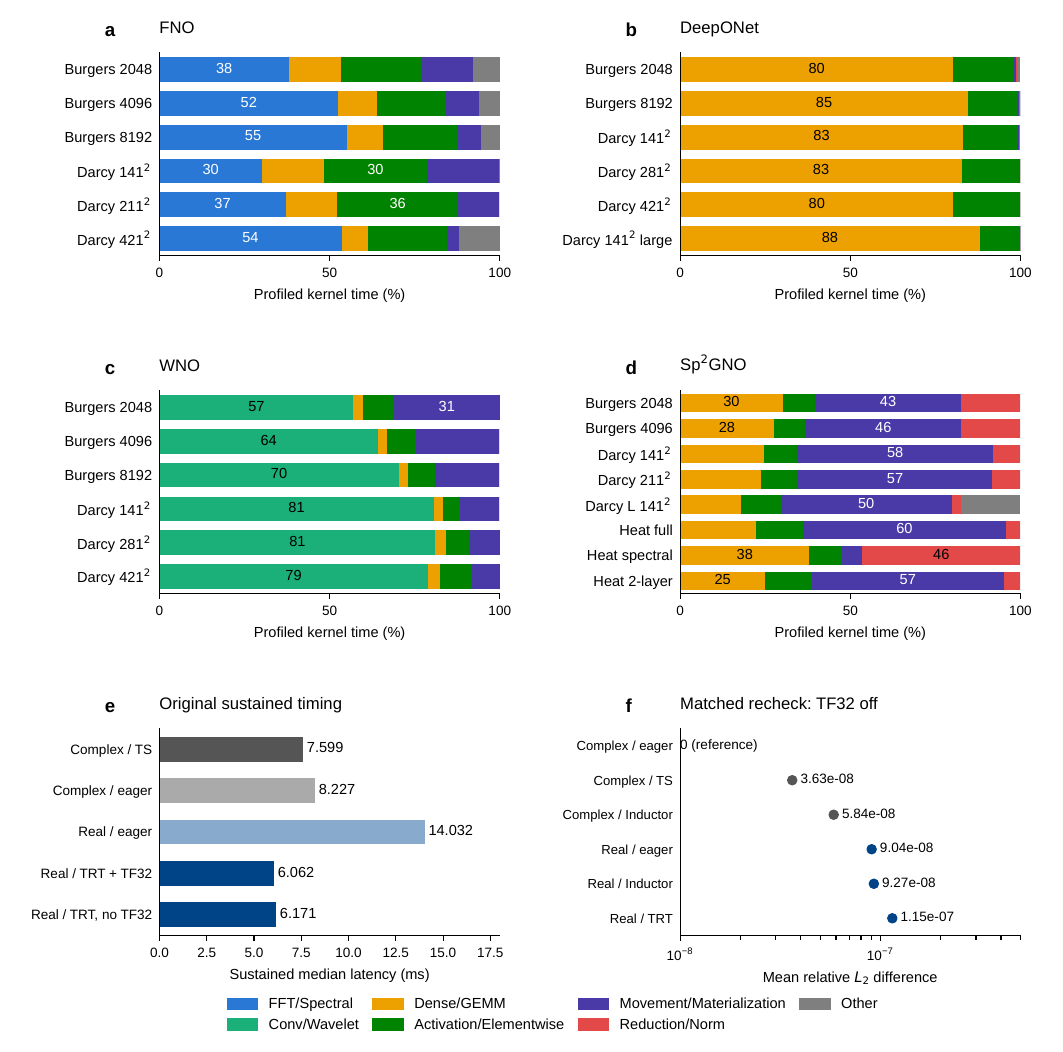}
\caption{\textbf{Executed operations and fixed-checkpoint runtime choices.} \textbf{a}--\textbf{d}, Nsight Systems kernel-time shares across workloads and resolutions. FNO and DeepONet use TorchScript, and WNO and Sp$^2$GNO use eager execution. Shares exclude host dispatch and idle time. Heat-exchanger variants originate in VIRSO. \textbf{e}, Original sustained FNO latency at Darcy $141^2$ ($R=3$). \textbf{f}, Mean relative $L_2$ difference from complex eager FP32 in a separate matched follow-up on $200$ samples at batch one, with TF32 disabled for all six paths. Each panel labels its own runtime paths. TorchScript gives $3.63\times10^{-8}$; all checked outputs are finite. Supplementary Table~\ref{tab:fourier_minimal_followup} gives the corresponding follow-up timings and maximum differences. TS denotes TorchScript and TRT TensorRT.}
\label{fig:deployment_kernel_mix}
\end{figure}

For FNO, a real-valued representation of the spectral block provides a route to compilation while preserving the checkpoint mapping in exact arithmetic. Direct spectral evaluation and matrix representations of Fourier transforms provide the basis for this reformulation~\cite{lingsch2024beyond,ju2024phycu}. The representation is exact because only the retained Fourier modes enter the spectral multiplication: on each padded axis of length $N$, the truncated forward transform is a $k\times N$ linear map, written as a pair of real cosine and sine matrices, and the truncated inverse is an $N\times k$ map, with $N=150$ and $k=16$ and $32$ on the two axes at Darcy $141^2$. Dense evaluation costs order $Nk$ rather than $N\log N$ operations per axis, which is more arithmetic at these sizes, and leaves no transform or complex operator in the exported graph. Figure~\ref{fig:deployment_kernel_mix}e,f places the measured runtime beside its numerical perturbation. The resulting TensorRT engine runs at $6.06$\,ms with TF32 permitted and $6.17$\,ms with TF32 disabled, compared with $7.599$\,ms for the strict-FP32 TorchScript reference, speed-ups of $1.25$ and $1.23$; the second compares matched numerical policies. With TF32 disabled, its relative $L_2$ difference from the complex reference is $1.2\times10^{-7}$ over $200$ held-out samples.

The same reformulation is $1.7$ times slower than the complex reference under eager execution, consistent with its larger arithmetic cost, and faster only once compiled. It also has larger output perturbation under the TF32-permitted configuration. A deployment intervention must therefore be assessed through its resulting numerical behaviour and measured cost, even when it preserves the learned weights.

\FloatBarrier

\FloatBarrier
\subsection{A Single Runtime Setting Moves an Energy-System Virtual Sensor Across its Latency Budget}
\label{sec:application}

VIRSO provides the heat-exchanger pressure-and-velocity reconstruction model and its graph-operator variants~\cite{howes2026virso}. Using its models and data, we measure precision and allocator choices under the present protocol. The full ten-layer checkpoint returns four fields over $3{,}977$ nodes with a recorded mean held-out relative $L_2$ error of $0.007398$. Its sustained median latency is $61.571$\,ms, module power is $18.663$\,W and energy is $1.1506$\,J per inference. The Supplementary Information distinguishes this evaluation from the companion paper's test-set protocol.

\begin{figure}[!htbp]
\centering
\includegraphics[width=\linewidth]{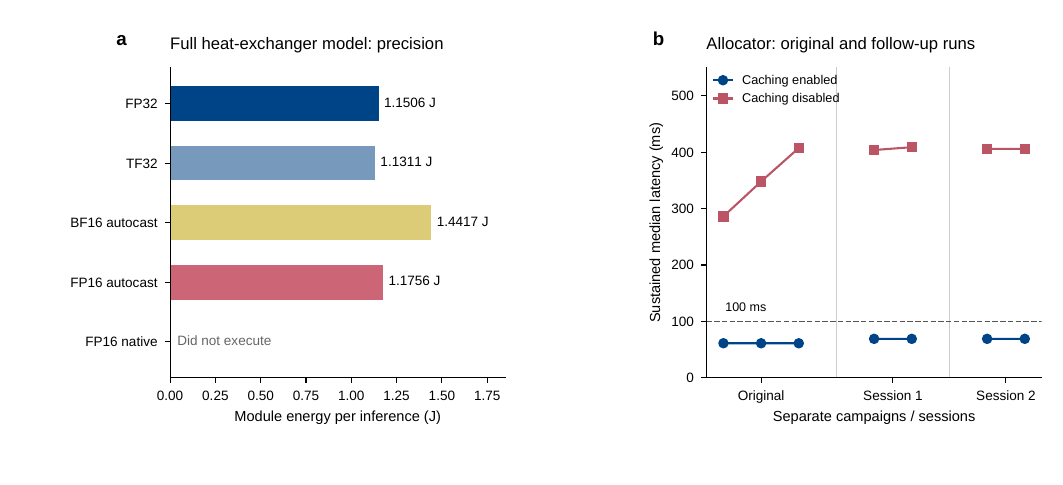}
\caption{\textbf{Runtime choices for the existing VIRSO heat-exchanger checkpoint.} \textbf{a}, Mean sustained energy for each whole-path precision policy ($R=3$). Native FP16 fails to execute. \textbf{b}, Individual sustained run medians with allocator caching enabled or disabled. The original interleaved campaign has three runs per arm; each subsequent order-balanced session has two runs per arm. Groups are displayed separately. Disabled/enabled ratios in the two follow-up sessions are $5.90$ and $5.88$ (Supplementary Note~\ref{app:allocator_minimal_followup}). The dashed line is an illustrative inference budget. The model, reconstruction task and architectural variants originate in VIRSO~\cite{howes2026virso}.}
\label{fig:energy_application}
\end{figure}

BF16 and FP16 autocast reduce average module power but increase energy per inference for this checkpoint (Fig.~\ref{fig:energy_application}a). Native FP16 fails on the irregular heat-exchanger path. The precision-dependent costs of an existing application model therefore require direct evaluation, even after its reconstruction capability has been established.

The allocator comparison switches caching on and off while holding the checkpoint, task, request bank and measurement protocol fixed. With the two settings interleaved, the enabled-cache run medians remain at $61.11$--$61.19$~ms, whereas the three disabled-cache run medians are $286.3$, $348.2$ and $407.6$~ms, rising across repetitions (CV $17.5\%$) and lying $4.7$ to $6.7$ times above the enabled value (mean $5.7$ times; Fig.~\ref{fig:energy_application}b). Every disabled-cache run median exceeds the illustrative $100$~ms update budget, which the same sensor meets with about $39$~ms to spare when caching is enabled. A setting recorded in neither the checkpoint nor its reported accuracy therefore determines whether this sensor meets the illustrative update budget. Two subsequent order-balanced sessions reproduce disabled/enabled ratios of $5.90$ and $5.88$ (Supplementary Note~\ref*{app:allocator_minimal_followup}). The architectural variants and their cross-platform measurements remain in the Supplementary Information with their separate predictive errors.
\FloatBarrier
\section{Discussion}

The central result is that a trained checkpoint is an incomplete specification of a deployed virtual sensor. Across the measured runtime paths, post-training choices of precision, backend and runtime configuration change energy, latency, compiler reachability and numerical output while the learned weights are fixed, and the checkpoint-level quantities commonly used to anticipate those outcomes select differently from direct measurement (Table~\ref{tab:assumptions}).

Let
\[
\pi_{\mathcal G}(\mathcal R)=\mathcal G_\theta
\]
denote the projection of a runtime path onto its retained learned mapping, and define the deployment record
\begin{equation}
\mathcal D(\mathcal R)=
\begin{cases}
\bigl(1,L(\mathcal R),E(\mathcal R)\bigr), & A(\mathcal R)=1,\\[3pt]
\bigl(0,\bot,\bot\bigr), & A(\mathcal R)=0,
\end{cases}
\label{eq:deployment_record}
\end{equation}
where $\bot$ denotes a cost quantity that is not interpreted because the path is not numerically admitted. If this deployment record were determined by the checkpoint alone on the measured path set, there would exist a map $f$ such that
\begin{equation}
\mathcal D=f\circ\pi_{\mathcal G}.
\label{eq:checkpoint_factorization}
\end{equation}
The fixed-checkpoint comparisons violate this factorization. Precision changes alter $A$ for the Fourier and wavelet paths, while admitted backend, representation and allocator interventions alter $L$ for the branch--trunk, Fourier and heat-exchanger mappings. Thus the deployment record does not factor through the checkpoint projection on the measured path set.

Energy and latency depend on the executed kernels, data movement and target hardware. Their response to an intervention can change across runtime paths: the real-valued Fourier block is slower under eager execution but faster after compilation, while reduced precision lowers energy on some workloads and raises it on others. Deployment evaluation therefore requires both numerical admission and measured cost.

Random-weight instances reproduce the trained-model compiler boundaries at the tested shapes. The Fourier reformulation changes that outcome by replacing complex transforms with real matrix operations while retaining the learned mapping. These results connect backend reachability to the computation's representation and toolchain support.

Checkpoint error, runtime admission and resource cost form complementary parts of deployment evaluation. Application-specific requirements for predictive accuracy, physical consistency, uncertainty and response time can then be applied to these measurements. Task-matched comparisons are also central to reliable PDE-solver benchmarking~\cite{mcgreivy2024weakbaselines}. For the paths evaluated here, direct target measurements provide the numerical and resource evidence needed to select an execution configuration.

We evaluate one implementation per operator family, and the reported precision and compiler boundaries are specific to the tested software stacks. Measurements cover inference with preloaded requests using simulation-trained models, rather than end-to-end sensing or validation against plant measurements. Finite outputs and close agreement with an FP32 reference do not establish physical correctness, reliability or safety.

AI-enabled field reconstruction and AI deployability are therefore distinct requirements. A learned model can recover information where instrumentation is sparse or inaccessible, but a near-asset virtual sensor additionally requires an execution path that satisfies the numerical and resource constraints of the system it serves. Nuclear and other energy systems provide a demanding instance of this broader scientific-AI problem because sensing access and local computing resources can both be constrained. The general implication is independent of that application: the object validated during model development and the object executed at deployment are not the same specification.  
\section{Methods}

\subsection*{Platforms and software stack}
The near-asset target is an NVIDIA Jetson Orin Nano Super~\cite{nvidia_jetson_orin_nano} ($8\,$GB LPDDR5
unified memory, $102\,$GB\,s$^{-1}$), operated in its highest-performance
power mode (MAXN\_SUPER) with CPU and GPU clocks pinned by
\texttt{jetson\_clocks}. For regular timing campaigns, a preflight check reads
the clock limits from \texttt{sysfs} and requires the declared pinned state
before execution. The separate backend-probe protocol is specified in
Supplementary Note~\ref{app:backend_admission}, and legacy allocator measurements
in Supplementary Table~\ref{tab:stack_sensitivity}. The stack is Jetson Linux L4T~R36.4.7, CUDA~12.6,
PyTorch~2.5.0~\cite{paszke2019pytorch} (NVIDIA build \texttt{2.5.0a0+872d972e41.nv24.08}), ONNX
operator set~17 and TensorRT~10.7.0.23~\cite{nvidia_tensorrt}. The server reference is a GH200 node~\cite{nvidia_gh200_whitepaper} of
the DeltaAI cluster (driver 595.71.05, CUDA~12.8, PyTorch~2.11.0+cu128),
used as the server reference for Section~\ref{sec:law} and the supplementary platform measurements. The cross-platform ratios therefore include differences in framework version.

\subsection*{Checkpoints and provenance}
Four operator families were deployed exactly as trained: the Fourier neural
operator (FNO), the branch--trunk operator (DeepONet), the wavelet neural
operator (WNO) and a spectral--spatial graph operator (Sp$^2$GNO). No
backend-specific retraining, quantization-aware fine-tuning or distillation was used. The affected Darcy Sp$^2$GNO checkpoints were retrained after correcting the graph eigenbasis, before the canonical runtime sweeps. Each selected checkpoint was then held fixed across its runtime comparisons (Supplementary Information, precision records). The separately reported heat-exchanger architectural variants compute different mappings. Checkpoints were trained on the public Burgers and
Darcy datasets of Li et al.~\cite{li2021fno} at the resolutions and capacities listed in
Supplementary Methods. The heat-exchanger checkpoint and the graph-operator
architecture are contributed by a companion study and are used here without
modification. Held-out error is reported on a common Darcy partition (the
first $200$ samples of the \texttt{smooth2} split). Where a family's native
validation partition differs, both are given in Supplementary Tables.
The FNO manifest selects seeds by \texttt{median\_test\_rel\_l2}, whereas the DeepONet manifest uses \texttt{lowest\_best\_val\_rel\_l2}. Thus FNO test errors are conditional on test-dependent seed selection and are not an independent estimate after model selection. These results support within-checkpoint runtime comparisons, not an accuracy ranking of families. The families also use different discretization and normalization conventions. Their request banks are not generally identical.
Parameter counts are the numbers of registered parameter-tensor entries,
excluding input banks, graph caches and activation memory. The FNO counter
treats one complex coefficient as one entry, whereas the other three
families use real coefficients. These totals are therefore not matched
real-scalar capacities. For example, the Darcy FNO count of $3{,}287{,}553$
entries corresponds to $6{,}564{,}353$ real scalar components. The counts
also describe registered parameters, not the number of coefficients used
by every executed kernel.
Run records identify the checkpoint, input bank, runtime configuration and
repetition. Supplementary Methods distinguish original measurements from
later numerical rechecks.

\subsection*{Relation to the companion virtual-sensing study}
The heat-exchanger reconstruction task, data and model variants are reused from VIRSO~\cite{howes2026virso}. That study already reports their reconstruction accuracy, architectural comparisons and embedded execution. Here they serve as existing application models for precision and allocator evaluation. The present sustained measurements use the clocks, preloaded inputs and timed boundary specified below. They are not pooled with the companion study's full-test-set measurements, and no speed-up is inferred by dividing values across the two papers. The selected graph-operator errors and architectural comparisons remain separately identified in the Supplementary Information.

\subsection*{Admission criterion}
A trained checkpoint specifies a mapping $\mathcal{G}_\theta$. A deployment additionally fixes a request specification $q$, a precision mode $p$, a backend $b$, a software-runtime configuration $s$ and a hardware target $h$. We therefore take
\begin{equation}
\mathcal{R}
=
\left(
\mathcal{G}_\theta,
q,
p,
b,
s,
h
\right)
\label{eq:runtime_path_main}
\end{equation}
as the runtime path and unit of deployment evaluation. Here $q$ specifies the evaluated request, including the relevant input and output discretization, tensor shapes, batch size and preloaded request bank; $s$ includes runtime settings such as allocator configuration when these are varied.

Numerical admission determines which attempted paths enter the deployment cost comparisons. A path is minimally admitted when
\begin{equation}
A(\mathcal{R})
=
A_{\mathrm{exec}}(\mathcal{R})
\wedge
A_{\mathrm{fin}}(\mathcal{R}),
\label{eq:admission}
\end{equation}
where $A_{\mathrm{exec}}$ requires the complete requested inference path to execute to completion under the stated configuration, and $A_{\mathrm{fin}}$ requires every decoded output entry on the admission request bank to be finite.

For an admitted path, numerical displacement from a declared FP32 reference path $\mathcal{R}_0$ for the same checkpoint and request is recorded separately as
\begin{equation}
\Delta(\mathcal{R};\mathcal{R}_0)
=
\frac{
\left\lVert
y_{\mathcal{R}}-y_{\mathcal{R}_0}
\right\rVert_2
}{
\left\lVert
y_{\mathcal{R}_0}
\right\rVert_2
},
\label{eq:runtime_perturbation}
\end{equation}
where each norm is the discrete Euclidean norm of the vectorized decoded output and the denominator is required to be nonzero. Bank aggregation and denominator safeguards follow the family-specific implementations documented in the Supplementary Information. No threshold on $\Delta$ is imposed by Eq.~\eqref{eq:admission}. Two
deployment formats are distinguished: a traced artefact
(\texttt{torch.jit.trace}) and a compiled engine (ONNX opset~17 $\rightarrow$
\texttt{trtexec}, default settings, which enable TF32 for FP32 builds; static
shapes). \texttt{torch.compile}
was attempted for every family and failed identically at a Triton import (\texttt{ImportError: cannot import name 'triton\_key'}, a version mismatch
between the installed Triton and the Inductor backend of the NVIDIA
PyTorch~2.5 build, default Inductor backend only). The original import failure prevented operator-specific evaluation. A compatible Triton installation and repeated comparisons are reported separately in Supplementary Note~\ref*{app:inductor_minimal_followup}; WNO uses a hybrid path with eager fallbacks. ``Compiled engine'' denotes TensorRT, with Inductor results explicitly identified.

\subsection*{Timing protocol}
Every latency is a batch-size-one forward pass on a device-resident input,
with graph assembly, host-to-device transfer and metric computation outside
the timed region, timed on the host with \texttt{perf\_counter} for the four PDE families (\texttt{time.time} for the retained heat-exchanger harness) after
\texttt{torch.cuda.synchronize}. Two measurement classes are reported and
never merged. Short-run values are the median of $100$ timed passes. The FNO, DeepONet and WNO short-run sweeps use $30$ warmup passes. The recorded Sp$^2$GNO short-run commands select the unified prestaged path with $20$~s warmup, after initial warmup and an untimed validity pass. Sustained values are the median over all passes completed inside a
$120\,$s window that follows a $20\,$s time-based warmup. Every configuration in the regular Jetson sustained sweep was repeated $R=3$ times, and dispersion is reported as the
coefficient of variation (sample standard deviation divided by the mean)
of the three medians. With three repetitions, we report descriptive run-to-run dispersion and do not estimate confidence intervals for latency ratios. Of the Jetson sustained configurations in the archive, four exceed $5\%$ CV (the
branch--trunk Burgers $2048$ rows under TF32, BF16 autocast and FP16
autocast, at $5.0$--$8.7\%$, and the allocator-disabled arm of
Section~\ref{sec:application}, as observed), and every configuration,
including the TensorRT and real-valued rows, is listed with its $R$ and CV in
the Supplementary Information (repetition table). The TensorRT rows of Section~\ref{sec:reach} and the detailed deployment cards in the Supplementary Information
and the allocator pair of Section~\ref{sec:application} were measured under the same
sustained protocol. Supplementary Methods report the separate short probe-harness measurements.

\subsection*{Measurement boundaries and comparison groups}
The benchmark separates off-device preparation from on-device measurement
(Supplementary Fig.~\ref{fig:benchmark_protocol}). Training and input-bank preparation precede timing. Numerical checks combine in-run evaluation and the separately identified posthoc checks described in the Supplementary Information. Only the warmed-up,
batch-size-one inference loop is timed, with CUDA synchronization before and
after each forward pass. File input and output are excluded. Each run records
family, workload, resolution, backend and precision. Equation~(\ref{eq:admission})
defines admission. Profiling and stress sweeps use the representative
configurations listed in the Supplementary Information.

The model-scale and resolution sweeps
were measured in separate campaigns. Their shared operating points give
3.2 versus 3.3~ms for FNO Burgers and 8.4 versus 8.1~ms for DeepONet Darcy.
The recovered DeepONet Darcy base $141^2$ checkpoints have identical model
and normalizer tensors, with different file metadata. Each resolution rung
uses its own checkpoint. Capacity is fixed for FNO and Sp$^2$GNO, and for
WNO on Burgers, while DeepONet capacity grows with resolution. The
Supplementary Information reports each checkpoint separately.

The overview comparisons use TorchScript for FNO and DeepONet and eager execution for WNO and Sp$^2$GNO. The traced graph-spectral alternative freezes its neighborhood cache. The detailed deployment cards in the Supplementary Information identify each timing class, backend and error evaluation.

\subsection*{Telemetry domains}
On the Jetson, module-level power is the \texttt{VDD\_IN} rail sampled by
\texttt{tegrastats}~\cite{nvidia_tegrastats} at $100\,$ms ($\approx 1{,}200$ samples per repetition),
which measures total module input power, including module idle draw, but does not establish carrier-board or peripheral consumption. Sustained power is the mean of the samples
in the selected telemetry window (including the archived FNO trailing-window approximation described in Supplementary Methods), energy per inference is that mean divided by
the window throughput, and both are averaged over repetitions. Peak working
set denotes peak PyTorch CUDA allocation (\texttt{torch.cuda.max\_memory\_allocated}) in the stated short-run or sustained window. It excludes allocator-reserved and non-PyTorch allocations. CUDA memory labelled MB uses $2^{20}$ bytes per unit (MiB). System memory is the peak of the \texttt{tegrastats} RAM series in its reported MB units. The peaks need not be simultaneous and are not subtracted to estimate operating-system memory. On the GH200,
telemetry is device-level NVML~\cite{nvidia_nvml} at $200\,$ms over the same
$120\,$s measurement window, $R=3$, and excludes the host. GH200 FNO/WNO records specify $20$~s warmup and DeepONet $10$~s; the exact server graph-runner warmup implementation is not retained. Cross-platform comparisons use latency ratios. Power and energy are reported within their respective measurement domains rather than treated as equivalent whole-system quantities.

\subsection*{Profiling and exploratory cross-platform regression}
Representative executed paths were profiled with Nsight Systems~\cite{nvidia_nsight_systems} and every CUDA kernel
assigned by name to one of seven classes (FFT/spectral, convolution/wavelet,
dense GEMM, activation/elementwise, movement/materialization, reduction/norm,
other). Shares are of profiled kernel time, read from the profiler databases
rather than from text exports, whose kernel-name truncation misassigns
movement kernels. The exploratory regression $\log s = \alpha + \beta\varphi$ was
fitted by least squares over $14$ configurations with $\varphi$ the Jetson movement
plus dense kernel-time share and $s$ the ratio of Jetson to GH200 sustained median
latency, both under eager execution. Here $\log$ is the natural logarithm
and $\varphi\in[0,1]$. Of the $14$ ratios, $13$ are measured. The
branch--trunk Darcy $141^2$ large configuration uses a TorchScript sustained record scaled by
the eager/TorchScript factor $1.12$ of its base configuration; its recovered eager runs use the short-run protocol. The acceptance criterion
($R^2 \geq 0.6$, held-out heat-exchanger variants within $2\times$) is an exploratory assessment criterion, with no archived preregistration. The FNO and DeepONet class shares come from TorchScript profiles even when the latency ratios use eager execution, so backend matching applies to the timing numerator and denominator, not to every predictor. Dense GEMM is a chosen predictor class, not assumed bandwidth-bound. The $\beta$ interval is a $10{,}000$-resample
percentile bootstrap over configurations.

\subsection*{Real-valued spectral block}
The spectral convolution of the Fourier operator was re-expressed with
real arithmetic: the forward transform over each axis as a pair of cosine
and sine matrices restricted to the retained modes ($16\times150$ and
$32\times150$ at Darcy $141^2$ with padding), the complex weight
multiplication as four real products, and the inverse transform likewise.
The rewritten block is numerically equivalent to the complex implementation
($8.7\times10^{-8}$ relative $L_2$ on bank sample~0, TF32 off) and after export contains \texttt{MatMul}~($\times81$),
\texttt{Transpose}~($\times35$), \texttt{Add}~($\times31$),
\texttt{Slice}~($\times19$) and \texttt{Sub}~($\times19$) and no transform
or complex operator. Shapes are
static. The tables are constants of the graph.
The rewritten model was exported at opset~17 and built into two engines
(\texttt{trtexec} defaults, and \texttt{--noTF32}). Each engine, and the
real-valued model under eager execution, was measured under the sustained
protocol ($R=3$) on the same pinned board, and all outputs were compared
against ground truth and against the complex FP32 reference on the common
$200$-sample Darcy partition.

\section*{Data availability}
The Burgers and Darcy datasets are the public datasets of Li et al.~\cite{li2021fno}. The heat-exchanger simulation data are those of the companion study~\cite{howes2026virso}. The measurement records and source data underlying the reported figures and tables are available to editors and referees from the corresponding author upon reasonable request during review. Available model checkpoints are provided subject to the redistribution conditions of the originating datasets. Upon publication, the complete review dataset and file-integrity manifests will be released publicly under a versioned archival identifier.

\section*{Code availability}
The deployment harness, analysis scripts, figure-generation code and records required to reproduce the reported deployment analyses are available to editors and referees from the corresponding author upon reasonable request during review. The earlier public repository release v1.0.1 (\url{https://github.com/joshua41057/neural-operator-jetson-benchmark/tree/v1.0.1}), archived at Zenodo~\cite{noedge_zenodo}, contains the baseline implementation and a subset of the records. Upon publication, the complete review version, including the later campaigns reported here, will be released publicly under a versioned archival identifier.

\section*{Acknowledgements}
This research is supported by the National Science Foundation (NSF) under Award No.~ECCS-2543177. This research used the DeltaAI advanced computing and data resource, which is supported by the National Science Foundation (award OAC 2320345) and the State of Illinois; Delta and DeltaAI are joint efforts of the University of Illinois Urbana-Champaign and its National Center for Supercomputing Applications.

\section*{Author contributions}
J.Y., K.K., S.C. and S.B.A. contributed to conceptualization of the study.
Methodology was developed by J.Y., S.C. and S.B.A. Software, comprising the
deployment harness, the admission gate, the profiler classifier and the
real-valued spectral block, was implemented by J.Y. Investigation, comprising
every measurement campaign on the near-asset and server-reference platforms,
was carried out by J.Y. Resources were provided by W.H., who contributed the
heat-exchanger data and the graph-operator configuration, and by S.G. and
S.S., who supplied the wavelet and graph-spectral checkpoints. Formal analysis was
carried out by J.Y., with verification by S.C. The original draft was written
by J.Y., S.C. and S.B.A. Writing -- review and editing were performed by K.K.,
S.C. and S.B.A. Visualization was conducted by J.Y. Supervision was undertaken
by S.C. and S.B.A., and funding acquisition by S.B.A.

\section*{Competing interests}
The authors declare no competing interests.

\bibliographystyle{unsrt}
\bibliography{references}

\clearpage
\makeatletter\setlength{\@fptop}{0pt}\makeatother
\setcounter{section}{0}\setcounter{table}{0}\setcounter{figure}{0}\setcounter{equation}{0}
\renewcommand{\thetable}{S\arabic{table}}
\renewcommand{\thefigure}{S\arabic{figure}}
\renewcommand{\theequation}{S\arabic{equation}}
\renewcommand{\thesection}{S\arabic{section}}
\renewcommand{\theHsection}{SI.\arabic{section}}
\renewcommand{\theHsubsection}{\theHsection.\arabic{subsection}}
\renewcommand{\theHequation}{SI.\arabic{equation}}
\renewcommand{\theHtable}{SI.\arabic{table}}
\renewcommand{\theHfigure}{SI.\arabic{figure}}

\makeatletter\renewcommand{\@seccntformat}[1]{\csname pre#1\endcsname\csname the#1\endcsname\quad}\makeatother
\newcommand{\presection}{Supplementary Note~}\newcommand{\presubsection}{}
\begin{center}
{\LARGE\bfseries Supplementary Information}\\[6pt]
{\large Checkpoint accuracy is insufficient for deployable AI virtual sensing}
\end{center}
\bigskip
\section*{How this document is organized}
Part~A specifies the models, measurement boundary and runtime checks. Parts~B--F provide the evidence for workload scaling, backend execution, precision, sustained resource use and profiling, respectively. Part~G contains the detailed family records, and Part~H states the measurement limits. Readers interested in a particular deployment choice can begin with the corresponding results part and follow its references to the methods. Cross-references to the main text are written out in words.

\section*{A. Supplementary Methods}

\FloatBarrier
\section{Runtime-Path Deployment Framework}
\label{sec:runtime-path-deployment}

\begin{figure}[!tp]
\centering
\includegraphics[width=\linewidth]{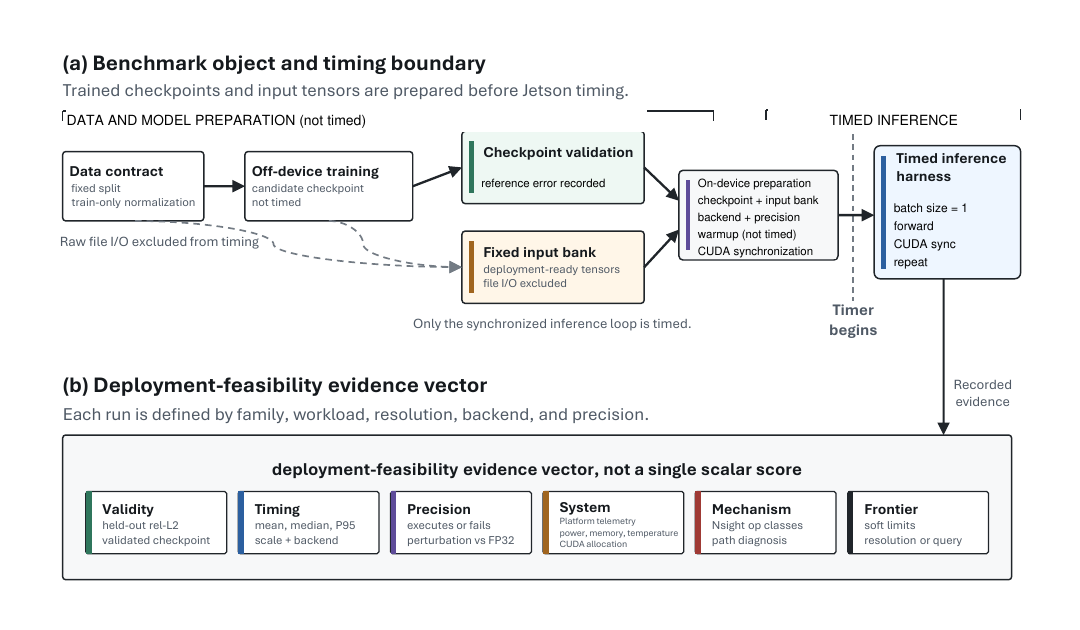}
\caption{\textbf{Runtime-path benchmark and measurement boundary.}
\textbf{a}, Checkpoint preparation, validation and synchronized inference.
\textbf{b}, Evidence recorded for each admitted path: numerical admission, timing,
precision, telemetry, kernel profiles and deployment frontiers.}
\label{fig:benchmark_protocol}
\end{figure}

Figure~\ref{fig:benchmark_protocol} follows a checkpoint from preparation to numerical checks and measured inference. The recorded quantities describe the inference component with preloaded requests. The formulation below specifies which model and execution choices define each measured path.

Let $\mathcal{G}_{\bm \theta}:\mathcal{X}\rightarrow\mathcal{Y}$ denote a trained neural operator parameterized by weights $\bm \theta$, mapping sparse measurements, operating conditions, boundary conditions, or input fields to estimated physical states of interest. Conventional evaluations report predictive metrics of the form
\begin{equation}
\mathcal{M}_{\mathrm{pred}}
=
\Phi
\Big(
\mathcal{G}_{\bm \theta}(x),
y
\Big),
\label{eq:predictive_metric}
\end{equation}
where $\Phi(\cdot,\cdot)$ denotes an error functional and $(x,y)$ are reference input-output pairs, together with parameter count, training cost, and inference throughput. Accuracy and parameter count describe the selected model, whereas training cost and throughput already depend on the execution environment and measurement protocol.

A trained checkpoint specifies the mapping $\mathcal{G}_{\bm \theta}:\mathcal{X}\rightarrow\mathcal{Y}$, but an operational deployment additionally requires a numerical precision mode, a backend implementation, a software-runtime environment, and a target hardware platform. We therefore define a runtime path as
\begin{equation}
\mathcal{R}
=
\Big(
\mathcal{G}_{\bm \theta},
q,
p,
b,
s,
h
\Big),
\label{eq:runtime_path}
\end{equation}
where $q$ denotes the request specification, $p$ the numerical precision mode, $b$ the execution backend, $s$ the software-runtime configuration, and $h$ the target hardware platform. The request specification includes the input and output discretization, tensor shapes, batch size and preloaded request bank relevant to the comparison; runtime-specific state such as allocator configuration is included in $s$ when varied. For a fixed neural operator $\mathcal{G}_{\bm \theta}$, multiple runtime paths may exist, corresponding to different precision modes, deployment backends, compilation strategies, or hardware configurations. Paths from the same checkpoint can use different kernels, libraries and
hardware resources. Equation~\eqref{eq:runtime_path} records these choices and
identifies the quantities held constant in each comparison. Each comparison also
fixes the input shape, batch size, request bank and graph cache where applicable.

The four families use Fourier transforms, dense branch--trunk evaluations,
wavelet decompositions and graph aggregations, respectively. Their deployment
therefore depends on library coverage, memory behavior and precision support
(Section~\ref{sec:operator_families}). We assess execution and numerical admission alongside latency, memory, telemetry
and profiling measurements. Admission determines which measurements enter the
deployment comparisons. Failed paths remain in the admission record.

\FloatBarrier
\subsection{Minimum Numerical Admission of Runtime Paths}
\label{subsec:admission}
A runtime path may fail for reasons unrelated to predictive quality, so deployment characterization is restricted to paths that satisfy explicit admissibility requirements.

Let $A(\mathcal{R}) \in \{0,1\}$ denote the admission operator associated with runtime path $\mathcal{R}$. A runtime path is admitted only if it satisfies the numerical-output and execution requirements,
\begin{equation}
A(\mathcal{R})
=
A_{\mathrm{exec}}(\mathcal{R})
\wedge
A_{\mathrm{fin}}(\mathcal{R}),
\label{eq:admission_gate}
\end{equation}
where $A_{\mathrm{exec}}$ requires the complete requested path to execute under the target deployment configuration and $A_{\mathrm{fin}}$ requires every decoded output entry on the admission request bank to be finite. For admitted paths, the relative $L_2$ displacement from the declared FP32 reference path, $\Delta(\mathcal{R};\mathcal{R}_0)$ in main-text Eq.~\ref{eq:runtime_perturbation}, is recorded as a separate numerical diagnostic.
Some numerical checks were completed after the timing campaigns, including
the supplementary DeepONet checks. Admission here denotes eligibility for
the reported comparisons, not a uniform order of data collection.
No threshold on the FP32-relative displacement is imposed by the admission gate. This is a minimum execution-and-finiteness check and is distinct from held-out checkpoint error, which is evaluated against ground truth
(Fig.~\ref{fig:benchmark_protocol}a) and is reported
alongside deployment cost rather than folded into $A(\mathcal{R})$. The gate excludes non-executing and non-finite paths from deployment
comparisons. It does not rank checkpoint accuracy, and the families were not
tuned to a common error level. Application-specific error thresholds could
further restrict admission. Failed attempts remain explicitly marked in the
repetition inventory. The FNO archive includes one FP32 eager attempt for
Burgers base seed 3 that failed during cuBLAS handle allocation.
Tables~\ref{tab:precision_executability} and~\ref{tab:backend_admission}
summarize precision and backend outcomes.

The admissible runtime-path set is therefore
\begin{equation}
\mathcal{R}^{*}
=
\left\{
\mathcal{R}
\;:\;
A(\mathcal{R})=1
\right\},
\label{eq:admissible_paths}
\end{equation}
which contains only those runtime paths that complete execution and return finite decoded fields on the admission request bank. Deployment comparisons use elements of $\mathcal{R}^{*}$; attempted-run records are retained separately, including failed numerical admission.

\FloatBarrier
\subsection{Deployment Evidence Protocol}
We also use \emph{request path} when referring to a runtime path evaluated on
a fixed input bank. Each family has a deterministic bank of device-resident
inputs. Some backend timing campaigns repeat sample 0, while numerical
validation uses a larger bank. For each admitted path, we record the
deployment evidence record

$\mathbf{D}(\mathcal{R}) = \left[L(\mathcal{R}), M(\mathcal{R}), N(\mathcal{R}), T(\mathcal{R}), S(\mathcal{R}), B(\mathcal{R}) \right]$,
where $L$ denotes latency behavior, $M$ memory behavior, $N$ numerical behavior, $T$ telemetry behavior, $S$ runtime-mechanism evidence, and $B$ deployment-boundary behavior. The deployment evidence protocol is summarized in Table~\ref{tab:evidence_contract}. Two evidence categories act as admission gates and determine whether a path enters the deployment comparisons. The remaining categories describe how an admitted runtime path behaves under timing, telemetry, mechanism, and frontier stress.

\begin{table}[!htbp]
\centering
\caption{Admission checks and measurements recorded for each runtime path.}
\label{tab:evidence_contract}
\small
\setlength{\tabcolsep}{5pt}
\renewcommand{\arraystretch}{1.16}
\begin{tabularx}{\linewidth}{@{}p{0.30\linewidth}X@{}}
\toprule
\textbf{Protocol stage} & \textbf{Evidence recorded} \\
\midrule
\textbf{Numerical-output check} &
Finite decoded output on the deployment request bank. FP32-relative numerical
displacement $\Delta(\mathcal{R};\mathcal{R}_0)$ is recorded separately; no
threshold on that displacement is imposed by the admission gate. \\
\textbf{Runtime-executability gate} &
Execution or failure under the candidate backend and precision configuration. Reference-path displacement is recorded separately where available. \\
\midrule
\textbf{Latency envelope} &
Warm, synchronized, batch-size-one timing behavior for the admitted runtime path. \\
\textbf{Sustained telemetry} &
Power, energy, memory, thermal, and utilization behavior under sustained execution. \\
\textbf{Runtime mechanism} &
Profiling-based evidence describing dominant kernels, transforms, memory pathways, and execution bottlenecks. \\
\textbf{Deployment frontier} &
Stress-axis sweeps that identify admitted, degraded, and failed execution regimes. \\
\bottomrule
\end{tabularx}
\end{table}

Latency, memory, energy and sustained behavior are reported separately so that
readers can assess a path against their application requirements.
Figure~\ref{fig:benchmark_protocol} summarizes the procedure, and
Table~\ref{tab:deployability_card} lists the recorded fields.

\FloatBarrier
\subsection{Telemetry Domains}
\label{subsec:telemetry_domains}
Jetson telemetry measures the near-asset module; GH200 telemetry measures the allocated server GPU. Cross-platform comparisons use latency, with power and energy reported separately for their respective physical domains.


\FloatBarrier
\section{Neural Operator Families and Deployment Characteristics}
\label{sec:operator_families}

The four families use distinct computational structures: Fourier transforms
(FNO)~\cite{li2021fno}, branch--trunk recombination
(DeepONet)~\cite{lu2021deeponet}, wavelet decomposition
(WNO)~\cite{tripura2023wno} and graph-spectral filtering with spatial aggregation
(Sp$^2$GNO)~\cite{sarkar2025sp2gno}. We summarize the evaluated implementations and their kernel sequences. Profiles at the matched Darcy
$141\times141$ operating point quantify the time spent in each class
(Supplementary Note~\ref{app:extended_profiling}).

\FloatBarrier
\subsection{Fourier neural operator}
\label{subsec:fno_form}
Let $v\in\mathcal{X}$ denote the input function and $u=\mathcal{G}_{\bm{\theta}}(v)\in\mathcal{Y}$
the predicted output field. The input is lifted pointwise to a latent representation
$z_0(x)=P(v(x),x)$ and propagated through $L$ Fourier layers,
\begin{equation}
z_{\ell+1}(x)
=
\sigma
\left(
W_{\ell} z_{\ell}(x)
+
\mathcal{F}^{-1}
\left[
R_{\ell}(k)\,
\mathcal{F}
\big(
z_{\ell}
\big)(k)
\right](x)
\right),
\label{eq:fno_layer}
\end{equation}
where $\mathcal{F}$ and $\mathcal{F}^{-1}$ are the forward and inverse Fourier transforms,
$R_{\ell}(k)$ is a learnable complex-valued spectral weight acting on a truncated set of
modes, $W_{\ell}z_{\ell}$ denotes the pointwise affine map, including its
bias, and $\sigma$ is GELU. Here $\mathcal{F}$ and $\mathcal{F}^{-1}$
denote the discrete real FFT and its inverse, with unretained coefficients
set to zero. Layers operate on the padded grid; the padding is removed
before the output projection $\hat{u}(x)=Q(z_L(x))$.

Each layer of Eq.~\eqref{eq:fno_layer} executes as
\begin{equation}
a_\ell=W_\ell z_\ell,\qquad
b_\ell=\mathcal{F}^{-1}[R_\ell\mathcal{F}(z_\ell)],\qquad
z_{\ell+1}=\sigma(a_\ell+b_\ell).
\label{eq:fno_runtime_path}
\end{equation}
The local and spectral branches share an input and are added before activation.
At the matched operating point, no kernel class exceeds $31\%$ of profiled
time: FFT accounts for $30.1\%$, elementwise operations for $30.1\%$,
movement for $21.4\%$ and dense products for $18.3\%$. Transform cost depends
on the padded length and the selected FFT implementation
(Section~\ref{sec:inversion}). The complex intermediate $\hat{z}_{\ell}=\mathcal{F}(z_{\ell})$
introduced by $\mathcal{F}$ in Eq.~\eqref{eq:fno_layer} also requires support
from the exporter and engine builder (Section~\ref{sec:reach}).

\FloatBarrier
\subsection{Deep operator network}
\label{subsec:deeponet_form}
DeepONet decomposes the operator into a branch network encoding the input function and a
trunk network evaluating a basis at the query coordinate. With
$\mathbf{b}(v)=[b_1(v),\dots,b_p(v)]^{\top}$ and $\mathbf{t}(x)=[t_1(x),\dots,t_p(x)]^{\top}$,
\begin{equation}
\hat{u}(x)
=
\sum_{i=1}^{p}
b_i(v)\,
t_i(x)+b_0
=
\mathbf{b}(v)^{\top}
\mathbf{t}(x)+b_0,
\label{eq:deeponet_prediction}
\end{equation}
where $p$ is the latent basis width and $b_0$ is the learned output bias.
The branch receives the input sampled at its sensor locations. The trunk
receives coordinates and, when enabled, their sinusoidal features.
For the scalar output fields evaluated here, inference executes as
\begin{equation}
v
\;\xrightarrow{\;\text{Branch}\;}
\mathbf{b}(v),
\qquad
x
\;\xrightarrow{\;\text{Trunk}\;}
\mathbf{t}(x),
\qquad
\big(
\mathbf{b}(v),
\mathbf{t}(x)
\big)
\;\xrightarrow{\;\text{Recombination}\;}
\hat{u}(x).
\label{eq:deeponet_runtime_path}
\end{equation}
Recombination includes the output bias in Eq.~\eqref{eq:deeponet_prediction}.
The branch and trunk contain dense layers and nonlinear activations,
followed by a dense contraction (Eq.~\eqref{eq:deeponet_runtime_path}). Dense GEMM accounts for
$83.1\%$ of kernel time at the matched point and $80$--$88\%$ across
configurations. The tested path exports and builds successfully and admits
all precision policies, including native FP16. Output-query count is its
workload stress axis. Structured-grid Sp$^2$GNO also admits all tested
precision policies.

\FloatBarrier
\subsection{Wavelet neural operator}
\label{subsec:wno_form}
WNO replaces the globally supported Fourier basis with a wavelet decomposition localized in
both space and frequency. A discrete wavelet transform splits the latent field into a
coarse approximation and detail coefficients at $J$ levels,
$\mathcal{W}(z_{\ell})=\{c_{\ell}^{(0)},d_{\ell}^{(1)},\dots,d_{\ell}^{(J)}\}$.
Here $c_{\ell}^{(0)}$ denotes the coarsest approximation. A learnable
operator acts on selected subspaces. In the released \texttt{WaveConv2d}, the coarse approximation and the three detail orientations at the final decomposition level are transformed. Other output detail levels are set to zero. Let $M_\ell$ denote this selection and learned mixing. With the parallel local branch used by \texttt{WNO2d.forward},
\begin{equation}
z_{\ell+1}=\sigma_\ell\!\left(W_\ell z_\ell+
\mathcal{W}^{-1}[M_\ell(\mathcal{W}(z_\ell))]\right),
\label{eq:wno_reconstruction}
\end{equation}
Here $W_\ell z_\ell$ includes the local affine bias, and $\sigma_\ell$ is
Mish except at the final wavelet layer, where it is the identity. The corresponding runtime paths are
\begin{equation}
a_\ell=W_\ell z_\ell,\qquad
b_\ell=\mathcal{W}^{-1}[M_\ell(\mathcal{W}(z_\ell))],\qquad
z_{\ell+1}=\sigma_\ell(a_\ell+b_\ell).
\label{eq:wno_runtime_path}
\end{equation}
The transform kernels are filter-bank convolutions. Convolution accounts for $80.6\%$ of profiled kernel time at the matched point and $50$--$86\%$ across configurations.

The released transform code creates DWT and inverse-DWT modules inside
\texttt{forward}. It moves them to the input device without setting their dtype. An earlier whole-model \texttt{.half()} cannot cast modules that do not yet exist. By contrast, registered floating-point buffers already in a model are cast. However, the inspected native-FP16 traces fail earlier, at \texttt{fc0}, because concatenating an FP32 coordinate grid produces an input dtype different from its FP16 weights. The dynamic-transform code is not the observed first failure. FP16-autocast non-finite outputs are a separate numerical failure, localized for Darcy sample~0 in Supplementary Note~\ref{app:wno_minimal_followup}.

\FloatBarrier
\subsection{Spatio-spectral graph neural operator}
\label{subsec:sp2gno_form}
Sp$^2$GNO combines graph-spectral filtering and neighborhood aggregation.
For the structured-grid implementation on $N$ nodes with $C$ channels,
let $U_K\in\mathbb{R}^{N\times K}$
contain the retained eigenvectors of the symmetric normalized graph
Laplacian $L$, so that $LU_K=U_K\Lambda_K$ and $U_K^{\top}U_K=I_K$.
The input is first lifted to latent node features. With $z_\ell\in\mathbb{R}^{N\times C}$, the two branches and their fusion are
\begin{equation}
\begin{aligned}
z_{\ell+1}^{(s)}&=\operatorname{LN}_\ell\!\left(
\operatorname{GELU}\!\left(U_K\mathcal{K}_\ell(U_K^{\top}z_\ell)
+z_\ell W_\ell+\mathbf{1}_N b_\ell^{\top}\right)\right),\\
z_{\ell+1}^{(p)}&=\Psi_\ell(E,w,\eta,z_\ell),\\
z_{\ell+1}&=\Phi\!\left([z_{\ell+1}^{(s)},z_{\ell+1}^{(p)}]\right).
\end{aligned}
\label{eq:sp2gno_layer}
\end{equation}
Here $E$ is the edge set and $K$ is the number of retained modes.
$\mathcal{K}_\ell$ mixes channels independently at each retained mode:
$[\mathcal{K}_\ell(\hat z)]_{k,o}=\sum_i R_{\ell,k,i,o}\hat z_{k,i}$.
The weights are learned per mode, rather than computed from its eigenvalue.
$W_\ell\in\mathbb{R}^{C\times C}$ is the local channel-mixing matrix, $b_\ell\in\mathbb{R}^{C}$ its bias, and $\mathbf{1}_N$ broadcasts the bias over nodes. $\operatorname{LN}_\ell$ is layer
normalization. The spatial operator $\Psi_\ell$ applies an affine feature
map, sums gated neighbor messages using edge weights $w$ and Lipschitz node
embeddings $\eta$, and normalizes each output feature vector by its
$L_2$ norm with the implementation's denominator floor. The brackets denote
channel concatenation. The affine fusion $\Phi$ is shared across layers
and has no subsequent activation in this implementation. An output projection maps the final latent features to the predicted physical field.

The spectral transform sequence within Eq.~\eqref{eq:sp2gno_layer} is
\begin{equation}
\hat z_\ell=U_K^{\top}z_\ell,\qquad
\tilde z_\ell=\mathcal{K}_\ell(\hat z_\ell),\qquad
q_\ell=U_K\tilde z_\ell.
\label{eq:sp2gno_runtime_path}
\end{equation}
The reconstructed field $q_\ell$ then enters the local addition, GELU and
layer normalization in Eq.~\eqref{eq:sp2gno_layer}. These equations describe
the Burgers and Darcy implementation. The heat-exchanger variants retain
the spectral--spatial branch organization but are separate architectures.
The spatial branch gathers and scatters node features over the edge set
(Eq.~\eqref{eq:sp2gno_layer}). Movement and materialization account
for $57.6\%$ of kernel time at the matched point, $43$--$58\%$ across grid
configurations and $57$--$60\%$ on the heat-exchanger mesh. The
$234$k-parameter checkpoint has the largest latency and working set at the
matched point. Edge-sized intermediates contribute to its allocation. At
$421^2$, peak CUDA allocation is $1{,}954.36$~MiB and separately measured peak
system RAM is $5{,}308$~MB, with no observed OOM boundary. The TensorRT build
stops at a fused scatter--multiply node in the spatial branch
(Section~\ref{sec:reach}). The spectral-only heat-exchanger variant omits spatial aggregation and
has lower movement cost and latency, as reported in the supplementary heat-exchanger records.

\begin{table}[!htbp]
\centering
\caption{Execution mechanisms, stress axes and expected precision sensitivity of the four operator families.}
\label{tab:operator_comparison}
\small
\hyphenpenalty=10000 \exhyphenpenalty=10000
\begin{threeparttable}
\setlength{\tabcolsep}{5pt}
\renewcommand{\arraystretch}{1.25}
\begin{tabularx}{\linewidth}{@{}llYYl@{}}
\toprule
\textbf{Family} & \textbf{Model} & \textbf{Dominant mechanism} &
\textbf{Stress axis} & \makecell{\textbf{Expected precision}\\\textbf{sensitivity}} \\
\midrule
Spectral         & FNO       & FFT/IFFT, spectral multiplication   & Spatial resolution   & High \\
Branch--trunk    & DeepONet  & Dense tensor ops, basis recombination & Output-query count & Moderate \\
Multiresolution  & WNO       & Wavelet decomposition, reconstruction & Spatial resolution & Moderate \\
Graph-based      & Sp$^2$GNO & Graph-spectral filtering, message passing & Graph size and connectivity & Implementation dependent \\
\bottomrule
\end{tabularx}
\begin{tablenotes}[flushleft]\footnotesize
\item The final column is an expectation formed from the mechanism, not a measurement. Section~\ref{sec:precision} tests it and finds the wavelet path, predicted here as moderate, to carry the largest reduced-precision perturbation of the four.
\end{tablenotes}
\end{threeparttable}
\end{table}
Table~\ref{tab:operator_comparison} summarizes these execution mechanisms
and their stress axes. The following measurements compare their observed
latency, memory, energy and precision support.


\FloatBarrier
\section{Deployment Benchmark Protocol}
\label{sec:benchmark_protocol}
This section specifies the workloads, execution modes, timing boundaries and
telemetry used to evaluate the four families.

\FloatBarrier
\subsection{Benchmark Matrix}
\label{subsec:benchmark_matrix}
Table~\ref{tab:benchmark_matrix} lists the evaluated families, workloads and
backends. Burgers and Darcy cover all four families across model scales,
resolutions and precision modes. The Sp$^2$GNO heat exchanger adds an
irregular-mesh virtual-sensing workload. Supplementary
Note~\ref{app:data_contract} specifies the datasets, partitions,
normalization and resolution ladders used in these comparisons.

\begin{table}[!htbp]
\centering
\caption{Workloads and backends evaluated for each operator family.}
\label{tab:benchmark_matrix}
\small
\begin{threeparttable}
\renewcommand{\arraystretch}{1.25}
\setlength{\tabcolsep}{8pt}
\begin{tabular}{@{}llll@{}}
\toprule
\textbf{Family} & \textbf{Mechanism} & \textbf{Problems} & \textbf{Backends} \\
\midrule
FNO       & Spectral FFT   & Burgers, Darcy                  & eager, TS, TRT$^{\dagger}$ \\
DeepONet  & Branch--trunk  & Burgers, Darcy                  & eager, TS, TRT \\
WNO       & Wavelet        & Burgers, Darcy                  & eager, TS$^{\dagger}$, TRT$^{\dagger}$ \\
Sp$^2$GNO & Graph-spectral & Burgers, Darcy, Heat Exchanger  & eager, TS, TRT$^{\dagger}$ \\
\bottomrule
\end{tabular}
\begin{tablenotes}[flushleft]\footnotesize
\item TS: TorchScript. TRT: ONNX--TensorRT. $^{\dagger}$: attempted and rejected at export or build. Precision policies are tested on Jetson; GH200 comparisons use FP32. The original Inductor probe failed at a common stack-level boundary; the compatible-stack follow-up is reported in Supplementary Note~\ref{app:inductor_minimal_followup}. This matrix covers the original paths; the real-valued FNO rewrite and Sp$^2$GNO ONNX Runtime CUDA probe are reported separately in Supplementary Note~\ref{app:backend_admission}.
\end{tablenotes}
\end{threeparttable}
\end{table}
\subsection{Deployment Platforms}
\label{subsec:deployment_platforms}
The NVIDIA Jetson Orin Nano~\cite{nvidia_jetson_orin_nano} is the near-asset
target, and the NVIDIA GH200 Grace Hopper~\cite{nvidia_gh200_whitepaper}
provides the server reference. Table~\ref{tab:platform_specs} compares their
hardware characteristics.

\begin{table}[!htbp]
\centering
\caption{Hardware specifications of the Jetson target and GH200 reference.}
\label{tab:platform_specs}
\small
\renewcommand{\arraystretch}{1.15}
\begin{tabular}{lll}
\toprule
\textbf{Attribute} &
\textbf{Jetson Orin Nano} &
\textbf{GH200} \\
\midrule

Deployment regime &
Near-asset edge deployment &
Server-class deployment \\

GPU architecture &
Ampere &
Hopper \\

Available memory &
8 GB LPDDR5 &
96 GB HBM3 \\

Memory bandwidth &
102 GB/s &
4 TB/s \\

Telemetry domain &
Module-level &
GPU-level \\

\bottomrule
\end{tabular}
\end{table}
Supplementary Note~\ref{app:platform_details} gives the hardware, software and
driver versions. Telemetry follows Section~\ref{subsec:telemetry_domains}.

\FloatBarrier
\subsection{Parameter counts and comparison units}
\label{subsec:parameter_units}
Parameter counts are the numbers of registered parameter-tensor entries,
excluding input banks, graph caches and activation memory. The FNO counter
treats one complex coefficient as one entry, whereas the other three
families use real coefficients. These totals are therefore not matched
real-scalar capacities. For example, the Darcy FNO count of $3{,}287{,}553$
entries corresponds to $6{,}564{,}353$ real scalar components. The counts
also describe registered parameters, not the number of coefficients used
by every executed kernel.
For Burgers, the FNO base checkpoint has $235{,}537$ tensor entries and
$456{,}721$ real components. Thus similar plotted entry counts do not imply
equal real-valued capacity. We compare the archived trained checkpoints,
with their held-out errors reported separately. Scale and resolution
sweeps remain distinct, as do short-run latency, sustained latency and
profiler-instrumented kernel time.

\FloatBarrier
\subsection{Runtime Configurations and Measurement Methodology}
\label{subsec:runtime_configurations}
For each checkpoint, we vary precision and backend while retaining the
recorded input bank and platform configuration.

\paragraph{Precision policy.}
We test FP32 strict, TF32, BF16 autocast, FP16 autocast and FP16 native
execution. FP32 strict is the reference for timing and numerical perturbation.
The arithmetic background is described in prior
work~\cite{kalamkar2019bfloat16,micikevicius2018mixedprecision}.
Autocast applies to the complete forward pass. Native half precision uses a
whole-model \texttt{.half()} cast, including registered floating-point buffers~\cite{pytorch25module}.
Modules created later inside \texttt{forward} are outside that cast
(Section~\ref{app:wno_precision}). The original precision sweep uses no operator-specific precision
exclusions. Admission follows Eq.~\eqref{eq:admission_gate}, with the observed
failure boundaries reported in Section~\ref{sec:precision}.

\paragraph{Two measurement classes.}
The timed request function takes a preloaded, device-resident batch-size-one tensor and returns a decoded physical-space output. This boundary represents the inference component of a virtual sensor that serves individual requests. Graph assembly, host-to-device transfer and metric computation occur outside the timed window. CUDA synchronization brackets each iteration. Regular Jetson sustained runs and the Sp$^2$GNO short-run sweep use a $20$~s warmup. FNO, DeepONet and WNO short-run sweeps use $30$ warmup iterations. These declared procedures initialize each workload without imposing identical thermal states.

We report short-run and sustained measurements separately. \emph{Short-run} measurements time a fixed number of synchronized forward passes after warmup and are reported with median and P95 statistics. They are the basis for the cross-family, model-scale, and resolution comparisons of Section~\ref{sec:inversion}. The latency and energy evidence of Section~\ref{sec:precision} is sustained.

\emph{Sustained} measurements hold a single configuration under continuous batch-size-one execution for a $120$~s window with concurrent module telemetry, and are the basis for all power, energy, thermal, and system-memory quantities reported in Section~\ref{sec:telemetry}. The regular short-run and sustained sweeps use $R=3$ repetitions. Their latency, power and energy entries are means of the corresponding per-repetition statistics. Probe and legacy measurements retain the separately stated repetition counts and timing conventions.\footnote{Short-run windows time $100$ passes. Module telemetry is sampled at $100$~ms. The regular sweeps use linear percentile interpolation (\texttt{numpy.percentile}, \texttt{method='linear'}). Backend probes retain the upper-middle median and rounded-index P95 conventions of Supplementary Note~\ref{app:backend_admission}; legacy allocator groups are specified in Table~\ref{tab:stack_sensitivity}.}

Across the $199$ Jetson sustained configurations with per-repetition records in the
archive (Supplementary Table~\ref{tab:repetitions}), the coefficient of
variation of median latency across repetitions exceeds $5\%$ for four of
them: three branch--trunk Burgers $2048$ reduced-precision rows and the
allocator-disabled arm of campaign C (observed, not prescribed).
Short and sustained measurements can differ in thermal state, clock behaviour and sampling window. Where both are available, they are labelled by measurement class.

We report variability as the coefficient of variation across three repetitions.
Latency ratios carry no confidence intervals. Per-configuration repetition
counts and CVs for Jetson are listed in Supplementary Table~\ref{tab:repetitions}; family-level results appear in Supplementary Notes~\ref{app:fno_supplementary}--\ref{app:sp2gno_supplementary}.

\paragraph{Allocator and timing boundary.}
The software-runtime component $s$ of $\mathcal{R}=(\mathcal{G}_\theta,q,p,b,s,h)$
includes the CUDA allocator configuration. Baseline timings use the default
caching allocator and exclude graph assembly, host-to-device transfer and
metric computation. Table~\ref{tab:stack_sensitivity} compares allocator
settings with checkpoint, graph, board and measurement class fixed.


\noindent
The timing boundary and allocator configuration are recorded separately. Table~\ref{tab:stack_sensitivity} retains the older single-pass measurements alongside the sustained campaign, and Section~\ref{app:allocator_campaign} gives the interleaved comparison. Measurements from different protocols or dates are not pooled into a single allocator effect.

\paragraph{Thermal state and repetition.}
The near-asset platform is operated in its highest-performance power mode with \texttt{jetson\_clocks} applied, which pins the CPU and GPU to their maximum operating frequencies and disables CPU idle states. The sustained campaign harness includes a preflight check of the power mode and pinned CPU/GPU frequencies; the configuration must be reapplied after reboot. Under sustained execution the larger workloads reach a temperature plateau near $74^\circ$C. The wavelet path stays at or below $66.6^\circ$C. These observations do not establish thermal throttling. Temperature traces alone do not distinguish thermal trips from power or clock limits. Short and sustained timing are separate measurement classes, and neither is assumed to bound the other. The repetition inventory also includes numerically rejected attempts, explicitly marked in Table~\ref{tab:repetitions}.

The protocol characterizes the recorded runtime paths. Cross-family differences also include preprocessing, selected checkpoints and implementation choices; cross-platform differences include software versions. These comparisons do not isolate architecture or hardware alone. Precision comparisons apply the stated whole-path policy on the software stack enumerated in Supplementary Note~\ref{app:platform_details}.

\FloatBarrier
\subsection{Telemetry and Profiling Infrastructure}
\label{subsec:telemetry_profiling}
Jetson telemetry uses \texttt{tegrastats}~\cite{nvidia_tegrastats} to record
module power, system RAM, temperature and utilization. The \vddin{} rail
covers the module, excluding unverified carrier-board and peripheral power.
Sustained statistics use the $120$~s measurement window and are averaged over
repetitions. With $\bar{P}_r$ denoting mean module power and $\Theta_r$
throughput in repetition $r$, reported power is $\tfrac{1}{R}\sum_r \bar{P}_r$
and energy per inference is $\tfrac{1}{R}\sum_r \bar{P}_r/\Theta_r$.

Archived FNO telemetry uses the final 120 seconds of logs with one-second
timestamps. This approximates the inference window. Heat-exchanger records
retain epoch timestamps and explicit inference boundaries for an exact join.
GH200 telemetry uses NVML~\cite{nvidia_nvml} and \texttt{nvidia-smi} to measure
the allocated GPU, as defined in Section~\ref{subsec:telemetry_domains}.

Memory behavior is evaluated through two complementary measurements. Platform-level memory utilization is obtained from the native telemetry interfaces described above and reflects the deployment-visible memory footprint of the runtime path. In addition, PyTorch~\cite{paszke2019pytorch} peak CUDA allocation is recorded as a tensor working-set diagnostic. These quantities capture different aspects of deployment behavior and are therefore reported separately throughout the benchmark. CUDA allocation labelled MB uses $2^{20}$ bytes per unit (MiB); system RAM retains the monitor's reported MB units. Module-level memory is reported as the peak of the \texttt{tegrastats} RAM series and CUDA memory as \texttt{torch.cuda.max\_memory\_allocated}, both over the measurement window.
Runtime-mechanism evidence is obtained through NVIDIA Nsight Systems~\cite{nvidia_nsight_systems} and NVIDIA Nsight Compute~\cite{nvidia_nsight_compute}. Nsight Systems supplies the operation-class view and Nsight Compute the per-kernel counters. Both are profiler-instrumented. Deployment latency comes from the synchronized inference harness. Durations printed in NCU tables are replay measurements and are not deployment latency.


\FloatBarrier
\section{Platform and Protocol Details}
\label{app:platform_details}

This section gives the platform details and training-data conventions that
complement the runtime protocol in Section~\ref{subsec:runtime_configurations},
including its 120~s sustained windows. Input banks contain $8$ samples for
FNO and DeepONet, $200$--$205$ for WNO and Sp$^2$GNO, and $310$ for the heat
exchanger. Each bank is fixed within its family. Supplementary
Notes~\ref{app:extended_profiling}--\ref{app:sp2gno_supplementary} report the
associated measurements. Code and Data Availability distinguish the earlier
release from the later measurement campaigns.

\FloatBarrier
\subsection{Near-asset deployment target: NVIDIA Jetson Orin Nano}
\label{app:platform_jetson}

The Jetson Orin Nano SUPER 8~GB developer kit is the primary edge deployment target used throughout the Results of the main text and the per-family records of Part~G. All Jetson measurements are collected under the MAXN\_SUPER power profile with \texttt{jetson\_clocks} enabled, and all module-level telemetry is obtained through \texttt{tegrastats} \vddin{} samples, following the near-asset interpretation of Section~\ref{subsec:telemetry_domains}. Table~\ref{tab:platform} summarizes the hardware and software environment.

\begin{table}[!htbp]
\centering
\caption{Jetson hardware, software and operating configuration.}
\label{tab:platform}
\small
\hyphenpenalty=10000 \exhyphenpenalty=10000
\setlength{\tabcolsep}{5pt}
\renewcommand{\arraystretch}{1.05}
\begin{threeparttable}
\begin{tabular}{@{}p{0.28\textwidth}p{0.66\textwidth}@{}}
\toprule
CPU & 6-core Arm Cortex-A78AE, up to 1.7~GHz in MAXN\_SUPER mode \\
CPU cache hierarchy & 64~KiB L1I + 64~KiB L1D per core; 256~KiB L2 per core; 2~MiB L3 per instance, 4~MiB total visible \\
\addlinespace[3pt]
GPU & NVIDIA Ampere, 1024 CUDA cores, 32 Tensor Cores, up to 1020~MHz in MAXN\_SUPER mode \\
GPU compute capability & 8.7 \\
GPU SMs & 8 \\
GPU L2 cache & 2~MiB \\
On-chip memory per SM & 164~KiB reported by CUDA \texttt{sharedMemPerMultiprocessor} \\
Shared memory / block & 48~KiB default; up to 163~KiB opt-in \\
\addlinespace[3pt]
Memory & 8~GB LPDDR5 unified memory \\
Memory interface & 128-bit, 102~GB/s peak bandwidth in MAXN\_SUPER mode \\
\addlinespace[3pt]
Software stack & Jetson Linux L4T R36.4.7, CUDA 12.6, cuDNN, PyTorch 2.5.0 (NVIDIA build \texttt{2.5.0a0+872d972e41.nv24.08}) \\
OS & Ubuntu 22.04 (Jetson Linux) \\
Inference backend & PyTorch eager and TorchScript \\
Power / clock mode & MAXN\_SUPER with \texttt{jetson\_clocks} enabled \\
Deployment power regime & sub-25W near-asset target; module-level power interpreted through \texttt{tegrastats} \vddin{} telemetry \\
\bottomrule
\end{tabular}
\begin{tablenotes}[flushleft]\footnotesize
\item Specifications combine the NVIDIA data sheet, CPU system queries and CUDA device attributes. On-chip memory is reported per SM; it does not imply a fixed exposed L1 capacity. Clock configuration is described in the runtime protocol.
\end{tablenotes}
\end{threeparttable}
\end{table}
\subsection{Server-reference target: NVIDIA GH200 on Delta AI}
\label{app:platform_gh200}

The Delta AI GH200 platform provides the server-reference regime used in Section~\ref{subsec:gh200_telemetry}. Measurements are executed inside a single Slurm-managed inference process that holds one allocated GPU for the duration of the sustained window. GPU-level telemetry is collected through \texttt{nvidia-smi}/NVML rather than through module-level \vddin{}, and, consistent with the telemetry-domain framing of Section~\ref{subsec:telemetry_domains}, its physical interpretation is distinct from the Jetson near-asset target. Table~\ref{tab:delta_ai_platform} summarizes the corresponding platform.

\begin{table}[!htbp]
\centering
\caption{Delta AI GH200 hardware and software configuration. Measurements use batch-size-one inference and GPU-level telemetry.}
\label{tab:delta_ai_platform}
\small
\hyphenpenalty=10000 \exhyphenpenalty=10000
\setlength{\tabcolsep}{5pt}
\renewcommand{\arraystretch}{1.05}
\begin{tabular}{@{}p{0.30\textwidth}p{0.62\textwidth}@{}}
\toprule
System & Delta AI GH200 node \\
GPU & GH200 Hopper GPU (96~GB HBM3); Grace CPU memory is 120~GB per superchip~\cite{deltaaihardware}. The environment summary reports 97{,}871~MiB GPU memory via \texttt{nvidia-smi} in the measured jobs \\
Driver / CUDA & NVIDIA driver 595.71.05; CUDA 12.8 driver stack; PyTorch 2.11.0+cu128 runtime \\
Job model & Slurm batch job; one allocated GPU, one Python process, batch-size-one inference \\
Telemetry & GPU-level \texttt{nvidia-smi}/NVML power, utilization, memory residency, clocks, and temperature \\
Energy semantics & GPU-level server-reference energy proxy; not module-level energy directly interchangeable with Jetson \texttt{tegrastats} \vddin{} \\
\bottomrule
\end{tabular}
\end{table}
\subsection{Software-substitution notes}
\label{app:software_substitutions}

Two software substitutions are applied on the GH200 runtime path for the Sp$^2$GNO Heat Exchanger configuration used in Section~\ref{subsec:gh200_telemetry}. The \texttt{torch-cluster} \texttt{knn\_graph} operator, which is unavailable in the aarch64 build environment used on the host, is replaced by a \texttt{scipy} \texttt{cKDTree} neighborhood construction that returns the same edge index set. Separately, the \texttt{FrigateConv.propagate} call from the reference implementation is replaced by an equivalent manual \texttt{scatter\_add} to accommodate the PyG 2.6 API surface. Both substitutions preserve the executed tensor shapes and the numerical compute path of the Sp$^2$GNO forward pass. Their separate effect on latency, telemetry, and memory was not measured, so the heat exchanger comparison of Section~\ref{subsec:gh200_telemetry} is read as spanning a joint change of platform, software stack, and aggregation implementation rather than as isolating a hardware cause. The Jetson measurements use the reference implementation.

\FloatBarrier
\subsection{Benchmark problems and data contract}
\label{app:data_contract}
The following definitions specify each benchmark's generating distribution,
training and test partitions, sampling grid and normalization.

\subsubsection{Burgers (1D)}
The Burgers benchmark uses the standard viscous Burgers dataset of Li et al.~\cite{li2021fno} (\texttt{burgers\_data\_\allowbreak R10.mat}). The task is to learn the operator mapping the initial condition $u_0(x)$ to the solution $u(x, t{=}1)$ of the one-dimensional viscous Burgers equation on the unit torus with viscosity $\nu = 0.1$ and periodic boundary conditions. Initial conditions are sampled from the Gaussian random field $\mu = \mathcal{N}\!\left(0,\, 625\,(-\Delta + 25I)^{-2}\right)$. The dataset contains 2{,}048 input--output pairs generated at spatial resolution 8{,}192. The resolution ladder $r \in \{512, 1024, 2048, 4096, 8192\}$ used in the main-text model-scale, resolution and precision comparisons uses family-specific subsampling of this native grid.

The recovered FNO and DeepONet loaders use rounded, endpoint-inclusive linspace indices, whereas the WNO Burgers loader uses a fixed stride. Shared source trajectories therefore do not imply identical discrete sampling grids.

We use 1{,}638 samples for training, 205 for checkpoint selection, and the remaining 205 as the held-out set for held-out error evaluation, under the fixed split of Fig.~\ref{fig:benchmark_protocol}. This split specifies the source sample partition. It does not establish independence from model selection: the FNO checkpoint manifest selects seeds by median test error, while the DeepONet manifest selects by best validation error. FNO reported test errors must be interpreted conditional on that selection.

\subsubsection{Darcy (2D)}
The Darcy benchmark uses the standard piecewise-constant Darcy flow dataset of Li et al.~\cite{li2021fno} (\path{piececonst_r421_N1024_smooth1.mat} and \path{piececonst_r421_N1024_smooth2.mat}). The task is to learn the mapping from the permeability coefficient $a(x)$ to the pressure field $u(x)$ satisfying $-\nabla\!\cdot\!\left(a(x)\nabla u(x)\right) = f(x)$ on the unit square with zero Dirichlet boundary conditions and constant forcing $f \equiv 1$. Coefficients are piecewise constant, generated as the pushforward of the Gaussian random field $\mathcal{N}\!\left(0, (-\Delta + 9I)^{-2}\right)$ under a thresholding map that assigns the value 12 on the positive part and 3 on the negative part. Each file contains 1{,}024 samples at native resolution $421 \times 421$. The resolution ladder $\{85, 141, 211, 281, 421\}$ (per side) uses resolution-specific index selection.

In the released WNO path, indices are \texttt{round(linspace(0,420,res))}; at $281$ points, the $280$ source-index gaps consist of $140$ gaps of one and $140$ of two. This is rounded-index subsampling, not a constant-stride uniform source grid. The WNO coordinate channel instead uses $j/280$, so it differs from the selected physical location $\operatorname{round}(1.5j)/420$ by at most $1/840$ per axis (one third of the nominal target spacing). The effect on prediction error has not been isolated. These implementation findings apply to this WNO path. They do not establish the coordinate policy of every other family.

Training draws from \texttt{smooth1} and the held-out error evaluation from \texttt{smooth2}.

For FNO and DeepONet, this uses 922 training samples (with a further 102 samples of \texttt{smooth1} held out for checkpoint selection) and the full 1{,}024 samples of \texttt{smooth2} for held-out error evaluation.

WNO and Sp$^2$GNO instead use the first 900 samples of \texttt{smooth1} for training, the next 100 for checkpoint selection, and the first 200 samples of \texttt{smooth2} for held-out error evaluation. Both partitions are fixed, train-only-normalized subsets of the same two files, and each partition is shared by the two families that use it and the two partitions are never mixed.

\subsubsection{Heat Exchanger (irregular mesh)}
The Heat Exchanger case study instantiates the VIRSO configuration of the companion architectural study~\cite{howes2026virso}, a Sp$^2$GNO-family spectral--spatial graph operator evaluated here purely as an executed runtime path. The underlying data are generated with ANSYS Fluent RANS simulations of a wavy-insert heat exchanger (a dimpled cylindrical channel with a wavy tape insert) from which a fixed two-dimensional axial cross-section is extracted and discretized at 3{,}977 mesh nodes. The input consists of two scalar inlet conditions together with a 100-point axial heat-source profile (102 values in total), and the output consists of four coupled fields (pressure and three velocity components) on the interior mesh, corresponding to a sparse-to-dense reconstruction ratio of approximately $156{:}1$.

The dataset follows the 80/20 train/test partition of~\cite{howes2026virso}, with 310 held-out test samples used for held-out error evaluation, and all three deployed checkpoints (full 10-layer, spectral-only, and 2-layer) share a fixed $k{=}30$ KNN graph constructed on the mesh nodes. Full geometry, solver, and architecture details are provided in~\cite{howes2026virso}. The present benchmark treats these checkpoints as admitted request paths and does not modify their training procedure.

\subsubsection{Normalization convention}
Normalization uses training-split statistics and the family-specific transformations described below. These transformations are retained at evaluation and deployment. Held-out error and FP32-relative perturbation are evaluated after decoding to physical output space. They measure different quantities: prediction error against the target and the change introduced by an execution policy, respectively.

In the released WNO Darcy code, \texttt{UnitGaussianNormalizer} receives $[N,r,r]$ input and target tensors, reduces the sample axis (\texttt{dim=0}) only, and preserves spatially indexed statistics. It uses \texttt{torch.std} with its default sample correction and $\epsilon=10^{-5}$; encoding is $(x-\mu)/(\sigma+\epsilon)$ and decoding reverses it.

The recovered FNO and DeepONet normalizers flatten the sample and spatial dimensions while retaining the final channel dimension, use population standard deviation (\texttt{unbiased=False}), clamp it below at $10^{-6}$, and add $10^{-6}$ in the encoding denominator.

For the heat exchanger, the inlet conditions and heat-source profile use Gaussian normalization. Each of the four output channels uses a separate affine range normalization to $[-1,1]$, with its minimum and maximum computed across the training samples and mesh nodes. The same channel-wise map decodes the predicted pressure and velocity fields.

The recovered Darcy $141^2$ FNO and DeepONet banks are tensor-identical, but their inputs are not identical to the WNO bank after reversing its binary-permeability encoding. The field illustration therefore compares policies within each family, not outputs on a verified common discrete input. The source-data inventory records current normalizer and input identities separately from the original run metadata.

\FloatBarrier
\section{Deployment-Backend Admission: Protocol and Measured Effect}
\label{app:backend_admission}

Table~\ref{tab:backend_admission} locates the first recorded boundary in tracing, export or engine building for each base checkpoint. The protocol below explains how those outcomes were obtained and separates compiler support from measured inference speed.

\begin{table}[!tp]
\centering
\caption{Original backend-probe support for the base Burgers $r=2048$ and Darcy $141\times141$
checkpoints at FP32. Success requires complete export and execution with
numerical admission (Eq.~\ref{eq:admission_gate}). Failure locations and diagnostics
refer to the software stack in Methods.}
\label{tab:backend_admission}
\small
\begin{threeparttable}
\setlength{\tabcolsep}{6pt}
\renewcommand{\arraystretch}{1.2}
\begin{tabular}{@{}llcccl@{}}
\toprule
\textbf{Runtime path} & \textbf{Mechanism} &
\makecell{\textbf{Torch-}\\\textbf{Script}\tnote{d}} &
\makecell{\texttt{torch.}\\\texttt{compile}\tnote{e}} &
\makecell{\textbf{ONNX}\\$\rightarrow$\textbf{TRT}} &
\textbf{Boundary reached} \\
\midrule
FNO       & Spectral FFT    & Success & Fail & Fail             & ONNX exporter\tnote{a} \\
DeepONet  & Branch--trunk   & Success & Fail & \textbf{Success} & --- \\
WNO       & Wavelet         & Fail    & Fail & Fail             & Reference transform\tnote{b} \\
Sp$^2$GNO & Graph-spectral  & Success & Fail & Fail             & TensorRT engine build\tnote{c} \\
\bottomrule
\end{tabular}
\begin{tablenotes}[flushleft]\footnotesize
\item Outcomes agree across both workloads.
\item[a] Unsupported real-FFT export.
\item[b] NumPy/tensor comparison in the wavelet padding helper.
\item[c] Spatial-convolution stride-layout rejection at $2$, $4$ and $6$~GB workspace.
\item[d] Tracing; scripting is not used.
\item[e] All eight original attempts fail at the same Triton import. The compatible-stack follow-up is reported in Supplementary Note~\ref{app:inductor_minimal_followup}.
\end{tablenotes}
\end{threeparttable}
\end{table}

Section~\ref{sec:reach} reports the admission outcome of the backend probe in Table~\ref{tab:backend_admission}. This appendix supplies the protocol under which that probe was collected, the within-run ratios for the admitted backends, and the implications for backend selection. The probe applies the admission criterion of Eq.~\eqref{eq:admission_gate} to the deployment toolchain rather than to the datatype, and covers all four operator families at the two matched operating points used throughout the paper, Burgers $r=2048$ and Darcy $141\times141$.

\textit{Protocol scope.} These measurements were collected by a separate harness that uses a five-iteration warmup and twenty timed iterations in a single run, and that does not assert the clock-pinning preflight of Section~\ref{subsec:runtime_configurations}. The toolchain is TensorRT $10.7.0.23$ against CUDA $12.6$ under the JetPack build of Table~\ref{tab:platform}, with engines produced by \texttt{trtexec} and ONNX graphs exported at opset~17. The eager baselines have run-to-run CVs of $1.6$--$19.0\%$. Backend speed-ups use the eager baseline from the same probe run; the regular short-run and sustained measurements are reported separately.

The backend failures occur at different stages: FNO stops during ONNX export,
WNO during tracing and Sp$^2$GNO during TensorRT tactic selection
(Table~\ref{tab:backend_admission}). The graph diagnostics identify different
nodes for the two workloads. All eight \texttt{torch.compile} attempts stop
before operator-specific lowering with
\texttt{ImportError: cannot import name 'triton\_key'}. This shared environment
failure left Inductor support unassessed in that probe; Supplementary Note~\ref{app:inductor_minimal_followup} reports the compatible-stack follow-up.

\FloatBarrier
\subsection{Admitted Backends and Their Measured Effect}
\label{app:backend_measured}

Table~\ref{tab:backend_measured} compares each admitted backend with eager execution in the same probe. This comparison uses the probe timing protocol; sustained measurements are reported in Supplementary Note~\ref{app:eager_campaign}.

\begin{table}[!htbp]
\centering
\caption{FP32 latency speed-up relative to eager execution within the same backend-probe run. Admitted paths correspond to Table~\ref{tab:backend_admission}.}
\label{tab:backend_measured}
\small
\begin{threeparttable}
\begin{tabular}{@{}llrrl@{}}
\toprule
\textbf{Family} & \textbf{Backend} & \textbf{Burgers $r{=}2048$} & \textbf{Darcy $141{\times}141$} & \textbf{Numerical check} \\

\midrule
FNO & TorchScript & $1.49\times$ & $1.16\times$ & --- \\
DeepONet & TorchScript & $1.21\times$ & $1.57\times$ & --- \\
DeepONet & TensorRT & $\mathbf{3.80\times}$ & $\mathbf{3.84\times}$ & finite; rel-$L_2$ $3\times10^{-4}$, $1\times10^{-4}$ \\
Sp$^2$GNO & TorchScript (trace) & $1.98\times$ & $1.09\times$ & --- \\
\bottomrule
\end{tabular}
\begin{tablenotes}[flushleft]\footnotesize
\item Ratios use the eager baseline in the same probe. Median is the upper middle of $20$ samples; P95 uses index $\mathrm{round}(0.95(n-1))$. Default TensorRT FP32 builds permit TF32. These probes are separate from the sustained protocol.
\end{tablenotes}
\end{threeparttable}

\end{table}

Within the probe protocol, DeepONet's TensorRT engine is $3.8\times$ faster than eager at both operating points. It is $3.1\times$ faster than TorchScript on Burgers and $2.4\times$ on Darcy. The outputs are finite, with relative $L_2$ differences of $3\times10^{-4}$ and $1\times10^{-4}$ from eager FP32. Supplementary Note~\ref{app:eager_campaign} reports the separate sustained measurements used in the main text.

\FloatBarrier
\subsection{Implications for Backend Selection}
\label{app:backend_corrections}

The probe establishes the backend choices used in the per-family records.
WNO tracing fails at the reference-library boundary in
Table~\ref{tab:backend_admission}. Sp$^2$GNO tracing succeeds and improves
latency by $1.98\times$ on Burgers $r=2048$ and $1.09\times$ on Darcy
$141\times141$. We retain eager execution as the reporting baseline.
A separate traced artefact for each checkpoint and cache is a valid
alternative because every resolution rung already has its own checkpoint.
Determining the fastest admitted backend at each rung requires matched
numerical checks and timing banks.


\FloatBarrier
\section{Backend-matched sustained measurements}
\label{app:eager_campaign}

Table~\ref{tab:eager_campaign} compares sustained eager execution on Jetson
and GH200. Twelve Jetson runs cover two families and two workloads with
$R=3$, $20$~s warmup, a $120$~s window, \texttt{tegrastats} at $100$~ms and
pinned clocks. The table includes the corresponding TorchScript timings.
Latency is the mean of repetition medians, power is mean \vddin{}, and
energy is computed per repetition as power divided by throughput.

\begin{table}[!htbp]
\centering
\caption{Sustained Jetson latency, power and energy under eager and TensorRT execution ($R=3$), with TorchScript latency for comparison. The cross-platform ratio $s$ compares Jetson eager with GH200 eager.}
\label{tab:eager_campaign}
\small
\begin{tabular}{@{}llrrrrrrr@{}}
\toprule
Family & Workload & \makecell{Eager\\(ms)} & CV & \makecell{TS\\(ms)} & \makecell{Eager/\\TS} & \makecell{Power\\(W)} & \makecell{Energy\\(J/inf)} & $s$ \\
\midrule
FNO      & Burgers $2048$  & 5.031 & 1.0\% & 3.399 & 1.48 &  9.92 & 0.050 & 2.15 \\
FNO      & Darcy $141^2$   & 8.227 & 0.5\% & 7.599 & 1.08 & 20.90 & 0.173 & 2.75 \\
DeepONet & Burgers $2048$  & 2.443 & 0.6\% & 1.674 & 1.46 & 13.50 & 0.036 & 2.35 \\
DeepONet & Darcy $141^2$   & 9.427 & 0.4\% & 8.450 & 1.12 & 20.19 & 0.195 & 8.25 \\
\bottomrule
\midrule
\multicolumn{9}{@{}l}{\emph{TensorRT engine, same protocol (campaign B):}} \\
DeepONet & Burgers $2048$ & 0.449 & 1.6\% & 1.674 & 0.27 & 18.75 & 0.0086 & -- \\
DeepONet & Darcy $141^2$   & 4.102 & 0.3\% & 8.450 & 0.49 & 22.37 & 0.092 & -- \\
\end{tabular}
\end{table}

These eager measurements provide the backend-matched inputs for the cross-platform analysis in Section~\ref{app:eager_fit}. The model definition and comparison with the original mixed-backend fit are given in Section~\ref{subsec:mechanism_law}.

Under the sustained protocol, the TensorRT engine is $5.4\times$ (Burgers) and $2.3\times$ (Darcy $141^2$) faster than eager, and $3.7\times$ and $2.1\times$ faster than TorchScript. These sustained comparisons are used in the main text. The shorter probe measurements remain in Table~\ref{tab:backend_measured}. The engines
are the ones built by the probe (TensorRT~10.7, opset~17, static shapes,
default \texttt{trtexec} settings). The input is sample~0 of the family's
request bank. The runner times each \texttt{execute\_async\_v3} call with
\texttt{perf\_counter} after stream synchronisation, and
\texttt{tegrastats} wraps the process at $100$~ms. The corresponding FNO and DeepONet sustained PyTorch campaigns also repeat bank sample~0. This removes a presumed input-selection difference for those comparisons, but the TensorRT default TF32 policy differs from strict FP32, and framework, synchronization and output-boundary costs still require explicit accounting. The ratios describe the measured endpoints, rather than an isolated compiler effect.

\FloatBarrier
\subsection{Real-valued spectral block at the sustained protocol}
\label{app:realgemm_campaign}

Darcy $141^2$, base checkpoint (\texttt{darcy\_fno\_base\_r141\_seed0}),
modes $16\times16$, width $40$, padding $9$ (padded transform length $150$;
retained DFT rows $32$, columns $16$). The rewritten block reproduces the
complex implementation on bank sample~0 to $8.5\times10^{-8}$ relative $L_2$
(CPU) and $8.7\times10^{-8}$ (CUDA), TF32 off. Two TensorRT~10.7 engines were
built from the opset-17 export (\texttt{trtexec} defaults; \texttt{--noTF32}),
$26.19$ and $26.12$~MiB plan files and $26.5$~MiB device memory each. The resulting sustained rows are in
Table~\ref{tab:realgemm_campaign}, and the graph contains
\texttt{MatMul}~$\times81$, \texttt{Transpose}~$\times35$, \texttt{Add}~$\times31$,
\texttt{Slice}~$\times19$, \texttt{Sub}~$\times19$ and no transform or complex
operator.

\begin{table}[!htbp]
\centering
\caption{Real-valued Fourier operator at the sustained protocol ($R=3$,
$20$~s warmup, $120$~s window, \texttt{tegrastats} $100$~ms, clocks pinned),
against the complex-valued rows measured under the same protocol. Accuracy is
on the common first-$200$ Darcy \texttt{smooth2} partition. The second error
column is against the complex FP32 eager output of the same checkpoint.}
\label{tab:realgemm_campaign}
\small
\begin{tabular}{@{}lrrrrr@{}}
\toprule
Path & \makecell{Median\\(ms)} & CV & \makecell{Power\\(W)} & \makecell{rel-$L_2$\\vs truth} & \makecell{rel-$L_2$ vs\\complex FP32} \\
\midrule
Complex, TorchScript FP32 (reference row) & 7.599 & 0.10\% & 21.53 & $1.607\times10^{-2}$ & -- \\
Complex, eager FP32 (campaign A)         & 8.227 & 0.5\%  & 20.90 & $1.607\times10^{-2}$ & $0$ \\
Complex, eager TF32                       & --    & --     & --    & $1.607\times10^{-2}$ & $3.4\times10^{-5}$ \\
Real-valued, eager FP32 (TF32 off)        & 14.032 & 1.43\% & 18.81 & $1.607\times10^{-2}$ & $9.2\times10^{-8}$ \\
Real-valued, eager, TF32 on               & --    & --     & --    & $1.607\times10^{-2}$ & $9.3\times10^{-5}$ \\
Real-valued, TensorRT engine, TF32        & 6.062 & 0.13\% & 18.38 & $1.607\times10^{-2}$ & $1.0\times10^{-4}$ \\
Real-valued, TensorRT engine, \texttt{--noTF32} & 6.171 & 0.04\% & 18.91 & $1.607\times10^{-2}$ & $1.2\times10^{-7}$ \\
\bottomrule
\end{tabular}
\end{table}

A preliminary feasibility run (single run, the
$281^2$-trained checkpoint, random input, clocks not asserted) reported
latency parity ($1.05\times$) and a sixfold TF32 sensitivity against a
float64 reference; under the sustained protocol, on the matched checkpoint and held-out
partition, the engine is $1.25\times$ faster than the TorchScript row with TF32 permitted and $1.23\times$ with TF32 disabled, and
the TF32 sensitivity is threefold against the FP32 reference. The main text
reports the protocol values. These original numerical checks used batch four for eager and batch one for TensorRT; Supplementary Note~\ref{app:inductor_minimal_followup} provides a matched batch-one comparison including TorchScript.

\FloatBarrier
\subsection{Relationship to the published VIRSO preprint}
\label{app:virso_overlap}
VIRSO~\cite{howes2026virso} introduces the irregular-domain reconstruction model and already reports embedded inference for the same heat-exchanger application. Its Table~6 gives full, spectral-only and two-layer mean latencies of $562.92$, $58.77$ and $104.03$\,ms, respectively, with reported powers of $7.58$, $7.06$ and $7.51$\,W. Those results use its $310$-sample test-set evaluation. The present paper evaluates retained models under the stated preloaded-input and sustained-window protocol, including whole-path precision policies and an interleaved allocator comparison. The earlier paper's complete device settings are not established by its published table, so the different measurements cannot isolate a power-mode or implementation effect between studies. We report no cross-paper acceleration ratio. Reused model and data assets are application inputs to this study, not independent evidence for a new reconstruction architecture.

\FloatBarrier
\subsection{Allocator pair under the sustained protocol}
\label{app:allocator_campaign}

The $5.7\times$ allocator effect quoted in the main text was measured on the
heat-exchanger full path (FP32, $3{,}977$ nodes) with the two allocator arms
interleaved in one session (on, off, on, off, on, off), $R=3$ per arm, through
a copy of the archive harness whose only change is that the allocator setting
is taken from the environment rather than coupled to the audit flag;
\texttt{VIRSO\_ALLOCATOR\_AUDIT}$=1$ and \texttt{max\_split\_size\_mb}$=64$ in
both arms, $20$~s warmup, $\geq 120$~s window, \texttt{tegrastats} $100$~ms,
clocks pinned. Caching enabled: $61.19$, $61.14$, $61.11$~ms (CV $0.07\%$, module power $18.2$--$18.4$~W). Caching disabled: $286.3$, $348.2$,
$407.6$~ms (CV $17.5\%$, rising monotonically across repetitions; module
power $10.5$--$12.0$~W, the path spending most of its time in allocation
rather than in kernels). The single-pass matched pair of the long-form
manuscript ($631.97$ against $82.56$~ms) is retained in the carried-over
stack-sensitivity table for provenance. The sustained pair is the value the
main text reports.

\FloatBarrier
\subsection{Backend-matched forecasting fit: the fourteen points}
\label{app:eager_fit}

The regression relates the Jetson-to-GH200 latency ratio to the Jetson kernel-time share assigned to movement and dense matrix multiplication. It uses 14 structured-grid configurations for fitting and three heat-exchanger variants for held-out evaluation. Section~\ref{subsec:mechanism_law} defines the model and evaluation metrics.

The fit quoted in the main text uses the Jetson eager rows above for the
Fourier and branch--trunk configurations and the archive's eager rows for the
wavelet and graph-spectral configurations, against the GH200 eager rows. The
branch--trunk Darcy $141^2$ large configuration carries the eager/TorchScript
factor of its base configuration ($1.12$). Its recovered eager records use $100$ timed passes rather than the sustained protocol. The fit and held-out factors are reproducible from the per-configuration latency and kernel-share records. Fit: $\beta = 1.67$ (percentile
bootstrap $95\%$ interval $[0.46, 2.99]$, $10{,}000$ resamples),
$R^2 = 0.30$, worst held-out residual $2.13\times$ (heat-exchanger
spectral-only). Subgroup fits: Darcy configurations $R^2 = 0.76$ (held-out
worst $3.1\times$), Burgers configurations $R^2 = 0.14$; adding the logarithm
of near-asset latency as a second regressor gives $R^2 = 0.76$ with a positive
$\varphi$ coefficient. This regressor is mathematically coupled to the response, $\log s=\log J-\log G$. The increase in $R^2$ is not independent causal evidence for workload size. The fit is exploratory: a protocol timestamp predating inspection of outcomes has not been established.

Excluding the imputed DeepONet Darcy-large row from the printed data gives $\beta=1.316$ and $R^2=0.210$.

The ordinary row bootstrap does not account for dependence within families or resolution sweeps.

Leaving out one family at a time from the printed 14-point table gives $R^2=0.276$ (DeepONet excluded), $0.239$ (FNO), $0.418$ (Sp$^2$GNO) and $0.337$ (WNO), with slopes from $1.447$ to $2.705$. These are in-sample sensitivity fits, not held-out family predictions. None reaches the stated $0.6$ threshold. The fourteen configurations entering the fit are listed
in Table~\ref{tab:eager_fit_points}.

\begin{table}[!htbp]
\centering
\caption{Configurations used in the backend-matched regression. $\varphi$ is the movement plus dense-GEMM share of profiled kernel time. $s$ is Jetson eager divided by GH200 eager sustained median latency.}
\label{tab:eager_fit_points}
\small
\begin{tabular}{@{}lrr@{}}
\toprule
Configuration & $\varphi$ (\%) & $s$ \\
\midrule
FNO Burgers r2048 & 30.2 & 2.15 \\
FNO Darcy 141 & 39.7 & 2.75 \\
DeepONet Burgers r2048 & 81.1 & 2.35 \\
DeepONet Darcy 141 & 83.5 & 8.25 \\
DeepONet Darcy 141 large & 88.2 & 16.62 \\
WNO Burgers r2048 & 33.9 & 3.34 \\
WNO Darcy 141 & 14.3 & 3.07 \\
WNO Darcy 141 large & 10.3 & 2.91 \\
Sp2GNO Burgers small & 52.6 & 2.28 \\
Sp2GNO Burgers base & 72.9 & 2.23 \\
Sp2GNO Burgers large & 56.5 & 2.23 \\
Sp2GNO Darcy 141 small & 67.2 & 11.77 \\
Sp2GNO Darcy 141 base & 82.1 & 9.78 \\
Sp2GNO Darcy 141 large & 68.2 & 16.00 \\
\bottomrule
\end{tabular}
\end{table}


\FloatBarrier
\section{Repetition Counts and Dispersion of Jetson Sustained Configurations}
\label{app:repetitions}

Table~\ref{tab:repetitions} lists the Jetson sustained configurations in the archive, including the TensorRT engine rows of campaign B, the real-valued Fourier rows of campaign D and the allocator pair of campaign C, with its repetition count $R$, the mean of the $R$ repetition medians and their coefficient of variation. This is an attempted-run inventory, not an inventory of numerically admitted paths. The original inventory aggregates 597 repetition records into 199 configurations. The nine additional WNO cost runs are reported separately in Table~\ref{tab:wno_repair_cost}. GH200 measurements are reported separately in Table~\ref{tab:gh200_telemetry}. Their separate source-data inventory contains $27$ configurations and $81$ repetition records, with per-configuration CVs. WNO FP16-autocast rows marked $\dagger$ have non-finite outputs (\texttt{validity\_status=nonfinite}) and are excluded from deployment comparisons. Configurations whose CV exceeds $5\%$ are marked $\ast$.

\small
\FloatBarrier
\begin{longtable}{@{}llrrr@{}}
\caption{Repetition count and dispersion of attempted Jetson sustained configurations; $\dagger$ denotes numerical rejection.}\label{tab:repetitions}\\
\toprule Family & Configuration & $R$ & Mean of medians (ms) & CV (\%) \\ \midrule \endfirsthead
\toprule Family & Configuration & $R$ & Mean of medians (ms) & CV (\%) \\ \midrule \endhead
\bottomrule \endfoot
DeepONet & \texttt{burgers\_base\_bf16\_autocast} & 3 & 1.769 & 5.04$^{\ast}$ \\
DeepONet & \texttt{burgers\_base\_fp16\_autocast} & 3 & 1.847 & 8.73$^{\ast}$ \\
DeepONet & \texttt{burgers\_base\_fp16\_native} & 3 & 1.234 & 1.64 \\
DeepONet & \texttt{burgers\_base\_fp32} & 3 & 1.676 & 2.70 \\
DeepONet & \texttt{burgers\_base\_fp32\_strict} & 3 & 1.674 & 2.03 \\
DeepONet & \texttt{burgers\_base\_r2048\_eager\_fp32\_strict} & 3 & 2.443 & 0.61 \\
DeepONet & \texttt{burgers\_base\_r2048\_tensorrt\_fp32} & 3 & 0.449 & 1.55 \\
DeepONet & \texttt{burgers\_base\_tf32} & 3 & 1.251 & 5.37$^{\ast}$ \\
DeepONet & \texttt{burgers\_r4096\_bf16\_autocast} & 3 & 1.959 & 0.98 \\
DeepONet & \texttt{burgers\_r4096\_fp16\_autocast} & 3 & 1.741 & 1.05 \\
DeepONet & \texttt{burgers\_r4096\_fp16\_native} & 3 & 1.275 & 2.37 \\
DeepONet & \texttt{burgers\_r4096\_fp32\_strict} & 3 & 2.449 & 1.04 \\
DeepONet & \texttt{burgers\_r4096\_tf32} & 3 & 1.594 & 0.17 \\
DeepONet & \texttt{burgers\_r8192\_bf16\_autocast} & 3 & 2.375 & 0.33 \\
DeepONet & \texttt{burgers\_r8192\_fp16\_autocast} & 3 & 2.499 & 1.45 \\
DeepONet & \texttt{burgers\_r8192\_fp16\_native} & 3 & 1.710 & 0.72 \\
DeepONet & \texttt{burgers\_r8192\_fp32\_strict} & 3 & 3.841 & 0.02 \\
DeepONet & \texttt{burgers\_r8192\_tf32} & 3 & 2.243 & 1.48 \\
DeepONet & \texttt{darcy\_base\_r141\_eager\_fp32\_strict} & 3 & 9.427 & 0.40 \\
DeepONet & \texttt{darcy\_base\_r141\_tensorrt\_fp32} & 3 & 4.102 & 0.32 \\
DeepONet & \texttt{darcy\_large\_r141\_bf16\_autocast} & 3 & 8.608 & 1.46 \\
DeepONet & \texttt{darcy\_large\_r141\_fp16\_autocast} & 3 & 8.422 & 1.43 \\
DeepONet & \texttt{darcy\_large\_r141\_fp16\_native} & 3 & 6.111 & 0.16 \\
DeepONet & \texttt{darcy\_large\_r141\_fp32\_strict} & 3 & 21.944 & 0.21 \\
DeepONet & \texttt{darcy\_large\_r141\_tf32} & 3 & 9.738 & 0.52 \\
DeepONet & \texttt{darcy\_r141\_bf16\_autocast} & 3 & 4.464 & 1.19 \\
DeepONet & \texttt{darcy\_r141\_fp16\_autocast} & 3 & 4.356 & 2.60 \\
DeepONet & \texttt{darcy\_r141\_fp16\_native} & 3 & 3.342 & 0.70 \\
DeepONet & \texttt{darcy\_r141\_fp32\_strict} & 3 & 8.450 & 0.16 \\
DeepONet & \texttt{darcy\_r141\_tf32} & 3 & 4.641 & 0.30 \\
DeepONet & \texttt{darcy\_r281\_bf16\_autocast} & 3 & 24.829 & 0.41 \\
DeepONet & \texttt{darcy\_r281\_fp16\_autocast} & 3 & 24.225 & 0.18 \\
DeepONet & \texttt{darcy\_r281\_fp16\_native} & 3 & 10.242 & 0.10 \\
DeepONet & \texttt{darcy\_r281\_fp16nat} & 3 & 10.248 & 0.28 \\
DeepONet & \texttt{darcy\_r281\_fp32} & 3 & 29.771 & 0.41 \\
DeepONet & \texttt{darcy\_r281\_fp32\_strict} & 3 & 29.847 & 0.55 \\
DeepONet & \texttt{darcy\_r281\_tf32} & 3 & 15.774 & 0.19 \\
DeepONet & \texttt{darcy\_r421\_bf16\_autocast} & 3 & 54.747 & 0.06 \\
DeepONet & \texttt{darcy\_r421\_fp16\_autocast} & 3 & 53.870 & 0.05 \\
DeepONet & \texttt{darcy\_r421\_fp16\_native} & 3 & 21.766 & 0.36 \\
DeepONet & \texttt{darcy\_r421\_fp32\_strict} & 3 & 66.017 & 0.06 \\
DeepONet & \texttt{darcy\_r421\_tf32} & 3 & 34.171 & 0.11 \\
FNO & \texttt{burgers\_base\_r2048} & 3 & 3.417 & 2.51 \\
FNO & \texttt{burgers\_base\_r2048\_eager\_fp32\_strict} & 3 & 5.031 & 1.02 \\
FNO & \texttt{burgers\_base\_r2048\_fp32\_strict} & 3 & 3.399 & 2.81 \\
FNO & \texttt{burgers\_base\_r2048\_tf32} & 3 & 3.214 & 3.28 \\
FNO & \texttt{burgers\_base\_r8192\_fp32\_strict} & 3 & 4.598 & 0.21 \\
FNO & \texttt{burgers\_base\_r8192\_tf32} & 3 & 3.335 & 0.21 \\
FNO & \texttt{darcy\_base\_on421\_frontier\_fp32\_strict} & 3 & 82.871 & 0.09 \\
FNO & \texttt{darcy\_base\_on421\_frontier\_tf32} & 3 & 77.921 & 0.01 \\
FNO & \texttt{darcy\_base\_r141\_eager\_fp32\_strict} & 3 & 8.227 & 0.55 \\
FNO & \texttt{darcy\_base\_r141\_fp32\_strict} & 3 & 7.599 & 0.10 \\
FNO & \texttt{darcy\_base\_r141\_tf32} & 3 & 6.654 & 0.16 \\
FNO & \texttt{darcy\_base\_r211\_fp32\_strict} & 3 & 15.591 & 0.05 \\
FNO & \texttt{darcy\_base\_r211\_tf32} & 3 & 14.313 & 0.18 \\
FNO & \texttt{darcy\_base\_r281} & 3 & 33.423 & 1.00 \\
FNO & \texttt{darcy\_base\_r281\_fp32\_strict} & 3 & 34.101 & 0.11 \\
FNO & \texttt{darcy\_base\_r281\_tf32} & 3 & 31.379 & 0.34 \\
FNO & \texttt{darcy\_base\_r421\_fp32\_strict} & 3 & 83.711 & 0.14 \\
FNO & \texttt{darcy\_base\_r421\_tf32} & 3 & 77.885 & 0.12 \\
FNO & \texttt{darcy\_base\_r85\_fp32\_strict} & 3 & 5.050 & 0.37 \\
FNO & \texttt{darcy\_base\_r85\_tf32} & 3 & 4.728 & 0.19 \\
FNO & \texttt{darcy\_large\_on421\_frontier\_fp32\_strict} & 3 & 197.729 & 0.39 \\
FNO & \texttt{darcy\_large\_on421\_frontier\_tf32} & 3 & 183.001 & 0.03 \\
FNO & \texttt{darcy\_large\_r141\_fp32\_strict} & 3 & 27.082 & 0.04 \\
FNO & \texttt{darcy\_large\_r141\_tf32} & 3 & 25.345 & 0.47 \\
FNO-realGEMM & \texttt{darcy\_base\_r141\_realgemm\_eager\_fp32\_strict} & 3 & 14.032 & 1.43 \\
FNO-realGEMM & \texttt{darcy\_base\_r141\_realgemm\_trt\_notf32} & 3 & 6.171 & 0.04 \\
FNO-realGEMM & \texttt{darcy\_base\_r141\_realgemm\_trt\_tf32} & 3 & 6.062 & 0.13 \\
HeatExch & \texttt{sustained120\_full\_bf16} & 3 & 84.408 & 0.18 \\
HeatExch & \texttt{sustained120\_full\_fp16\_autocast} & 3 & 67.173 & 0.26 \\
HeatExch & \texttt{sustained120\_full\_fp32} & 3 & 61.571 & 0.22 \\
HeatExch & \texttt{sustained120\_full\_tf32} & 3 & 60.295 & 0.17 \\
HeatExch & \texttt{sustained120\_layer2\_bf16} & 3 & 18.203 & 0.53 \\
HeatExch & \texttt{sustained120\_layer2\_fp16\_autocast} & 3 & 15.028 & 0.42 \\
HeatExch & \texttt{sustained120\_layer2\_fp32} & 3 & 13.431 & 0.20 \\
HeatExch & \texttt{sustained120\_layer2\_tf32} & 3 & 13.169 & 0.23 \\
HeatExch & \texttt{sustained120\_spectral\_bf16} & 3 & 12.678 & 3.41 \\
HeatExch & \texttt{sustained120\_spectral\_fp16\_autocast} & 3 & 12.745 & 4.67 \\
HeatExch & \texttt{sustained120\_spectral\_fp32} & 3 & 9.756 & 3.92 \\
HeatExch & \texttt{sustained120\_spectral\_tf32} & 3 & 10.045 & 3.17 \\
HeatExch-alloc & \texttt{sustained120\_alloc\_off\_full\_fp32} & 3 & 347.385 & 17.46$^{\ast}$ \\
HeatExch-alloc & \texttt{sustained120\_alloc\_on\_full\_fp32} & 3 & 61.149 & 0.07 \\
Sp2GNO & \texttt{sp2gno\_burgers\_base\_r1024\_bf16\_autocast} & 3 & 16.182 & 4.28 \\
Sp2GNO & \texttt{sp2gno\_burgers\_base\_r1024\_fp16\_autocast} & 3 & 16.152 & 3.25 \\
Sp2GNO & \texttt{sp2gno\_burgers\_base\_r1024\_fp16\_native} & 3 & 12.615 & 2.42 \\
Sp2GNO & \texttt{sp2gno\_burgers\_base\_r1024\_fp32\_strict} & 3 & 12.268 & 2.37 \\
Sp2GNO & \texttt{sp2gno\_burgers\_base\_r1024\_tf32} & 3 & 11.987 & 0.32 \\
Sp2GNO & \texttt{sp2gno\_burgers\_base\_r512\_bf16\_autocast} & 3 & 16.045 & 1.45 \\
Sp2GNO & \texttt{sp2gno\_burgers\_base\_r512\_fp16\_autocast} & 3 & 15.977 & 0.10 \\
Sp2GNO & \texttt{sp2gno\_burgers\_base\_r512\_fp16\_native} & 3 & 12.080 & 1.28 \\
Sp2GNO & \texttt{sp2gno\_burgers\_base\_r512\_fp32\_strict} & 3 & 12.408 & 0.80 \\
Sp2GNO & \texttt{sp2gno\_burgers\_base\_r512\_tf32} & 3 & 12.241 & 2.92 \\
Sp2GNO & \texttt{sp2gno\_burgers\_base\_r8192\_bf16\_autocast} & 3 & 22.998 & 0.19 \\
Sp2GNO & \texttt{sp2gno\_burgers\_base\_r8192\_fp16\_autocast} & 3 & 19.317 & 0.22 \\
Sp2GNO & \texttt{sp2gno\_burgers\_base\_r8192\_fp16\_native} & 3 & 14.369 & 0.44 \\
Sp2GNO & \texttt{sp2gno\_burgers\_base\_r8192\_fp32\_strict} & 3 & 17.106 & 0.22 \\
Sp2GNO & \texttt{sp2gno\_burgers\_base\_r8192\_tf32} & 3 & 17.245 & 0.11 \\
Sp2GNO & \texttt{sp2gno\_burgers\_base\_s2048\_bf16\_autocast} & 3 & 15.952 & 2.12 \\
Sp2GNO & \texttt{sp2gno\_burgers\_base\_s2048\_fp16\_autocast} & 3 & 15.753 & 0.85 \\
Sp2GNO & \texttt{sp2gno\_burgers\_base\_s2048\_fp16\_native} & 3 & 12.367 & 2.33 \\
Sp2GNO & \texttt{sp2gno\_burgers\_base\_s2048\_fp32\_strict} & 3 & 11.895 & 0.42 \\
Sp2GNO & \texttt{sp2gno\_burgers\_base\_s2048\_tf32} & 3 & 12.082 & 0.73 \\
Sp2GNO & \texttt{sp2gno\_burgers\_base\_s4096\_bf16\_autocast} & 3 & 16.135 & 3.23 \\
Sp2GNO & \texttt{sp2gno\_burgers\_base\_s4096\_fp16\_autocast} & 3 & 16.525 & 2.27 \\
Sp2GNO & \texttt{sp2gno\_burgers\_base\_s4096\_fp16\_native} & 3 & 12.349 & 1.31 \\
Sp2GNO & \texttt{sp2gno\_burgers\_base\_s4096\_fp32\_strict} & 3 & 12.131 & 1.09 \\
Sp2GNO & \texttt{sp2gno\_burgers\_base\_s4096\_tf32} & 3 & 12.376 & 0.39 \\
Sp2GNO & \texttt{sp2gno\_burgers\_large\_s2048\_bf16\_autocast} & 3 & 15.805 & 1.23 \\
Sp2GNO & \texttt{sp2gno\_burgers\_large\_s2048\_fp16\_autocast} & 3 & 15.647 & 1.14 \\
Sp2GNO & \texttt{sp2gno\_burgers\_large\_s2048\_fp16\_native} & 3 & 12.510 & 0.47 \\
Sp2GNO & \texttt{sp2gno\_burgers\_large\_s2048\_fp32\_strict} & 3 & 12.035 & 0.27 \\
Sp2GNO & \texttt{sp2gno\_burgers\_large\_s2048\_tf32} & 3 & 12.317 & 0.85 \\
Sp2GNO & \texttt{sp2gno\_burgers\_small\_s2048\_bf16\_autocast} & 3 & 15.966 & 2.93 \\
Sp2GNO & \texttt{sp2gno\_burgers\_small\_s2048\_fp16\_autocast} & 3 & 16.004 & 2.82 \\
Sp2GNO & \texttt{sp2gno\_burgers\_small\_s2048\_fp16\_native} & 3 & 12.913 & 0.80 \\
Sp2GNO & \texttt{sp2gno\_burgers\_small\_s2048\_fp32\_strict} & 3 & 12.042 & 0.96 \\
Sp2GNO & \texttt{sp2gno\_burgers\_small\_s2048\_tf32} & 3 & 12.178 & 1.37 \\
Sp2GNO & \texttt{sp2gno\_darcy\_base\_r141\_bf16\_autocast} & 3 & 109.403 & 0.11 \\
Sp2GNO & \texttt{sp2gno\_darcy\_base\_r141\_fp16\_autocast} & 3 & 91.974 & 0.09 \\
Sp2GNO & \texttt{sp2gno\_darcy\_base\_r141\_fp16\_native} & 3 & 72.557 & 0.11 \\
Sp2GNO & \texttt{sp2gno\_darcy\_base\_r141\_fp32\_strict} & 3 & 82.346 & 0.06 \\
Sp2GNO & \texttt{sp2gno\_darcy\_base\_r141\_tf32} & 3 & 90.391 & 0.12 \\
Sp2GNO & \texttt{sp2gno\_darcy\_base\_r211\_bf16\_autocast} & 3 & 245.539 & 0.19 \\
Sp2GNO & \texttt{sp2gno\_darcy\_base\_r211\_fp16\_autocast} & 3 & 207.361 & 0.09 \\
Sp2GNO & \texttt{sp2gno\_darcy\_base\_r211\_fp16\_native} & 3 & 163.113 & 0.11 \\
Sp2GNO & \texttt{sp2gno\_darcy\_base\_r211\_fp32\_strict} & 3 & 184.546 & 0.03 \\
Sp2GNO & \texttt{sp2gno\_darcy\_base\_r211\_tf32} & 3 & 204.890 & 0.06 \\
Sp2GNO & \texttt{sp2gno\_darcy\_base\_r281\_bf16\_autocast} & 3 & 441.627 & 0.09 \\
Sp2GNO & \texttt{sp2gno\_darcy\_base\_r281\_fp16\_autocast} & 3 & 373.879 & 0.01 \\
Sp2GNO & \texttt{sp2gno\_darcy\_base\_r281\_fp16\_native} & 3 & 291.128 & 0.01 \\
Sp2GNO & \texttt{sp2gno\_darcy\_base\_r281\_fp32\_strict} & 3 & 332.982 & 0.02 \\
Sp2GNO & \texttt{sp2gno\_darcy\_base\_r281\_tf32} & 3 & 367.809 & 0.14 \\
Sp2GNO & \texttt{sp2gno\_darcy\_base\_r421\_bf16\_autocast} & 3 & 987.975 & 0.03 \\
Sp2GNO & \texttt{sp2gno\_darcy\_base\_r421\_fp16\_autocast} & 3 & 838.030 & 0.01 \\
Sp2GNO & \texttt{sp2gno\_darcy\_base\_r421\_fp16\_native} & 3 & 658.723 & 0.10 \\
Sp2GNO & \texttt{sp2gno\_darcy\_base\_r421\_fp32\_strict} & 3 & 752.347 & 0.04 \\
Sp2GNO & \texttt{sp2gno\_darcy\_base\_r421\_tf32} & 3 & 830.577 & 0.09 \\
Sp2GNO & \texttt{sp2gno\_darcy\_base\_r85\_bf16\_autocast} & 3 & 42.890 & 0.13 \\
Sp2GNO & \texttt{sp2gno\_darcy\_base\_r85\_fp16\_autocast} & 3 & 34.657 & 0.15 \\
Sp2GNO & \texttt{sp2gno\_darcy\_base\_r85\_fp16\_native} & 3 & 27.023 & 0.12 \\
Sp2GNO & \texttt{sp2gno\_darcy\_base\_r85\_fp32\_strict} & 3 & 31.042 & 0.14 \\
Sp2GNO & \texttt{sp2gno\_darcy\_base\_r85\_tf32} & 3 & 30.775 & 0.16 \\
Sp2GNO & \texttt{sp2gno\_darcy\_large\_r141\_bf16\_autocast} & 3 & 176.694 & 0.24 \\
Sp2GNO & \texttt{sp2gno\_darcy\_large\_r141\_fp16\_autocast} & 3 & 138.711 & 0.03 \\
Sp2GNO & \texttt{sp2gno\_darcy\_large\_r141\_fp16\_native} & 3 & 116.945 & 0.12 \\
Sp2GNO & \texttt{sp2gno\_darcy\_large\_r141\_fp32\_strict} & 3 & 128.583 & 0.08 \\
Sp2GNO & \texttt{sp2gno\_darcy\_large\_r141\_tf32} & 3 & 137.605 & 0.10 \\
Sp2GNO & \texttt{sp2gno\_darcy\_small\_r141\_bf16\_autocast} & 3 & 114.315 & 0.05 \\
Sp2GNO & \texttt{sp2gno\_darcy\_small\_r141\_fp16\_autocast} & 3 & 94.697 & 0.04 \\
Sp2GNO & \texttt{sp2gno\_darcy\_small\_r141\_fp16\_native} & 3 & 77.179 & 0.22 \\
Sp2GNO & \texttt{sp2gno\_darcy\_small\_r141\_fp32\_strict} & 3 & 84.459 & 0.05 \\
Sp2GNO & \texttt{sp2gno\_darcy\_small\_r141\_tf32} & 3 & 93.339 & 0.02 \\
WNO & \texttt{wno\_burgers\_base\_r1024\_bf16\_autocast} & 3 & 48.848 & 2.27 \\
WNO & \texttt{wno\_burgers\_base\_r1024\_fp16\_autocast} & 3 & 48.002 & 3.25 \\
WNO & \texttt{wno\_burgers\_base\_r1024\_fp32\_strict} & 3 & 44.281 & 2.07 \\
WNO & \texttt{wno\_burgers\_base\_r1024\_tf32} & 3 & 43.701 & 3.03 \\
WNO & \texttt{wno\_burgers\_base\_r2048} & 3 & 48.885 & 1.52 \\
WNO & \texttt{wno\_burgers\_base\_r2048\_bf16\_autocast} & 3 & 54.002 & 1.96 \\
WNO & \texttt{wno\_burgers\_base\_r2048\_fp16\_autocast} & 3 & 53.809 & 0.62 \\
WNO & \texttt{wno\_burgers\_base\_r2048\_fp32\_strict} & 3 & 48.654 & 2.91 \\
WNO & \texttt{wno\_burgers\_base\_r2048\_tf32} & 3 & 49.202 & 2.29 \\
WNO & \texttt{wno\_burgers\_base\_r4096\_bf16\_autocast} & 3 & 60.947 & 2.38 \\
WNO & \texttt{wno\_burgers\_base\_r4096\_fp16\_autocast} & 3 & 59.052 & 4.14 \\
WNO & \texttt{wno\_burgers\_base\_r4096\_fp32\_strict} & 3 & 54.971 & 2.89 \\
WNO & \texttt{wno\_burgers\_base\_r4096\_tf32} & 3 & 54.877 & 2.97 \\
WNO & \texttt{wno\_burgers\_base\_r512\_bf16\_autocast} & 3 & 43.144 & 3.07 \\
WNO & \texttt{wno\_burgers\_base\_r512\_fp16\_autocast}$^{\dagger}$ & 3 & 41.016 & 2.15 \\
WNO & \texttt{wno\_burgers\_base\_r512\_fp32\_strict} & 3 & 39.173 & 1.26 \\
WNO & \texttt{wno\_burgers\_base\_r512\_tf32} & 3 & 39.365 & 2.60 \\
WNO & \texttt{wno\_burgers\_base\_r8192\_bf16\_autocast} & 3 & 64.715 & 2.42 \\
WNO & \texttt{wno\_burgers\_base\_r8192\_fp16\_autocast} & 3 & 66.375 & 1.10 \\
WNO & \texttt{wno\_burgers\_base\_r8192\_fp32\_strict} & 3 & 60.588 & 1.77 \\
WNO & \texttt{wno\_burgers\_base\_r8192\_tf32} & 3 & 60.678 & 3.39 \\
WNO & \texttt{wno\_darcy\_base\_r141\_bf16\_autocast} & 3 & 64.488 & 1.07 \\
WNO & \texttt{wno\_darcy\_base\_r141\_fp16\_autocast}$^{\dagger}$ & 3 & 66.327 & 3.22 \\
WNO & \texttt{wno\_darcy\_base\_r141\_fp32\_strict} & 3 & 70.199 & 1.36 \\
WNO & \texttt{wno\_darcy\_base\_r141\_tf32} & 3 & 70.214 & 0.68 \\
WNO & \texttt{wno\_darcy\_base\_r211\_bf16\_autocast} & 3 & 77.687 & 1.59 \\
WNO & \texttt{wno\_darcy\_base\_r211\_fp16\_autocast}$^{\dagger}$ & 3 & 79.279 & 2.94 \\
WNO & \texttt{wno\_darcy\_base\_r211\_fp32\_strict} & 3 & 81.541 & 0.76 \\
WNO & \texttt{wno\_darcy\_base\_r211\_tf32} & 3 & 81.392 & 0.90 \\
WNO & \texttt{wno\_darcy\_base\_r281} & 3 & 89.204 & 0.29 \\
WNO & \texttt{wno\_darcy\_base\_r281\_bf16\_autocast} & 3 & 81.411 & 1.32 \\
WNO & \texttt{wno\_darcy\_base\_r281\_fp16\_autocast}$^{\dagger}$ & 3 & 83.258 & 2.47 \\
WNO & \texttt{wno\_darcy\_base\_r281\_fp32\_strict} & 3 & 89.211 & 1.08 \\
WNO & \texttt{wno\_darcy\_base\_r281\_tf32} & 3 & 89.842 & 1.59 \\
WNO & \texttt{wno\_darcy\_base\_r421\_bf16\_autocast} & 3 & 114.642 & 1.84 \\
WNO & \texttt{wno\_darcy\_base\_r421\_fp16\_autocast}$^{\dagger}$ & 3 & 114.163 & 0.62 \\
WNO & \texttt{wno\_darcy\_base\_r421\_fp32\_strict} & 3 & 127.281 & 0.38 \\
WNO & \texttt{wno\_darcy\_base\_r421\_tf32} & 3 & 127.023 & 0.21 \\
WNO & \texttt{wno\_darcy\_base\_r85\_bf16\_autocast} & 3 & 66.279 & 0.96 \\
WNO & \texttt{wno\_darcy\_base\_r85\_fp16\_autocast}$^{\dagger}$ & 3 & 64.832 & 1.87 \\
WNO & \texttt{wno\_darcy\_base\_r85\_fp32\_strict} & 3 & 68.768 & 2.46 \\
WNO & \texttt{wno\_darcy\_base\_r85\_tf32} & 3 & 68.134 & 1.47 \\
WNO & \texttt{wno\_darcy\_large\_r141\_bf16\_autocast} & 3 & 67.451 & 0.59 \\
WNO & \texttt{wno\_darcy\_large\_r141\_fp16\_autocast}$^{\dagger}$ & 3 & 67.444 & 3.53 \\
WNO & \texttt{wno\_darcy\_large\_r141\_fp32\_strict} & 3 & 76.124 & 1.87 \\
WNO & \texttt{wno\_darcy\_large\_r141\_tf32} & 3 & 75.942 & 2.09 \\
\end{longtable}
\noindent $^{\ast}$ CV above $5\%$.


\FloatBarrier
\section*{B. Deployment cost}

\FloatBarrier
\section{Deployed cost and workload scaling}
\label{app:deployed_cost}

\FloatBarrier
\subsection{Deployed cost does not follow parameter count}
\label{subsec:cross_family_landscape}

Table~\ref{tab:inversion} places checkpoint size beside measured latency and allocation at a common Darcy grid. The main-text scaling figure extends this comparison across model sizes and both workloads.

\begin{table}[!tp]
\centering
\caption{Checkpoint metrics and deployment cost at Darcy $141^2$ on the Jetson Orin Nano.
Parameters count tensor entries, with one entry per complex FNO coefficient. Ranks (1 = best) compare sustained latency and short-run peak CUDA allocation.}
\label{tab:inversion}
\small
\begin{threeparttable}
\setlength{\tabcolsep}{5pt}
\begin{tabular}{@{}lrrrcrcl@{}}
\toprule
Family & Parameters & \makecell{Held-out\\rel.\ $L_2$} & \makecell{Sustained\\latency} & rank & \makecell{Working\\set} & rank & Compiled engine \\
\midrule
FNO       & $3{,}287{,}553$ & $1.6\times10^{-2}$ & $7.599\,$ms & \textbf{1} & $50.6\,$MiB & 2 & no: exporter, \texttt{aten::fft\_rfft2} \\
DeepONet  & $2{,}639{,}361$ & $7.1\times10^{-2}$ & $8.450\,$ms & 2 & $59.8\,$MiB & 3 & \textbf{yes}: $4.10\,$ms sustained \\
WNO       &   $232{,}001$ & $5.2\times10^{-2}$ & $70.199\,$ms & 3 & $29.4\,$MiB & \textbf{1} & no: reference wavelet library \\
Sp$^2$GNO &   $234{,}371$ & $9.7\times10^{-3}$ & $82.346\,$ms & 4 & $229.2\,$MiB & 4 & no: engine builder, stride check \\
\bottomrule
\end{tabular}
\begin{tablenotes}[flushleft]
\footnotesize
\item Compiled-engine outcomes refer to the unmodified ONNX--TensorRT path.
The real-valued FNO rewrite is reported separately in Table~\ref{tab:realgemm_campaign}.
\end{tablenotes}
\end{threeparttable}
\end{table}

Panels a and b of Fig.~\ref{fig:deployment_overview} place all twenty-four admitted (family, scale, problem) operating points on a common parameter-count axis. 

The cross-family comparison shows a spread of more than an order of magnitude among checkpoints with similar reported tensor-entry counts. These are not equal real-scalar budgets (Section~\ref{subsec:parameter_units}). On Burgers, three of the four base checkpoints sit within 234--242k parameters, yet median latency ranges from 3.2~ms (FNO) through 12.2~ms (Sp$^2$GNO) to 48.1~ms (WNO). DeepONet has roughly twice the reported entry count and is the fastest at 1.7~ms. Its real-scalar count is close to that of FNO. On Darcy, the base FNO and DeepONet configurations execute at 6.7~ms and 8.4~ms respectively despite the DeepONet checkpoint carrying roughly 80\% of the FNO parameter budget, while the base WNO and Sp$^2$GNO checkpoints, both under 240k parameters, execute at 69.7~ms and 81.9~ms. Parameter count therefore does not, on its own, explain the observed deployment behavior. The measured paths differ in their executed operations and workloads.

The scale sweeps show sublinear changes in latency with model capacity. On Burgers, WNO and Sp$^2$GNO are largely insensitive to model capacity, remaining near 48~ms and 12~ms across a $10\times$ span of parameter counts, while FNO stays essentially flat between Small and Base at 3.2~ms and rises only for the Large variant (4.3~ms). DeepONet exhibits the steepest response ($1.1 \to 1.7 \to 4.4$~ms), yet even that slope remains substantially shallower than the corresponding growth in parameters. 

Across the four Darcy scale sweeps the endpoint log--log elasticity of median latency to parameter count, taken from Small to Large, stays between $0.07$ and $0.77$, measured between the endpoints of each sweep. On Darcy, FNO and DeepONet both climb sharply with capacity ($5.9 \to 6.7 \to 25.1$~ms and $2.7 \to 8.4 \to 22.1$~ms respectively), while WNO grows more modestly and Sp$^2$GNO non-monotonically. Sp$^2$GNO on Darcy notably descends from Small to Base (84.5 to 81.9~ms) before rising to 128.8~ms at Large, indicating that graph parameter count and executed cost are only loosely coupled under the measured graph runtime path.

Comparable latency also need not imply comparable parameterization: base FNO and base DeepONet on Darcy execute within two milliseconds of each other although the FNO checkpoint carries roughly 25\% more parameters, and large FNO reaches 25.1~ms with nearly four times the parameters of large DeepONet at 22.1~ms. These examples extend the differences visible in the base checkpoints.

These comparisons use TorchScript for FNO and DeepONet and eager for WNO and Sp$^2$GNO. The graph path also has a faster traced implementation (Supplementary Note~\ref{app:backend_admission}). Backend choice contributes to the reported spread: TorchScript is $1.51\times$ faster than eager for FNO and $1.50\times$ for DeepONet at this operating point. 

For the three base checkpoints with similar reported tensor-entry counts (FNO, WNO and Sp$^2$GNO), eager execution gives a latency range of $4.8$--$48.1$~ms, a factor of $10.0$ rather than $15.1$ under the reported backends. Across all four families, the eager range is $2.5$--$48.1$~ms ($19.2\times$), compared with $1.7$--$48.1$~ms ($28.8\times$) under the reported backends. Eager execution narrows the FNO-to-Sp$^2$GNO gap from $3.9\times$ to $2.6\times$. Both backend comparisons retain an order-of-magnitude spread. Supplementary Notes~\ref{app:fno_supplementary}--\ref{app:sp2gno_supplementary} provide eager values for every point in Fig.~\ref{fig:deployment_overview}.

\FloatBarrier
\subsection{Deployed Cost Conditioned on Predictive Error}
\label{subsec:accuracy_conditioned}

Table~\ref{tab:accuracy_cost} pairs short-run latency with held-out decoded-space
relative $L_2$ error at the matched operating points. The checkpoints were
selected independently for each family, without tuning to a common error.
Per-checkpoint errors are listed in Supplementary
Notes~\ref{app:fno_supplementary}--\ref{app:sp2gno_supplementary}.

\begin{table}[!htbp]
\centering
\caption{Held-out error and short-run FP32 latency at the matched Burgers and Darcy operating points.}
\label{tab:accuracy_cost}
\small
\begin{threeparttable}
\renewcommand{\arraystretch}{1.15}
\setlength{\tabcolsep}{6pt}
\begin{tabular}{@{}llrrr@{}}
\toprule
\textbf{Problem} & \textbf{Operator} & \textbf{Params} &
\textbf{Held-out rel-$L_2$} & \textbf{Median (ms)}\tnote{a} \\
\midrule
\multirow{4}{*}{Burgers $r=2048$}
& FNO       &   235,537 & $8.5\times10^{-4}$ &  3.3 \\
& DeepONet  &   461,313 & $1.9\times10^{-2}$ &  1.7 \\
& WNO       &   242,457 & $2.2\times10^{-2}$ & 48.1 \\
& Sp$^2$GNO &   234,347 & $5.3\times10^{-3}$ & 12.2 \\
\cmidrule(lr){1-5}
\multirow{4}{*}{Darcy $141\times141$\tnote{b}}
& FNO       & 3,287,553 & $1.6\times10^{-2}$ &  6.7 \\
& DeepONet  & 2,639,361 & $7.1\times10^{-2}$ &  8.1 \\
& WNO       &   232,001 & $5.2\times10^{-2}$ & 69.7 \\
& Sp$^2$GNO &   234,371 & $9.7\times10^{-3}$ & 81.9 \\
\bottomrule
\end{tabular}
\begin{tablenotes}[flushleft]\footnotesize
\item Resolution-group checkpoints from Fig.~\ref{fig:deployment_overview}c,d. Error is the mean decoded relative $L_2$; latency follows the short-run protocol. Parameter-count conventions are defined in Methods.
\item[a] Scale-group latency differs by at most $0.3$~ms.
\item[b] First $200$ Darcy test samples. Shared sample IDs do not imply identical preprocessing or accuracy-matched training.
\end{tablenotes}
\end{threeparttable}
\end{table}

The joint comparison shows distinct accuracy and cost rankings. On Burgers,
DeepONet has roughly twice the parameters and the second-largest error, yet
executes fastest. On Darcy, FNO is faster and more accurate than the tested
DeepONet and WNO checkpoints, while Sp$^2$GNO combines the smallest error
with the largest latency.

The error and cost columns serve different application requirements. For
example, the DeepONet checkpoint combines broad precision support with the
largest held-out Darcy error in this comparison. Application tolerances
determine whether that trade-off is acceptable.

The original Darcy gate used the full 1024 samples of the \texttt{smooth2} file for FNO and DeepONet and the first 200 for WNO and Sp$^2$GNO. We therefore re-evaluated FNO and DeepONet on the common 200-sample partition under the same protocol (Table~\ref{tab:accuracy_cost}).

The re-evaluation leaves every relation described above unchanged and widens the error margin separating the Sp$^2$GNO checkpoint from FNO to $40\%$. The full-1024 values for the same two checkpoints remain tabulated in Supplementary Note~\ref{app:fno_supplementary} and~\ref{app:deeponet_supplementary}. The Burgers source split is shared, but discretization and normalization conventions differ (Supplementary Note~\ref{app:data_contract}). FNO seed selection also uses test error.

Per-resolution errors are reported in Supplementary Notes~\ref{app:fno_supplementary}--\ref{app:sp2gno_supplementary}.

Increasing spatial resolution changes tensor sizes, transform lengths and graph working sets. We therefore examine how latency changes along each workload ladder. Panels c and d of Fig.~\ref{fig:deployment_overview} trace each family's admitted resolution ladder under its base configuration. Each rung is a checkpoint trained at that resolution rather than one checkpoint evaluated across resolutions, so held-out error varies along the ladder. Parameter count is held fixed for FNO, Sp$^2$GNO, and WNO on Burgers, whose ladders therefore isolate workload structure from model capacity. It is not fixed for the remaining two: WNO on Darcy varies non-monotonically between 175k and 232k, and DeepONet grows by $2.2\times$ on Burgers and $10.3\times$ on Darcy because its input sensor dimension grows with the discretization while hidden branch, trunk and basis widths remain fixed. The DeepONet ladder combines workload and capacity changes. Per-rung parameter counts are tabulated in Supplementary Notes~\ref{app:fno_supplementary}--\ref{app:sp2gno_supplementary}.

On Burgers, latency grows by different amounts across a $16\times$ increase in resolution. FNO stays within 3.07--3.35~ms from $r=512$ to $r=8192$; Sp$^2$GNO stays near 12~ms up to $r=4096$ and rises only modestly to 17.1~ms at $r=8192$; WNO climbs steadily from 37.7~ms to 60.0~ms. DeepONet exhibits qualitatively different behavior: it is the fastest family at low resolution (1.3~ms at $r=512$) but grows sharply beyond $r=2048$, crossing the FNO line between $r=4096$ and $r=8192$ and reaching 3.8~ms at $r=8192$. The latency ranking consequently changes along the Burgers ladder.

The Darcy ladder amplifies these differences. All four families become more expensive between $85\times85$ and $421\times421$, but the slopes and magnitudes differ substantially. FNO and DeepONet execute at $85\times85$ (4.7~ms and 3.6~ms) and approach one another near 64--76~ms at $421\times421$, tracking closely across the full ladder, although the DeepONet endpoint carries ten times the parameters of its $85\times85$ rung while the FNO endpoint carries the same. WNO enters the ladder as the slowest family at $85\times85$ (68.0~ms) but is overtaken by Sp$^2$GNO already between $85\times85$ and $141\times141$; from that point onward Sp$^2$GNO grows most sharply, reaching 748.2~ms at $421\times421$ at an unchanged 234k-parameter budget. The graph endpoint is an order of magnitude slower than the corresponding FNO and DeepONet endpoints. Its rising cost at fixed parameter count identifies graph size as an important deployment variable.

\FloatBarrier

Figure~\ref{fig:deployment_overview} shows that runtime rankings change with
workload, scale and resolution. Part~C next examines compiler support, followed by precision-mode execution and output perturbation in Part~D.


\FloatBarrier
\section*{C. Compiler support}

\FloatBarrier
\section{Random-weight probes and engine diagnostics}
\label{app:random_init}

To test whether the observed structural boundaries can be exposed before training, one instance of each architecture was constructed at the matched
Darcy $141^2$ configuration with random weights (no checkpoint loaded) and
pushed through the same three stages as the trained checkpoints:
\texttt{torch.jit.trace}, \texttt{torch.onnx.export} at operator set~17
(TorchScript-based exporter), and a \texttt{trtexec} engine build
(TensorRT~10.7.0.23, \texttt{--skipInference}). Every family reached the same outcome as its trained counterpart, including successful engine building for DeepONet and the same failure diagnostics for the other families
(Table~\ref{tab:random_init}).

\begin{table}[!htbp]
\centering
\caption{Tracing, export and engine-building outcomes for random-weight architectures at Darcy $141^2$, compared with their trained counterparts.}
\label{tab:random_init}
\footnotesize
\begin{tabularx}{\linewidth}{@{}l r Y Y Y c@{}}
\toprule
Family & Parameters & Trace & Export (opset 17) & Engine build & Same as trained \\
\midrule
FNO & 3,287,553 & pass & \texttt{Unsupported\allowbreak Operator\allowbreak Error}: \texttt{aten::\allowbreak fft\_rfft2} & not reached & yes \\
DeepONet & 2,639,361 & pass & pass (21.1~MB) & pass (10.9~MB engine) & yes \\
WNO & 232,001 & \texttt{TypeError} at the wavelet padding helper & same & not reached & yes \\
Sp$^2$GNO & 234,371 & pass & pass (82.2~MB) & \texttt{Could not find any implementation for node} & yes \\
\bottomrule
\end{tabularx}
\end{table}

\paragraph{Graph-spectral engine retry.} The trained-checkpoint Sp$^2$GNO
export for Darcy $141^2$ was rebuilt with the default workspace and with
\texttt{--memPoolSize=workspace:4096M} and \texttt{6144M}. All three fail in
the same way and within seconds: a Myelin stride-layout check
(\texttt{tensorbase.cpp:426: CHECK(has\_zero\_extent || strides[idx] >= s)
failed}) on the fused scatter--multiply node of the second spatial
convolution, followed by \texttt{Could not find any implementation for node}.
Increasing workspace within this tested range does not resolve the failure. The same ONNX graph executes under
ONNX Runtime~1.20 with the CUDA execution provider (system Python) to a
finite field of the expected shape at a median of $35.05$~ms over $20$ calls
after $5$ warmup calls (a separate exploratory probe). The $81.9$~ms eager result uses the regular short-run protocol, so their ratio is not a protocol-matched speed-up. The boundary is therefore the TensorRT builder's
kernel selection for this fusion, not the exported graph. ``Compiled engine''
in the main text means a TensorRT engine throughout.

\paragraph{Toolchain version.} \texttt{dpkg} records TensorRT
$10.7.0.23$-$1$+cuda$12.6$ (all \texttt{libnvinfer} packages); \texttt{trtexec} reports
\texttt{v100700 b23}. Short-run harness defaults are $30$ warmup and $100$
timed passes. The Sp$^2$GNO description elsewhere specifies a $20$~s short-run warmup. The archived Sp$^2$GNO commands select the unified prestaged protocol with $20$~s warmup and $100$ timed iterations. These commands resolve the difference from the other families' iteration-based warmup.
ONNX specifies a DFT operator from version~17~\cite{onnxdft17}; the installed parser boundary is documented by the retained toolchain checks. The source-data inventory identifies the corresponding export and execution records.

\paragraph{Alternative exporter and ONNX Runtime (campaign F).} PyTorch~2.5
ships a second, \texttt{torch.export}-based ONNX exporter. On this build
(\texttt{2.5.0a0+872d972e41.nv24.08}) it fails one stage before lowering for
both the trained and the randomly initialized Fourier model:
\texttt{torch.onnx.export(\ldots, dynamo=True)} and \texttt{torch.export}
raise \texttt{AssertionError: illegal argument '-1]'} while parsing the schema
of \texttt{aten::fft\_rfft2} (a one-line module calling \texttt{fft\_rfft2}
reproduces it; \texttt{fft\_rfft} passes), and
\texttt{torch.onnx.dynamo\_export} requires \texttt{onnxscript}, absent in
every interpreter on the device. No ONNX graph is produced, so whether the
TensorRT parser would reject a \texttt{DFT} node emitted by that exporter
cannot be tested here. The parser's symbol table (no \texttt{importDFT}) is the
evidence for that link. For the graph-spectral export, ONNX Runtime~1.20 with
the CUDA execution provider was run on the same $200$ held-out Darcy samples
used for the real-valued Fourier campaign (partition verified identical,
target max-abs-diff $0$): relative $L_2$ against ground truth
$9.69\times10^{-3}$ (eager FP32: $9.68\times10^{-3}$); against the eager
output $3.8\times10^{-4}$ with the provider's default TF32 matrix arithmetic
and $3.7\times10^{-7}$ with it disabled; median latency $35.1\,$ms over $20$
calls after $5$ warmup. The graph-spectral export is numerically faithful and
executes in a framework-independent runtime; what it does not reach on this
toolchain is a TensorRT engine. The source-data inventory includes these exporter and runtime records.

\FloatBarrier
\subsection{Fourier export and engine-building boundaries}
The three stack components that jointly close both routes to a compiled
engine for the spectral path are itemized in Table~\ref{tab:spectral_boundary},
each with the evidence from which it was established.

\begin{table}[!htbp]
\centering
\caption{Toolchain boundaries for Fourier compilation. Rows~1 and~2 concern complex tensors, and row~3 concerns ONNX \texttt{DFT} import.}
\label{tab:spectral_boundary}
\small
\begin{tabular}{@{}p{0.22\linewidth}p{0.40\linewidth}p{0.30\linewidth}@{}}
\toprule
\textbf{Component} & \textbf{What is missing} & \textbf{How established} \\
\midrule
PyTorch ONNX exporter &
No symbolic function for \texttt{aten::fft\_rfft}, \texttt{aten::fft\_rfft2},
\texttt{aten::fft\_irfft} or \texttt{aten::fft\_irfft2} at opset~17, so no graph
is produced. &
Export raises \texttt{UnsupportedOperatorError}; no entry in the exporter's
symbolic registry for any of the four. \\
\addlinespace[2pt]
ONNX operator set &
The IR types complex tensors (\texttt{COMPLEX64}, \texttt{COMPLEX128}), but the
operators that consume the transform's output do not accept them: \texttt{Einsum},
\texttt{Add}, \texttt{Mul} and \texttt{ConstantOfShape} exclude complex from their
type constraints, and the spectral block performs a complex \texttt{Einsum}
between the forward and inverse transforms. &
Type constraints of the installed opset schemas. \\
\addlinespace[2pt]
TensorRT builder &
No importer for \texttt{DFT}, an operator opset~17 defines, and no complex member
in the builder's datatype set. \texttt{STFT} is imported for real-valued
\texttt{float32} input, but ONNX defines no inverse \texttt{STFT}, so the return
leg of the transform has no path. &
\texttt{libnvonnxparser.so.10.7.0} registers \texttt{importSTFT} and the window
operators and no \texttt{importDFT}; \texttt{nvinfer1::DataType} enumerates no
complex type. \\
\bottomrule
\end{tabular}
\end{table}

These boundaries belong to separate stack components. Supporting either
representation requires resolving every unsupported stage along that route.


\FloatBarrier
\section*{D. Precision admission}

\FloatBarrier
\section{Precision-mode executability and perturbation}
\label{app:precision_tables}

This section reports precision-mode execution and output perturbation relative
to FP32. Figure~\ref{fig:si_precision_admission} shows the decoded fields and
illustrates the need for numerical checks alongside visual inspection.

Figure~\ref{fig:si_precision_admission} shows absolute difference maps on a shared colour scale. The whole-field relative $L_2$ differences printed above the admitted panels span approximately $2\times10^{-5}$ to $2\times10^{-2}$. These values measure each numerical policy relative to its own FP32 reference. Prediction error against the physical target is reported separately.

WNO FP16 autocast executes without exception but returns a partially non-finite field. It differs from FP32 by $2\times10^{-3}$ over the $80\%$ of the domain where it is finite, and is non-finite over the rest, so its relative $L_2$ evaluates to NaN and the path fails the numerical component of Eq.~\eqref{eq:admission_gate} while passing the execution component. That region is concentrated at the trailing boundary of the domain and its extent varies with the input ($9.4$--$36.7\%$ across the eight regenerated samples), so it is data dependent rather than a fixed artefact of the discretization.

Output perturbation also depends on the precision format. BF16, which carries the exponent range of FP32 with fewer mantissa bits, is finite everywhere and is the least accurate admitted policy for the wavelet and graph-spectral paths, while FP16 gives smaller differences on the common finite subset. On that subset, the illustrated wavelet sample departs from FP32 by $1.7\times10^{-2}$ under BF16 against $2.3\times10^{-3}$ under FP16. These values use the common finite subset and do not admit the non-finite whole output.

The decoded fields of this problem span $1.6\times10^{-8}$ to $1.6\times10^{-2}$, whereas the smallest positive binary16 subnormal is $2^{-24}\approx5.96\times10^{-8}$. A value of $1.6\times10^{-8}$ rounds to zero in round-to-nearest binary16. Such underflow alone does not explain NaNs. The follow-up trace localizes the first non-finite intermediate to coefficient-contraction overflow (Supplementary Note~\ref{app:wno_minimal_followup}).

Figure~\ref{fig:si_precision_admission} compares precision policies within
each family's bank. Each row uses sample~0, and cross-family discretizations
differ. In the FNO row, BF16 autocast, FP16 autocast and native FP16 fail
within the FFT software stack (Section~\ref{app:fno_precision}). In the
WNO row, native FP16 stops at \texttt{fc0} after FP32 coordinate concatenation.
The graph-spectral fields are archived perturbation-run outputs. The other
three families were regenerated through their archived harnesses and
reproduce Table~\ref{tab:precision_executability}.

\begin{table}[!htbp]
\centering
\caption{Execution and numerical admission under the whole-path precision policies of Section~\ref{subsec:runtime_configurations}. Symbols indicate full admission, execution failure or workload-dependent admission.}
\label{tab:precision_executability}
\small
\begin{threeparttable}
\renewcommand{\arraystretch}{1.25}
\setlength{\tabcolsep}{8pt}
\begin{tabular}{@{}llccccc@{}}
\toprule
\textbf{Family} & \textbf{Mechanism} &
\textbf{FP32} & \textbf{TF32} & \textbf{BF16} &
\makecell{\textbf{FP16}\\\textbf{auto}} & \makecell{\textbf{FP16}\\\textbf{native}} \\
\midrule
FNO       & Spectral FFT   & \yes & \yes & \no  & \no  & \no  \\
WNO       & Wavelet        & \yes & \yes & \yes & \dep & \no  \\
DeepONet  & Branch--trunk  & \yes & \yes & \yes & \yes & \yes \\
Sp$^2$GNO & Graph-spectral & \yes & \yes & \yes & \yes & \dep \\
\bottomrule
\end{tabular}
\begin{tablenotes}[flushleft]\footnotesize

\item \yes~the complete runtime path executes and satisfies the admission criterion of Eq.~(\ref{eq:admission_gate}); \no~execution is blocked before latency, energy, or perturbation can be interpreted, with the responsible boundary identified in the text; \dep~admission differs across benchmark problems under the same precision policy.
\end{tablenotes}
\end{threeparttable}
\end{table}

For the heat-exchanger outputs, a flattened relative norm combines pressure and velocity channels with different units and is dominated by the pressure scale. Rechecking the retained full-model BF16 arrays gives mean velocity-channel differences of $0.0542$, $0.0509$ and $0.0423$, versus $0.009924$ for the flattened field; these are FP32-relative differences, not ground-truth errors.

The size of the departure each admitted reduced-precision path produces,
relative to the FP32 prediction of the same checkpoint, is given in
Table~\ref{tab:precision_perturbation}.

\begin{table}[!htbp]
\centering
\caption{Output perturbation relative to FP32 for representative reduced-precision paths. Values are relative-$L_2$ differences aggregated over each family's request bank as defined in the accompanying text.}
\label{tab:precision_perturbation}
\small
\begin{threeparttable}
\renewcommand{\arraystretch}{1.2}
\setlength{\tabcolsep}{7pt}
\begin{tabular}{lcccc}
\toprule
\textbf{Operator / Case} &
\textbf{TF32} &
\textbf{BF16 Auto} &
\textbf{FP16 Auto} &
\textbf{FP16 Native} \\

\midrule
FNO Burgers @2048
& 0.0000895
& N/A
& N/A
& N/A \\

FNO Darcy @141$\times$141
& 0.0000181
& N/A
& N/A
& N/A \\

\midrule
DeepONet Burgers @2048
& 0.000245
& 0.004201
& 0.003290
& 0.002065 \\

DeepONet Darcy @141$\times$141
& 0.000101
& 0.001955
& 0.001320
& 0.001455 \\

DeepONet Darcy @281$\times$281
& 0.000137
& 0.002045
& 0.001338
& 0.001252 \\

\midrule
WNO Burgers @2048
& 0.000135
& 0.064434
& 0.007542
& N/A \\

WNO Darcy @141$\times$141
& 0.000297
& 0.020535
& Num. Fail
& N/A \\

\midrule
Sp$^2$GNO Burgers @2048
& 0.000169
& 0.003943
& 0.000522
& 0.000510 \\

Sp$^2$GNO Darcy @141$\times$141
& 0.000201
& 0.010772
& 0.001521
& 0.001693 \\

Sp$^2$GNO Heat Exch. Full (10L)
& 0.000709
& 0.009924
& 0.001381
& N/A \\

Sp$^2$GNO Heat Exch. Spectral-only
& 0.000739
& 0.010703
& 0.001469
& N/A \\

Sp$^2$GNO Heat Exch. 2-layer
& 0.000928
& 0.012305
& 0.001679
& N/A \\

\bottomrule
\end{tabular}
\begin{tablenotes}[flushleft]\footnotesize
\item Aggregation and denominator conventions are defined in the accompanying text. N/A: execution failure. Num.\ Fail: non-finite output.
\item The Darcy Sp$^2$GNO row uses the replacement checkpoint and regenerated eigenbasis; the Burgers row uses the original campaign.
\end{tablenotes}
\end{threeparttable}
\end{table}

\paragraph{Perturbation estimators and records.}
FNO pools its request bank into one vector before forming the relative-$L_2$
ratio. DeepONet, WNO and the heat exchanger average per-sample ratios.
Sp$^2$GNO takes the ratio of mean per-sample norms. In the retained
per-sample comparisons, these aggregations differ by under $1.5\%$.
FNO uses the unregularized reference norm. DeepONet and the heat exchanger
add $10^{-12}$ to each denominator, WNO floors it at $10^{-12}$, and
Sp$^2$GNO adds $10^{-12}$ after averaging the reference norms.

WNO perturbations are identical across its three repetitions. Its Darcy
FP16-autocast output is non-finite. Sp$^2$GNO Burgers values average three
repetitions. The Darcy row uses the replacement checkpoint after eigenbasis regeneration and retraining. The August short-run, sustained and perturbation records all identify epoch $994$, the same checkpoint validation and test errors, graph-cache identifier and input normalizer. The canonical timing rows therefore belong to the replacement campaign, not the superseded checkpoint. The perturbation campaign evaluates all $200$ test requests; the unified timing campaign records error on the first eight. The source-data row-to-run map preserves this distinction. Heat-exchanger perturbations were recomputed from
saved predictions for $36$ runs; the three repetitions agree at the printed
precision. The per-family sections report the FNO and DeepONet records,
including the later DeepONet numerical checks. Source-data records map each
reported value to its campaign, checkpoint identifier and aggregation.


\FloatBarrier
\subsection{Relative cost of precision changes}
\begin{figure}[!htbp]
\centering
\includegraphics[width=\linewidth]{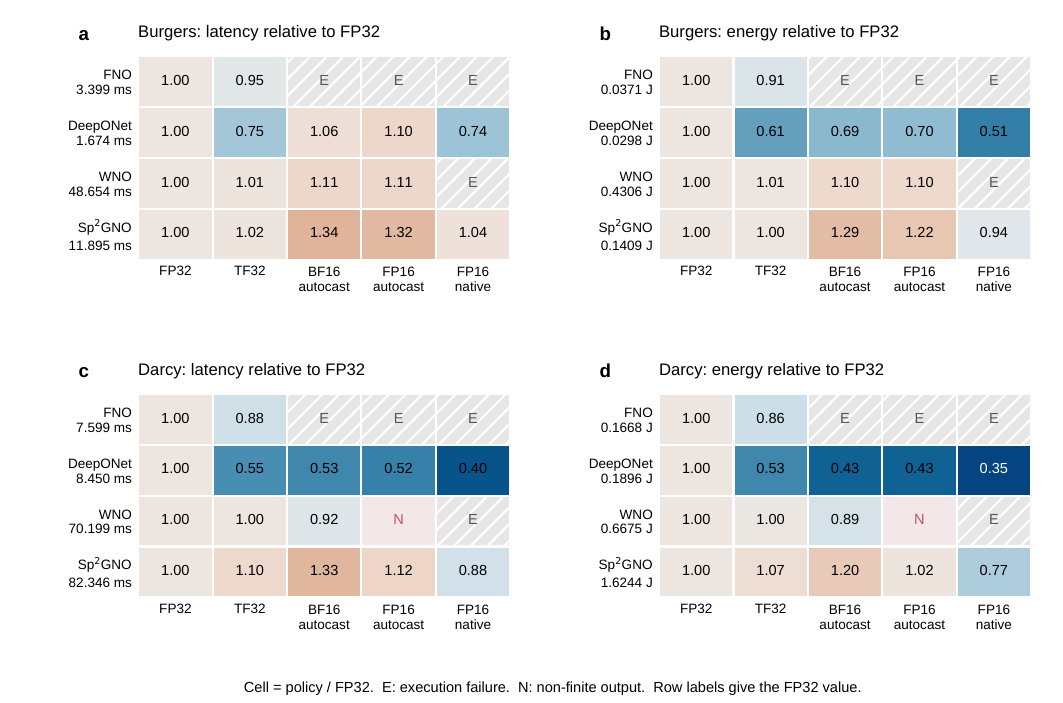}
\caption{\textbf{Latency and energy relative to FP32.} Each cell divides the mean over $R=3$ repetitions by the same checkpoint's FP32 value. Row labels give absolute FP32 values. \textbf{a},\textbf{b}, Burgers $r=2048$. \textbf{c},\textbf{d}, Darcy $141^2$. E denotes execution failure and N non-finite output.}
\label{fig:precision_relative}
\end{figure}

Figure~\ref{fig:precision_relative} normalizes the absolute measurements in Figure~\ref{fig:precision_sweep} by the same checkpoint's FP32 value. This view separates the fractional change under each precision policy from the different absolute costs of the implementations.

\FloatBarrier

Values below one indicate lower cost. The workload-dependent response shows why the effect of a precision policy should be measured on the intended request path. Table~\ref{tab:precision_perturbation} supplies the corresponding numerical comparisons.

\FloatBarrier
\section*{E. Sustained deployment measurements}

\FloatBarrier
\section{Telemetry and deployment limits}
\label{app:telemetry_tables}

\FloatBarrier
\subsection{Reading the deployment records}
\label{app:reading_deployment_records}
Table~\ref{tab:deployability_card} defines the fields used to compare runtime paths. The filled card in Table~\ref{tab:deployability_card_filled} then brings together the base Darcy configurations. Read each measurement with its stated scope: short-run timing, sustained telemetry and numerical checks answer different questions.

\begin{table}[!htbp]
\centering
\caption{Fields recorded in a deployability card. Table~\ref{tab:deployability_card_filled}
provides the measurements for the four evaluated families.}
\label{tab:deployability_card}
\footnotesize
\begin{tabularx}{\linewidth}{@{}L{0.42\linewidth}Y@{}}
\toprule
\textbf{Field} & \textbf{What it answers} \\
\midrule
Dominant kernel class, from one profiling run
  & Where captured kernel time is spent on the measured target \\
Precision-admission row across FP32, TF32, BF16 autocast, FP16 autocast and FP16
native, with the policy stated
  & Whether the tested precision policy is numerically admitted on the target \\
Backend reachability, with the boundary named on failure
  & Whether a production inference runtime is reachable, and if not, who can
    remove the obstacle \\
Short-run median latency
  & Cost \\
Sustained median latency, labelled separately from the short-run value
  & Cost during the sustained measurement window \\
Sustained power, with the telemetry domain stated
  & Whether the path fits a stated power envelope \\
Peak working set
  & Whether the path fits the memory envelope \\
Held-out decoded-space error of the deployed checkpoint
  & What accuracy the cost buys \\
Stress boundary and the resource that binds first
  & How much headroom remains before the path stops \\
\bottomrule
\end{tabularx}
\end{table}

The filled card pairs the reported checkpoint errors with measured resource use. It also records rejected precision modes and backend boundaries, so a low cost is interpreted together with the numerical outcome.

\begin{table}[!ht]
\centering
\caption{Deployability cards for the base Darcy $141\times141$ checkpoints. Entries report each deployed backend, measurement class, precision outcome and module-level power.}
\label{tab:deployability_card_filled}
\footnotesize
\begin{threeparttable}
\setlength{\tabcolsep}{4pt}
\renewcommand{\arraystretch}{1.25}
\begin{tabularx}{\linewidth}{@{}L{0.20\linewidth}YYYY@{}}
\toprule
\textbf{Field} & \textbf{FNO} & \textbf{DeepONet} & \textbf{WNO} &
\textbf{Sp$^2$GNO} \\
\midrule
Dominant kernel class\tnote{a}
  & No single dominant class: FFT/spectral $30.1\%$, activation $30.1\%$,
    movement $21.4\%$, dense GEMM $18.3\%$
  & Dense GEMM, $83.1\%$
  & Conv / wavelet, $80.6\%$
  & Movement / materialization, $57.6\%$ \\
\addlinespace[2pt]
Precision admission\newline
\scriptsize FP32 / TF32 / BF16 / FP16 auto / FP16 native\tnote{b}
  & \yes\ \yes\ \no\ \no\ \no
  & \yes\ \yes\ \yes\ \yes\ \yes
  & \yes\ \yes\ \yes\ N\ \no
  & \yes\ \yes\ \yes\ \yes\ \yes \\
\addlinespace[2pt]
Backend reachability, boundary on failure\tnote{c}
  & Native path: TorchScript; ONNX export fails at \texttt{aten::fft\_rfft2}. Real-valued rewrite: TensorRT
  & TorchScript and TensorRT; engine $4.10\,$ms sustained ($2.1\times$ TorchScript)
  & Eager; tracing and export fail at the \texttt{ndarray}/\texttt{Tensor} comparison in the wavelet padding helper
  & TorchScript and ONNX Runtime CUDA; TensorRT build fails during tactic selection \\
\addlinespace[2pt]
Short-run median latency\tnote{d}
  & $6.7\,$ms & $8.1\,$ms & $69.7\,$ms & $81.9\,$ms \\
\addlinespace[2pt]
Sustained median latency\tnote{e}
  & $7.599\,$ms (CV $0.10\%$) & $8.450\,$ms (CV $0.16\%$) & $70.199\,$ms (CV $1.36\%$) & $82.346\,$ms (CV $0.06\%$) \\
\addlinespace[2pt]
Sustained median latency, eager\tnote{e}
  & $8.227\,$ms & $9.427\,$ms & as above & as above \\
\addlinespace[2pt]
Energy per inference\tnote{e}
  & $0.167\,$J & $0.190\,$J & $0.668\,$J & $1.624\,$J \\
\addlinespace[2pt]
Sustained power, module-level\tnote{e}
  & $21.53\,$W & $21.46\,$W & $9.49\,$W & $19.68\,$W \\
\addlinespace[2pt]
Peak working set\tnote{f}
  & $50.60\,$MiB & $59.80\,$MiB & $29.43\,$MiB & $229.20\,$MiB \\
\addlinespace[2pt]
Held-out decoded-space relative $L_2$\tnote{g}
  & $1.6\times10^{-2}$ & $7.1\times10^{-2}$ & $5.2\times10^{-2}$
  & $9.7\times10^{-3}$ \\
\addlinespace[2pt]
Stress boundary and first-binding resource\tnote{h}
  & Boundary not reached; largest Darcy rung under $100\,$ms is $421^2$
  & Boundary not reached; largest Darcy rung under $100\,$ms is $421^2$
  & FP32 latency; largest Darcy rung under $100\,$ms is $281^2$
  & Latency at $211^2$; at $421^2$, CUDA allocation is $1{,}954$~MiB and system RAM is $5{,}308$~MB; no OOM boundary measured \\
\bottomrule
\end{tabularx}
\begin{tablenotes}[flushleft]\footnotesize
\item[a] Nsight Systems kernel-time share; seven-class taxonomy.
\item[b] Whole-path precision; N~non-finite output.
\item[c] Backend outcomes: Table~\ref{tab:backend_admission}.
\item[d] $100$ timed passes, $R=3$; FNO/DeepONet traced, WNO/Sp$^2$GNO eager.
\item[e] $120$~s windows, $R=3$; module input power.
\item[f] Short-run peak CUDA allocation.
\item[g] First $200$ Darcy test samples; family-specific preprocessing.
\item[h] FP32 latency limits; precision rejection is reported separately.
\end{tablenotes}
\end{threeparttable}
\end{table}
\subsection{Sustained Jetson cost and resolution limits}
Table~\ref{tab:jetson_telemetry} summarizes sustained latency, energy and memory.
The following tables give resolution limits, reporting fields and software
sensitivity, followed by the GH200 reference measurements.

\begin{table}[!htbp]
\centering
\caption{Sustained latency, module power, energy per inference and peak memory for representative admitted Jetson paths.}
\label{tab:jetson_telemetry}
\small
\begin{threeparttable}
\renewcommand{\arraystretch}{1.15}
\setlength{\tabcolsep}{5pt}
\begin{tabular}{@{}llrrrrr@{}}
\toprule
\textbf{Operator} & \textbf{Case} &
\makecell[r]{\textbf{Median}\\\textbf{(ms)}} &
\makecell[r]{\textbf{Power}\\\textbf{(W)}} &
\makecell[r]{\textbf{Energy}\\\textbf{(J/inf)}} &
\makecell[r]{\textbf{Peak CUDA}\\\textbf{(MiB)}\tnote{a}} &
\makecell[r]{\textbf{Peak RAM}\\\textbf{(MB)}} \\
\midrule
\multirow{2}{*}{FNO}
  & Burgers FP32                & 3.399 & 10.901 & 0.0371 &  11.79 & 3923 \\
  & Darcy 281$\times$281 FP32   & 34.101 & 21.892 & 0.7497 &  99.12 & 3956 \\
\cmidrule(lr){1-7}
\multirow{3}{*}{DeepONet}
  & Burgers FP32                & 1.674 & 15.849 & 0.0298 &  14.93 & 3673 \\
  & Darcy 281$\times$281 FP32   & 29.847 & 22.783 & 0.6968 & 107.26 & 3882 \\
  & Darcy 281$\times$281 FP16   & 10.242 & 21.380 & 0.2275 &  58.50 & 3855 \\
\cmidrule(lr){1-7}
\multirow{2}{*}{WNO}
  & Burgers FP32                & 48.654 &  8.836 & 0.4306 &  11.39 & 3733 \\
  & Darcy 281$\times$281 FP32   & 89.211 & 11.296 & 1.0105 &  90.36 & 3986 \\
\cmidrule(lr){1-7}
\multirow{5}{*}{Sp$^2$GNO}
  & Burgers FP32                & 11.895 & 11.826 & 0.1409 &  19.30 & 3205 \\
  & Darcy $141\times141$ FP32   & 82.346 & 19.680 & 1.6244 & 229.35 & 3301 \\
  & Heat exch.\ (full) FP32          & 61.571 & 18.663 & 1.1506 & 108.92 & 4452 \\
  & Heat exch.\ (spectral-only) FP32 &  9.756 & 13.208 & 0.1290 &  28.68 & 4511 \\
  & Heat exch.\ (2-layer) FP32       & 13.431 & 18.297 & 0.2478 & 103.52 & 4652 \\
\bottomrule
\end{tabular}
\begin{tablenotes}[flushleft]\footnotesize
\item Means over $R=3$ repetitions. Per-run statistics are median latency, mean module power, power/throughput energy, peak CUDA allocation and peak system RAM (Methods).
\item[a] Sustained-window CUDA allocation; short-run grid values differ by at most $0.34\%$. Heat-exchanger rows have no short-run counterpart.
\end{tablenotes}
\end{threeparttable}
\end{table}

The resolution, query-count and graph-size limits each family reaches along
its own stress axis are collected in Table~\ref{tab:deployment_frontiers}.
Latency and CUDA allocation use TorchScript for FNO and DeepONet and eager
execution for WNO and Sp$^2$GNO. The arrows span $85^2$ to $421^2$, except
that the DeepONet sustained RAM ladder starts at $141^2$. RAM includes the
benchmark process and operating system; it is distinct from CUDA tensor
allocation and need not increase monotonically with resolution.

The $100$~ms budget is the illustrative inference threshold used in this study.
WNO and Sp$^2$GNO reach $88.6$ and $81.9$~ms at their largest admitted rungs
within that budget, then exceed it at the next rung. DeepONet's sensor
resolution grows from $25$ to $105$ and its parameter count from $1.72$ to
$17.69$~M at fixed hidden widths. Its ladder therefore changes both workload
and capacity. FNO single-checkpoint extrapolation is reported separately in
Supplementary Note~\ref{app:fno_supplementary}.

\begin{table}[!htbp]
\centering
\begin{threeparttable}
\caption{Darcy resolution limits and resource use on Jetson. The final columns give the largest field within the inference budget and the first limiting condition.}
\label{tab:deployment_frontiers}
\footnotesize
\setlength{\tabcolsep}{3pt}
\renewcommand{\arraystretch}{1.2}
\begin{tabular}{@{}llccccl@{}}
\toprule
& & \textbf{Latency} & \textbf{Peak CUDA} & \textbf{System RAM} & \textbf{Largest Darcy} & \\
\textbf{Operator} & \textbf{Stress axis} &
\textbf{(ms)} & \textbf{(MiB)} & \textbf{(MB)}\tnote{e} & \textbf{under 100~ms}\tnote{f} &
\textbf{100 ms boundary} \\
\midrule
FNO\tnote{a} & Resolution &
$4.7 \rightarrow 76.1$ & $40.6 \rightarrow 175.3$ & $4060 \rightarrow 4092$ & $421^2$ &
Not reached \\
DeepONet\tnote{b} & Query count &
$3.6 \rightarrow 64.1$ & $30.0 \rightarrow 146.5$ & $3710 \rightarrow 3799$ & $421^2$ &
Not reached \\
WNO\tnote{c} & Resolution, depth &
$68.0 \rightarrow 126.1$ & $16.2 \rightarrow 190.8$ & $3846 \rightarrow 4540$ & $281^2$ &
$421^2$ \\
Sp$^2$GNO & Graph size &
$31.2 \rightarrow 748.2$ & $90.4 \rightarrow 1954.4$ &
$2585 \rightarrow 5308$\tnote{d} & $141^2$ &
$211^2$ \\
\bottomrule
\end{tabular}
\begin{tablenotes}[flushleft]\footnotesize
\item Arrows show first and last ladder rungs. Latency and CUDA allocation are short-run; RAM is sustained.
\item[a] Each rung has its own trained checkpoint.
\item[b] Sensor resolution and model capacity also increase.
\item[c] FP16 failure is separate from this FP32 boundary.
\item[d] Whole-system RAM on the 8~GB platform.
\item[e] DeepONet RAM covers $141^2$--$421^2$; compare RAM within families.
\item[f] Largest tested rung below $100$~ms. No OOM boundary was observed.
\end{tablenotes}
\end{threeparttable}
\end{table}


\FloatBarrier
\subsection{Allocator configuration and repeated inference}
Table~\ref{tab:stack_sensitivity} reports allocator ratios separately for the sustained and single-pass protocols.

\begin{table}[!htbp]
\centering
\caption{Sensitivity of median latency to the CUDA allocator configuration.}
\label{tab:stack_sensitivity}
\small
\begin{threeparttable}
\begin{tabular}{@{}llrrr@{}}
\toprule
& \textbf{Allocator} & \textbf{$R$} & \textbf{Median (ms)} & \textbf{Ratio} \\
\midrule
\multirow{2}{*}{Paired, sustained protocol\tnote{c}}
  & Disabled & 3 & 347.39 & \\
  & Enabled  & 3 &  61.15 & $5.7\times$ \\
\addlinespace[2pt]
\multirow{2}{*}{Matched pair\tnote{a}}
  & Disabled & 1 & 631.97 & \\
  & Enabled  & 1 &  82.56 & $7.7\times$ \\
\cmidrule(lr){1-5}
\multirow{2}{*}{Replicate groups\tnote{b}}
  & Disabled & 5 & 638.26 & \\
  & Enabled  & 3 &  82.94 & $7.7\times$ \\
\bottomrule
\end{tabular}
\begin{tablenotes}[flushleft]\footnotesize
\item Ratios compare disabled with enabled caching within each protocol.
\item[a] Single-pass pair, collected $45$~s apart; two allocator settings change together.
\item[b] Separate groups: five disabled and three enabled runs.
\item[c] Interleaved sustained runs with the split-size setting fixed; $R=3$ per arm. This is the main-text comparison.
\end{tablenotes}
\end{threeparttable}
\end{table}

Table~\ref{tab:stack_sensitivity} separates three protocols on the full
$3{,}977$-node graph. The sustained comparison holds the split-size setting
fixed and interleaves allocator arms, as detailed in
Section~\ref{app:allocator_campaign}. The older pair and replicate groups
use single passes over $310$ requests and change two allocator settings
together. They are not pooled with the sustained runs. The disabled
replicate group spans three sessions over seventeen days (CV $5.3\%$),
whereas the enabled group comprises three consecutive runs (CV $0.4\%$).
The disabled group's $579.4$~ms run lies about $60$~ms below its other runs.
Caching is enabled in the standard reporting path; disabled-cache runs are
explicit controls.

\FloatBarrier
\subsection{Choosing among recorded runtime paths}
Table~\ref{tab:cross_family_deployment_guidance} organizes the recorded paths by the deployment requirement: response time, memory, precision or backend support. Each row connects the available choice to its measured constraint.

\begin{table}[!htbp]
\centering
\caption{Measured runtime choices for latency, memory, compiler and precision requirements.}
\label{tab:cross_family_deployment_guidance}
\small
\hyphenpenalty=10000 \exhyphenpenalty=10000
\begin{threeparttable}
\setlength{\tabcolsep}{5pt}
\renewcommand{\arraystretch}{1.3}
\begin{tabular}{@{}>{\RaggedRight\arraybackslash}p{0.215\linewidth}>{\RaggedRight\arraybackslash}p{0.155\linewidth}>{\RaggedRight\arraybackslash}p{0.37\linewidth}l@{}}
\toprule
\textbf{Deployment requirement} & \textbf{Admitted path(s)} & \textbf{Measured evidence} & \textbf{\S} \\
\midrule
Per-request latency, $421^2$ Darcy at $100$~ms &
FNO, DeepONet &
Transform and dense paths grow with the discretized field; the graph path grows with node count &
\ref{sec:telemetry} \\

Sustained module power in the lower envelope ($8.97$--$12.74$~W) &
WNO, at every rung &
Low measured module power accompanies a convolution-heavy profile; its cause is not isolated &
\ref{sec:telemetry} \\

Measured CUDA allocation at $421^2$ Darcy &
All four complete &
Graph path: $1{,}954$~MiB allocation; separate system RAM peak $5{,}308$~MB. No OOM frontier measured &
\ref{sec:telemetry} \\

Production runtime reachability &
\makecell[l]{DeepONet;\\Sp$^2$GNO;\\rewritten FNO} &
Native TensorRT; ONNX Runtime CUDA; real-GEMM TensorRT, respectively &
\ref{sec:reach} \\

Reduced precision for energy &
\makecell[l]{DeepONet FP16;\\graph FP16;\\WNO BF16} &
Benefits depend on workload; graph FP16 is admitted on structured grids, WNO BF16 reduces Darcy energy &
\ref{sec:precision} \\

TF32 admission &
All four, TF32 &
Admitted in all four families; performance can be neutral or worse, including the graph Darcy path &
\ref{sec:precision} \\
\cmidrule(l{2pt}){1-4}
\multicolumn{4}{@{}>{\RaggedRight\arraybackslash}p{0.90\linewidth}@{}}{\emph{Predictive error.} FP32 reference error characterizes the checkpoint under its evaluation protocol. Deployed error can change with precision (Table~\ref{tab:sp2gno_deployed_error}). The checkpoints are subject to minimum numerical admission rather than being accuracy matched; Section~\ref{subsec:accuracy_conditioned} compares latency against reference error.} \\
\midrule
A family, backend, or accelerator not measured here &
\multicolumn{3}{@{}>{\RaggedRight\arraybackslash}p{0.565\linewidth}@{}}{Enters this table by supplying the same evidence in the same order: admission, latency under both measurement classes, telemetry in its native domain, an operation-class profile, and a stress boundary (Table~\ref{tab:evidence_contract}).} \\
\bottomrule
\end{tabular}
\begin{tablenotes}[flushleft]\footnotesize
\item Scoped to the workloads, checkpoints, backends, precision modes, and implementations measured in this work. Admission under one constraint does not imply admission under another.
\end{tablenotes}
\end{threeparttable}
\end{table}

\FloatBarrier
\subsection{GH200 Server-Reference Sustained Telemetry}
\label{subsec:gh200_telemetry}

Table~\ref{tab:gh200_telemetry} reports sustained GH200 measurements for the same four operator families under FP32 execution. The base cases use the selected checkpoint of each family on Burgers $r=2048$ and Darcy $141\times141$, together with the three Sp$^2$GNO Heat Exchanger pathways represented in Table~\ref{tab:jetson_telemetry}. The measurements follow the synchronized batch-size-one request-bank protocol used throughout the benchmark. Power and energy are obtained from GPU-level NVML telemetry sampled at 200~ms over a 120~s sustained window. GH200 FNO/WNO records specify $20$~s warmup, DeepONet $10$~s; the graph server runner is not retained. Energy is mean power divided by full-loop throughput, which includes overhead outside the per-forward latency timer.

\begin{table}[!htbp]
\centering
\caption{Sustained FP32 latency, GPU-level power, energy per inference and peak CUDA allocation on GH200.}
\label{tab:gh200_telemetry}
\small
\begin{threeparttable}
\renewcommand{\arraystretch}{1.15}
\setlength{\tabcolsep}{6pt}
\begin{tabular}{l l
    S[table-format=3.3]
    S[table-format=3.1]
    S[table-format=1.4]
    S[table-format=3.2]}
\toprule
\textbf{Operator} & \textbf{Case} &
{\textbf{Med. (ms)}} &
{\textbf{Avg. (W)}} &
{\textbf{J/inf}} &
{\textbf{CUDA (MiB)}} \\
\midrule
\multirow{2}{*}{FNO}
  & Burgers base @2048              &   2.337 & 141.2 & 0.3342 &  37.06 \\
  & Darcy base $141\times141$       &   2.994 & 159.8 & 0.4808 &  79.21 \\
\cmidrule(lr){1-6}
\multirow{2}{*}{DeepONet}
  & Burgers base @2048              &   1.042 & 141.5 & 0.1678 &  38.82 \\
  & Darcy base $141\times141$       &   1.143 & 188.3 & 0.3349 &  82.74 \\
\cmidrule(lr){1-6}
\multirow{2}{*}{WNO}
  & Burgers base @2048              &  14.587 & 143.0 & 2.0938 &  36.27 \\
  & Darcy base $141\times141$       &  22.883 & 148.0 & 3.3940 &  54.38 \\
\cmidrule(lr){1-6}
\multirow{5}{*}{Sp$^2$GNO}
  & Burgers base @2048              &   5.326 & 152.7 & 0.8221 &  44.12 \\
  & Darcy base $141\times141$       &   8.423 & 249.9 & 2.1369 & 253.45 \\
  & Heat Exchanger (full, 10L)      &  10.767 & 184.4 & 1.9907 & 133.16 \\
  & Heat Exchanger (spectral-only)  &   5.708 & 138.4 & 0.7933 &  53.57 \\
  & Heat Exchanger (2-layer)        &   3.102 & 170.5 & 0.5307 & 127.75 \\
\bottomrule
\end{tabular}
\begin{tablenotes}[flushleft]\footnotesize
\item Power and energy are GPU-level NVML measurements at 200~ms sampling. CUDA~(MiB) is PyTorch peak allocation (\texttt{torch.cuda.max\_memory\_allocated}) and shares its definition with the Jetson tables.
\end{tablenotes}
\end{threeparttable}
\end{table}

The GH200 measurements compare the selected checkpoints (different FNO checkpoint files across platforms) on a different GPU architecture with roughly forty times the memory bandwidth and a different software stack. The two-way latency partition holds on both workloads: the dense branch--trunk and Fourier-spectral paths occupy the lowest-latency region at 1.0--3.0~ms, the wavelet and graph-spectral paths sit above it at 5.3--22.9~ms. The two regions do not overlap on either workload, and at their closest members they are separated by $2.3\times$ on Burgers and $2.8\times$ on Darcy. The full four-way ordering is preserved on Burgers but not on Darcy, where both within-partition pairs exchange places across near-asset margins of $11\%$ and $17\%$.
\FloatBarrier
The cross-platform changes can be compared with the Jetson kernel profiles. Sustained median latency at Darcy $141\times141$ falls by $7.4\times$ for DeepONet and $9.8\times$ for Sp$^2$GNO between the two platforms, against $2.5\times$ for FNO and $3.1\times$ for WNO. Two of those four ratios carry a backend term as well as a platform term: the near-asset measurements of the Fourier and branch--trunk paths are TorchScript while their server-reference counterparts are eager, whereas the wavelet and graph-spectral paths are eager on both. The later measured eager sustained rows in Supplementary Note~\ref{app:eager_campaign} give $2.75\times$ and $8.25\times$. Using these matched-backend rows preserves the pairwise ordering changes.

In each pair the larger measured gain accompanies a different Jetson kernel mix: dense GEMM at $83\%$ for DeepONet and movement at $58\%$ for Sp$^2$GNO, against convolutions at $81\%$ for WNO and FNO's four-way split, none of whose classes exceeds $31\%$. 

The selected-kernel counters in Supplementary Note~\ref{app:extended_profiling} show the following memory-throughput percentages: memory throughput of the dominant kernel is $89\%$ for the Sp$^2$GNO movement class against $12\%$ for the WNO convolution, and $67\%$ for the DeepONet GEMM against $43\%$ for the FNO activation class that carries $30\%$ of its Darcy time. 
Across all four families, these counter values do not give a monotonic ordering of cross-platform gains. WNO has the lowest reported memory throughput, yet gains marginally more than FNO. The FNO transform-kernel counters in Table~\ref{tab:appendix_fno_ncu_extended} describe the spectral component, which is not dominant at this operating point.

The two platforms differ in software stack as well as in bandwidth, PyTorch 2.5 on CUDA 12.6 against PyTorch 2.11 on CUDA 12.8, so the attribution is to the combined change of regime and is not separated into a hardware and a library component here. 

The telemetry columns have different physical scope from their Jetson counterparts. Sustained batch-size-one execution draws roughly 138--250~W on GH200 across the tested cases, compared with the 8.7--23.7~W module-level envelope of the Jetson platform. The operating point is held at batch size one to preserve the request protocol rather than to characterize throughput-oriented server operation. Jetson telemetry describes the module through \texttt{tegrastats}, whereas the GH200 measurements describe an allocated accelerator through GPU-level NVML quantities. We compare their latencies and retain the distinct measurement domains for power and energy.

CUDA allocation and measured GPU power on Darcy $141\times141$ vary among the GH200 runtime paths. The graph-spectral path allocates 253.45~MiB of CUDA working set at 249.9~W of sustained GPU-level power, compared with 54.38--82.74~MiB and 148.0--188.3~W for the other three families on the same workload. The resource dimension along which the graph path stands out on the near-asset target is therefore also visible in the server-reference regime, although the absolute telemetry quantities have different system boundaries.

The Sp$^2$GNO Heat Exchanger measurements retain the within-family pathway variation observed on the Jetson target. Removing the spatial-aggregation branch reduces median latency from 10.767~ms in the full 10-layer configuration to 5.708~ms in the spectral-only variant at essentially unchanged parameter count, corresponding to a reduction of approximately $1.9\times$. The two-layer variant executes at 3.102~ms and therefore overtakes the spectral-only variant here, reversing their order on the near-asset target, where the same two configurations run at 13.431~ms and 9.756~ms. Depth reduction and branch removal are consequently not interchangeable across regimes: the branch-removal result is the one that holds on both platforms, while the depth-reduction arm is regime dependent. That reversal is measured across a joint change of platform, software stack, and aggregation implementation (Supplementary Note~\ref{app:platform_details}), so it bounds the transferability of the comparison rather than isolating a hardware cause.

\FloatBarrier


\FloatBarrier
\section*{F. Kernel profiling and latency prediction}

\FloatBarrier
\section{Extended Multi-Family Profiling Coverage}
\label{app:extended_profiling}

The archived Nsight Systems traces separate spectral, dense, elementwise, movement, convolution, reduction and other operations. Nsight Compute captures then characterize selected kernels within those paths.

\begin{figure}[!htbp]
\centering
\includegraphics[width=0.86\linewidth]{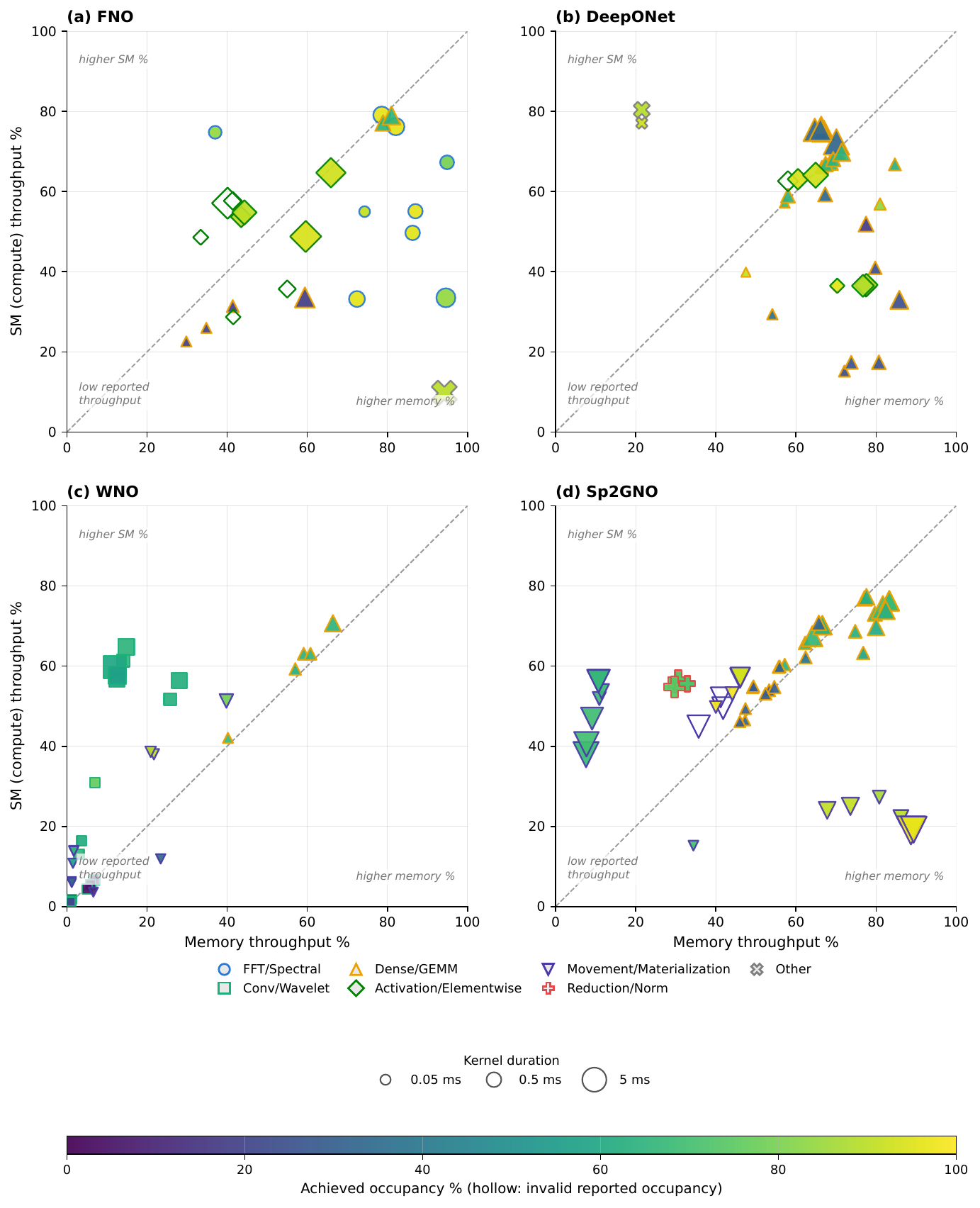}
\caption{\textbf{Compute and memory throughput of selected kernel captures.} Marker area follows a shared duration scale and colour indicates achieved occupancy. Hollow markers flag nine occupancy records above $100\%$, excluded from occupancy interpretation. The diagonal compares percentages with different peak denominators.}
\label{fig:ncu_compute_memory}
\end{figure}

Main-text Figure~\ref{fig:deployment_kernel_mix}a--d reports the operation-class shares across workloads. Figure~\ref{fig:ncu_compute_memory} adds throughput, duration and occupancy for selected kernels from those implementations. The family tables below pair these two views of execution.

The selected kernels span different throughput regimes within each family. SM and memory percentages use different peak denominators, so their position relative to the diagonal does not identify the limiting resource. Nsight Compute replays selected kernels and can alter concurrency and clocks. Coverage of the complete trace has not been established. Exported averages group invocations by full kernel name and retain launch geometry where the export separates it. Occupancy values above $100\%$ are retained as suspect replay/export records and excluded from interpretation. Capture-level bindings of profiler version, export schema and classifier commit remain incomplete.

Nsight Systems shares cover profiled CUDA kernel time, excluding host dispatch and idle gaps. Deployment latency and energy come from the separate synchronized harness in Supplementary Notes~\ref{app:fno_supplementary}--\ref{app:sp2gno_supplementary}.

Table~\ref{tab:cache_branch_counters} examines cache and control-flow behaviour for representative Darcy kernels. Its longest-invocation selection differs from the per-name averages in the family tables below.

\begin{table}[!htbp]
\centering
\caption{Cache and control-flow counters for representative kernels at Darcy $141\times141$. Values use the longest captured invocation of each kernel. The final row reports a secondary WNO kernel.}
\label{tab:cache_branch_counters}
\small
\setlength{\tabcolsep}{3.5pt}
\renewcommand{\arraystretch}{1.08}
\begin{threeparttable}
\begin{tabular*}{\linewidth}{@{\extracolsep{\fill}}llrrrr@{}}

\toprule
Family & Dominant kernel & L1/TEX hit \% & Mem \% & Branch eff.\ \% & Divergent br. \\
\midrule
FNO & \texttt{regular\_fft\_r2c} & 12.8 & 72.5 & 97.50 & 23.4 \\
DeepONet & \texttt{ampere\_sgemm\_128x64\_tn} & 0.7 & 65.9 & 100.00 & 0.0 \\
WNO & \texttt{at::conv\_depthwise2d\_forwa} & 78.5 & 12.4 & 99.37 & 77.5 \\
Sp$^2$GNO & \texttt{at::CatArrayBatchedCopy\_al} & 36.6 & 89.1 & 100.00 & 0.0 \\
\midrule
WNO (secondary) & \texttt{detail::dgrad\_engine} & 0.0 & 4.9 & 55.61 & 11.4 \\
\bottomrule
\end{tabular*}
\begin{tablenotes}[flushleft]\footnotesize
\item Recorded on the longest captured invocation of the same kernel, whereas Tables~\ref{tab:appendix_fno_ncu_extended}, \ref{tab:appendix_deeponet_ncu_extended}, \ref{tab:appendix_wno_ncu_extended} and~\ref{tab:appendix_sp2gno_ncu_extended} report the mean over captured invocations. The final row is the secondary WNO convolution kernel, included because it is the one dominant-path kernel whose branch efficiency falls below $97\%$.
\end{tablenotes}
\end{threeparttable}

\end{table}

\FloatBarrier
\subsection{FNO Profiling Coverage}
\label{app:fno_profiling_extended}

Table~\ref{tab:appendix_fno_nsys_full} provides the complete-trace operation shares behind the FNO panel of Figure~\ref{fig:deployment_kernel_mix}.

\begin{table}[!htbp]
\centering
\caption{FNO Nsight Systems operation-class breakdown across 6 profiled cases. Values are shares of profiled CUDA kernel time.}
\label{tab:appendix_fno_nsys_full}
\small
\setlength{\tabcolsep}{4pt}
\renewcommand{\arraystretch}{1.08}
\begin{threeparttable}
\begin{tabular*}{\linewidth}{@{\extracolsep{\fill}}lrrrrrrl@{}}
\toprule
Case & \makecell{Total\\(ms)} & \makecell{FFT/\\Spectral} & \makecell{Dense/\\GEMM} & \makecell{Activ./\\Elem.} & \makecell{Move/\\Mat.} & \makecell{Other} & Dominant \\
\midrule
Burgers r2048 & 115 & 38.0 & 15.2 & 24.0 & 15.0 & 7.9 & FFT/Spectral \\
Burgers r4096 & 193 & 52.5 & 11.3 & 20.5 & 9.6 & 6.2 & FFT/Spectral \\
Burgers r8192 & 247 & 55.0 & 10.8 & 21.5 & 7.2 & 5.6 & FFT/Spectral \\
Darcy r141 & 431 & 30.1 & 18.3 & 30.1 & 21.4 & 0.1 & \emph{none} (tie) \\
Darcy r211 & 808 & 37.1 & 15.1 & 35.6 & 12.1 & -- & FFT/Spectral \\
Darcy r421 base & 3.91k & 53.5 & 7.8 & 23.2 & 3.6 & 11.9 & FFT/Spectral \\
\bottomrule
\end{tabular*}
\begin{tablenotes}[flushleft]\footnotesize
\item Dashes indicate class shares below the reporting threshold (1\%).
\end{tablenotes}
\end{threeparttable}
\end{table}

Table~\ref{tab:appendix_fno_ncu_extended} examines selected FNO kernels from these cases.

\begin{table}[!htbp]
\centering
\caption{FNO Nsight Compute counters for the top 3 captured kernels by duration in each case.}
\label{tab:appendix_fno_ncu_extended}
\scriptsize
\setlength{\tabcolsep}{3.5pt}
\renewcommand{\arraystretch}{1.06}
\begin{tabular}{@{}llrrrrr@{}}
\toprule
Case & Top kernel (class) & NCU ms & SM \% & Mem \% & L2 hit \% & Occ \% \\
\midrule
Burgers r2048 & \texttt{prime\_fft\_factor} (FFT) & 0.072 & 55 & 74 & 50 & 91 \\
 & \texttt{at::elementwise\_kernel} (Activ.) & 0.068 & 49 & 33 & 50 & 102 \\
 & \texttt{cutlass::Kernel2} (Dense) & 0.056 & 26 & 35 & 75 & 19 \\
\midrule
Burgers r8192 & \texttt{prime\_fft\_factor} (FFT) & 0.350 & 67 & 95 & 50 & 79 \\
 & \texttt{prime\_fft\_factor} (FFT) & 0.223 & 75 & 37 & 54 & 84 \\
 & \texttt{at::elementwise\_kernel} (Activ.) & 0.217 & 58 & 41 & 50 & 101 \\
\midrule
Darcy r141 & \texttt{regular\_fft\_r2c} (FFT) & 0.722 & 33 & 72 & 89 & 96 \\
 & \texttt{ampere\_sgemm\_128x32\_nn} (Dense) & 0.637 & 77 & 79 & 87 & 64 \\
 & \texttt{at::elementwise\_kernel} (Activ.) & 0.500 & 54 & 43 & 50 & 90 \\
\midrule
Darcy r211 & \texttt{regular\_fft\_r2c} (FFT) & 1.710 & 33 & 95 & 15 & 84 \\
 & \texttt{ampere\_sgemm\_128x32\_nn} (Dense) & 1.384 & 79 & 81 & 87 & 65 \\
 & \texttt{at::elementwise\_kernel} (Activ.) & 1.098 & 55 & 44 & 50 & 90 \\
\midrule
Darcy r421 base & \texttt{kernel\_wrapper} (Other) & 6.086 & 10 & 94 & 11 & 90 \\
 & \texttt{fused\_add\_gelu} (Activ.) & 3.401 & 49 & 60 & 28 & 94 \\
 & \texttt{at::elementwise\_kernel} (Activ.) & 3.380 & 57 & 40 & 50 & 106 \\
\bottomrule
\end{tabular}
\end{table}

The FFT share rises from $30\%$ on Darcy $141\times141$ to $53\text{--}55\%$ at the highest Burgers and Darcy resolutions, and the top spectral kernels reach memory throughput of $72\text{--}95\%$ at high occupancy while SM throughput remains lower and more variable, matching the kernel profile reported in Section~\ref{sec:law}.

\FloatBarrier
\subsection{DeepONet Profiling Coverage}
\label{app:deeponet_profiling_extended}

Table~\ref{tab:appendix_deeponet_nsys_full} provides the complete-trace operation shares behind the DeepONet panel of Figure~\ref{fig:deployment_kernel_mix}.

\begin{table}[!htbp]
\centering
\caption{DeepONet Nsight Systems operation-class breakdown across 6 profiled cases. Values are shares of profiled CUDA kernel time.}
\label{tab:appendix_deeponet_nsys_full}
\small
\setlength{\tabcolsep}{4pt}
\renewcommand{\arraystretch}{1.08}
\begin{threeparttable}
\begin{tabular*}{\linewidth}{@{\extracolsep{\fill}}lrrrrrrl@{}}
\toprule
Case & \makecell{Total\\(ms)} & \makecell{Dense/\\GEMM} & \makecell{Activ./\\Elem.} & \makecell{Move/\\Mat.} & \makecell{Reduct.} & \makecell{Other} & Dominant \\
\midrule
Burgers r2048 & 98.1 & 80.2 & 17.7 & 0.9 & 0.3 & 0.9 & Dense/GEMM \\
Burgers r8192 & 628 & 84.6 & 14.6 & 0.4 & 0.1 & 0.4 & Dense/GEMM \\
Darcy r141 & 863 & 83.1 & 16.2 & 0.4 & -- & 0.2 & Dense/GEMM \\
Darcy r281 & 3.26k & 82.8 & 16.8 & 0.3 & -- & 0.1 & Dense/GEMM \\
Darcy r141 large & 2.31k & 88.0 & 11.8 & 0.2 & -- & 0.1 & Dense/GEMM \\
Darcy r421 & 6.51k & 80.3 & 19.4 & 0.3 & -- & 0.1 & Dense/GEMM \\
\bottomrule
\end{tabular*}
\begin{tablenotes}[flushleft]\footnotesize
\item Dashes indicate class shares below the reporting threshold (1\%).
\end{tablenotes}
\end{threeparttable}
\end{table}

Table~\ref{tab:appendix_deeponet_ncu_extended} examines selected DeepONet kernels from these cases.

\begin{table}[!htbp]
\centering
\caption{DeepONet Nsight Compute counters for the top 3 captured kernels by duration in each case. Values are per-invocation means for each kernel name, pooled across launch geometries where present.}
\label{tab:appendix_deeponet_ncu_extended}
\scriptsize
\setlength{\tabcolsep}{3.5pt}
\renewcommand{\arraystretch}{1.06}
\begin{tabular}{@{}llrrrrr@{}}
\toprule
Case & Top kernel (class) & NCU ms & SM \% & Mem \% & L2 hit \% & Occ \% \\
\midrule
Burgers r2048 & \texttt{ampere\_sgemm\_64x64\_tn} (Dense) & 0.255 & 69 & 71 & 86 & 31 \\
 & \texttt{ampere\_sgemm\_32x128\_tn} (Dense) & 0.161 & 67 & 85 & 89 & 63 \\
 & \texttt{at::vectorized\_elementwise} (Activ.) & 0.049 & 37 & 70 & 50 & 96 \\
\midrule
Darcy r141 & \texttt{ampere\_sgemm\_128x64\_tn} (Dense) & 2.047 & 75 & 67 & 92 & 33 \\
 & \texttt{at::vectorized\_elementwise} (Activ.) & 0.432 & 36 & 77 & 50 & 90 \\
 & \texttt{ampere\_sgemm\_128x32\_tn} (Dense) & 0.379 & 59 & 58 & 99 & 64 \\
\midrule
Darcy r281 & \texttt{ampere\_sgemm\_128x64\_tn} (Dense) & 4.531 & 76 & 66 & 96 & 33 \\
 & \texttt{at::vectorized\_elementwise} (Activ.) & 0.711 & 37 & 78 & 50 & 90 \\
 & \texttt{ampere\_sgemm\_128x32\_tn} (Dense) & 0.565 & 67 & 69 & 99 & 67 \\
\midrule
Darcy r281 (FP16 native) & \texttt{ampere\_fp16\_s16816gemm} (Dense) & 0.555 & 52 & 77 & 90 & 18 \\
 & \texttt{at::vectorized\_elementwise} (Activ.) & 0.456 & 63 & 60 & 50 & 94 \\
 & \texttt{ampere\_fp16\_sgemm\_fp16\_128} (Dense) & 0.411 & 59 & 67 & 99 & 33 \\
\midrule
Darcy r141 large & \texttt{ampere\_sgemm\_64x64\_tn} (Dense) & 6.609 & 72 & 70 & 99 & 33 \\
 & \texttt{ampere\_sgemm\_128x64\_tn} (Dense) & 3.911 & 75 & 65 & 96 & 33 \\
 & \texttt{at::vectorized\_elementwise} (Activ.) & 0.655 & 36 & 77 & 50 & 89 \\
\midrule
Burgers r8192 & \texttt{ampere\_sgemm\_128x64\_tn} (Dense) & 1.377 & 75 & 66 & 92 & 32 \\
 & \texttt{ampere\_sgemm\_128x32\_tn} (Dense) & 0.446 & 68 & 69 & 100 & 64 \\
 & \texttt{at::vectorized\_elementwise} (Activ.) & 0.394 & 63 & 58 & 50 & 102 \\
\midrule
Darcy r421 & \texttt{ampere\_sgemm\_128x64\_tn} (Dense) & 3.466 & 76 & 66 & 97 & 33 \\
 & \texttt{cublasGemvParamsEx} (Dense) & 1.370 & 33 & 86 & 8 & 25 \\
 & \texttt{at::vectorized\_elementwise} (Activ.) & 1.280 & 64 & 65 & 50 & 93 \\
\bottomrule
\end{tabular}
\end{table}

Dense/GEMM accounts for $80\text{--}88\%$ of profiled kernel time across every case, and the dominant SGEMM tiles execute at high SM and memory throughput while achieving only $\sim\!33\%$ occupancy at higher-resolution operating points, describing a dense-tile profile.

\FloatBarrier
\subsection{WNO Profiling Coverage}
\label{app:wno_profiling_extended}

Table~\ref{tab:appendix_wno_nsys_full} provides the complete-trace operation shares behind the WNO panel of Figure~\ref{fig:deployment_kernel_mix}.

\begin{table}[!htbp]
\centering
\caption{WNO Nsight Systems operation-class breakdown across 10 profiled cases. Values are shares of profiled CUDA kernel time.}
\label{tab:appendix_wno_nsys_full}
\small
\setlength{\tabcolsep}{4pt}
\renewcommand{\arraystretch}{1.08}
\begin{threeparttable}
\begin{tabular*}{\linewidth}{@{\extracolsep{\fill}}lrrrrrl@{}}

\toprule
Case & \makecell{Total\\(ms)} & \makecell{Conv/\\Wavelet} & \makecell{Dense/\\GEMM} & \makecell{Activ./\\Elem.} & \makecell{Move/\\Mat.} & Dominant \\

\midrule
Burgers base r2048 & 648 & 57.0 & 2.8 & 9.1 & 31.1 & Conv/Wavelet \\
Burgers base r4096 & 944 & 64.2 & 2.7 & 8.4 & 24.6 & Conv/Wavelet \\
Burgers base r8192 & 1.36k & 70.3 & 2.6 & 8.1 & 18.9 & Conv/Wavelet \\
Burgers large r2048 & 917 & 62.2 & 2.7 & 7.4 & 27.7 & Conv/Wavelet \\
Burgers small r2048 & 509 & 49.6 & 3.3 & 10.6 & 36.5 & Conv/Wavelet \\
Darcy base r141 & 2.04k & 80.6 & 2.7 & 5.0 & 11.6 & Conv/Wavelet \\
Darcy base r281 & 2.89k & 81.1 & 3.0 & 6.9 & 9.0 & Conv/Wavelet \\
Darcy base r421 & 2.73k & 78.8 & 3.5 & 9.5 & 8.3 & Conv/Wavelet \\
Darcy large r141 & 3.08k & 86.1 & 1.8 & 3.6 & 8.5 & Conv/Wavelet \\
Darcy small r141 & 1.56k & 74.4 & 4.1 & 6.6 & 14.9 & Conv/Wavelet \\

\bottomrule
\end{tabular*}
\begin{tablenotes}[flushleft]\footnotesize
\item Dashes indicate class shares below the reporting threshold (1\%).
\end{tablenotes}
\end{threeparttable}
\end{table}

Table~\ref{tab:appendix_wno_ncu_extended} examines selected WNO kernels from these cases.

\begin{table}[!htbp]
\centering
\caption{WNO Nsight Compute counters for the top 3 captured kernels by duration in each case.}
\label{tab:appendix_wno_ncu_extended}
\scriptsize
\setlength{\tabcolsep}{3.5pt}
\renewcommand{\arraystretch}{1.06}
\begin{tabular}{@{}llrrrrr@{}}

\toprule
Case & Top kernel (class) & NCU ms & SM \% & Mem \% & L2 hit \% & Occ \% \\

\midrule
Burgers base r2048 & \texttt{cudnn::dgrad2d\_grouped\_dir} (Conv) & 0.197 & 61 & 14 & 65 & 66 \\
 & \texttt{at::conv\_depthwise2d\_forwa} (Conv) & 0.175 & 52 & 26 & 66 & 63 \\
 & \texttt{ampere\_sgemm\_32x128\_tn} (Dense) & 0.049 & 42 & 40 & 97 & 67 \\

\midrule
Burgers base r8192 & \texttt{cudnn::dgrad2d\_grouped\_dir} (Conv) & 0.737 & 65 & 15 & 67 & 65 \\
 & \texttt{at::conv\_depthwise2d\_forwa} (Conv) & 0.622 & 56 & 28 & 67 & 63 \\
 & \texttt{ampere\_sgemm\_32x128\_tn} (Dense) & 0.129 & 59 & 57 & 99 & 62 \\

\midrule
Darcy base r141 & \texttt{at::conv\_depthwise2d\_forwa} (Conv) & 0.621 & 57 & 12 & 72 & 57 \\
 & \texttt{ampere\_sgemm\_32x128\_tn} (Dense) & 0.150 & 63 & 59 & 93 & 63 \\
 & \texttt{at::CatArrayBatchedCopy} (Move) & 0.061 & 38 & 22 & 70 & 89 \\

\midrule
Darcy base r421 & \texttt{at::conv\_depthwise2d\_forwa} (Conv) & 3.542 & 60 & 12 & 80 & 59 \\
 & \texttt{ampere\_sgemm\_32x128\_tn} (Dense) & 0.877 & 71 & 66 & 93 & 65 \\
 & \texttt{at::CatArrayBatchedCopy} (Move) & 0.326 & 51 & 40 & 75 & 78 \\

\midrule
Darcy large r141 & \texttt{at::conv\_depthwise2d\_forwa} (Conv) & 1.142 & 58 & 13 & 72 & 57 \\
 & \texttt{ampere\_sgemm\_32x128\_tn} (Dense) & 0.154 & 63 & 61 & 97 & 65 \\
 & \texttt{at::CatArrayBatchedCopy} (Move) & 0.064 & 39 & 21 & 70 & 89 \\

\bottomrule
\end{tabular}
\end{table}

Conv/Wavelet kernels rise from $50\text{--}70\%$ on the Burgers cases to $74\text{--}86\%$ on Darcy, and the top kernel of each case sits at memory throughput of $12\text{--}15\%$, the depthwise-forward kernel on Darcy and the grouped-gradient kernel on Burgers, where the secondary depthwise-forward kernels reach $26\text{--}28\%$, describing a convolution-heavy multiresolution-transform profile.

\FloatBarrier
\subsection{\texorpdfstring{Sp$^2$GNO}{Sp2GNO} Profiling Coverage}
\label{app:sp2gno_profiling_extended}

Table~\ref{tab:appendix_sp2gno_nsys_full} provides the complete-trace operation shares behind the Sp$^2$GNO panel of Figure~\ref{fig:deployment_kernel_mix}.

\begin{table}[!htbp]
\centering
\caption{Sp$^2$GNO Nsight Systems operation-class breakdown across 11 profiled cases. Values are shares of profiled CUDA kernel time.}
\label{tab:appendix_sp2gno_nsys_full}
\small
\setlength{\tabcolsep}{4pt}
\renewcommand{\arraystretch}{1.08}
\begin{threeparttable}
\begin{tabular*}{\linewidth}{@{\extracolsep{\fill}}lrrrrrrl@{}}

\toprule
Case & \makecell{Total\\(ms)} & \makecell{Dense/\\GEMM} & \makecell{Activ./\\Elem.} & \makecell{Move/\\Mat.} & \makecell{Reduct.} & \makecell{Other} & Dominant \\

\midrule
Burgers base s2048 & 2.69k & 30.1 & 9.6 & 42.8 & 17.5 & -- & Move/Mat. \\
Burgers base s4096 & 3.03k & 27.5 & 9.3 & 45.8 & 17.3 & -- & Move/Mat. \\
Burgers large s2048 & 2.95k & 21.6 & 9.0 & 34.9 & 4.9 & 29.5 & Move/Mat. \\
Burgers small s2048 & 2.66k & 27.4 & 5.3 & 25.2 & 4.5 & 37.5 & Other \\
Darcy base r141 & 17.01k & 24.5 & 9.9 & 57.6 & 7.9 & -- & Move/Mat. \\
Darcy base r211 & 38.34k & 23.9 & 10.8 & 56.9 & 8.4 & -- & Move/Mat. \\
Darcy large r141 & 26.77k & 17.9 & 11.6 & 50.3 & 2.6 & 17.6 & Move/Mat. \\
Darcy small r141 & 17.74k & 23.2 & 5.8 & 44.0 & 2.6 & 24.4 & Move/Mat. \\

\midrule
Heat Exch. -- Full (10L) & 19.00k & 22.4 & 13.6 & 59.8 & 4.2 & -- & Move/Mat. \\
Heat Exch. -- 2-layer & 6.38k & 25.0 & 13.6 & 56.6 & 4.8 & -- & Move/Mat. \\
Heat Exch. -- Spectral-only & 3.73k & 38.0 & 9.7 & 5.8 & 46.5 & -- & Reduct. \\

\bottomrule
\end{tabular*}
\begin{tablenotes}[flushleft]\footnotesize
\item Dashes indicate class shares below the reporting threshold (1\%).
\end{tablenotes}
\end{threeparttable}
\end{table}

Table~\ref{tab:appendix_sp2gno_ncu_extended} examines selected Sp$^2$GNO kernels from these cases.

\begin{table}[!htbp]
\centering
\caption{Sp$^2$GNO Nsight Compute counters for the top 3 captured kernels by duration in each case.}
\label{tab:appendix_sp2gno_ncu_extended}
\scriptsize
\setlength{\tabcolsep}{3.5pt}
\renewcommand{\arraystretch}{1.06}
\begin{tabular}{@{}llrrrrr@{}}

\toprule
Case & Top kernel (class) & NCU ms & SM \% & Mem \% & L2 hit \% & Occ \% \\

\midrule
Burgers base s2048 & \texttt{at::vectorized\_layer\_norm} (Reduct.) & 0.360 & 55 & 30 & 60 & 73 \\
 & \texttt{at::indexSelectLargeIndex} (Move) & 0.260 & 52 & 11 & 84 & 68 \\
 & \texttt{ampere\_sgemm\_32x128\_tn} (Dense) & 0.243 & 69 & 75 & 82 & 63 \\

\midrule
Burgers base s4096 & \texttt{at::vectorized\_layer\_norm} (Reduct.) & 0.683 & 56 & 31 & 61 & 73 \\
 & \texttt{at::CatArrayBatchedCopy\_al} (Move) & 0.549 & 22 & 86 & 76 & 90 \\
 & \texttt{at::indexSelectLargeIndex} (Move) & 0.490 & 54 & 12 & 84 & 67 \\

\midrule
Darcy base r141 & \texttt{at::CatArrayBatchedCopy\_al} (Move) & 7.123 & 19 & 89 & 78 & 96 \\
 & \texttt{at::indexSelectLargeIndex} (Move) & 3.480 & 47 & 9 & 90 & 69 \\
 & \texttt{at::\_scatter\_gather\_elemen} (Move) & 2.171 & 52 & 41 & 46 & 103 \\

\midrule
Darcy base r211 & \texttt{at::CatArrayBatchedCopy\_al} (Move) & 9.898 & 19 & 89 & 78 & 98 \\
 & \texttt{at::indexSelectLargeIndex} (Move) & 6.311 & 38 & 8 & 90 & 67 \\
 & \texttt{at::\_scatter\_gather\_elemen} (Move) & 3.826 & 45 & 36 & 46 & 102 \\

\midrule
Darcy large r141 & \texttt{at::CatArrayBatchedCopy\_al} (Move) & 6.845 & 19 & 89 & 78 & 96 \\
 & \texttt{at::indexSelectLargeIndex} (Move) & 5.557 & 41 & 8 & 93 & 70 \\
 & \texttt{at::\_scatter\_gather\_elemen} (Move) & 3.259 & 49 & 42 & 53 & 103 \\

\midrule
Heat Exch. -- Full (10L) & \texttt{indexSelectLargeIndex} (Move) & 3.738 & 56 & 11 & 94 & 67 \\
 & \texttt{scatter\_gather\_elementwise} (Move) & 1.988 & 57 & 46 & 48 & 93 \\
 & \texttt{ampere\_sgemm\_32x128\_tn} (Dense) & 1.445 & 74 & 82 & 82 & 63 \\

\midrule
Heat Exch. -- 2-layer & \texttt{indexSelectLargeIndex} (Move) & 3.738 & 56 & 11 & 94 & 67 \\
 & \texttt{scatter\_gather\_elementwise} (Move) & 1.984 & 57 & 46 & 48 & 93 \\
 & \texttt{CatArrayBatchedCopy\_al} (Move) & 1.001 & 24 & 68 & 70 & 91 \\

\midrule
Heat Exch. -- Spectral-only & \texttt{vectorized\_layer\_norm} (Reduct.) & 0.679 & 56 & 33 & 56 & 72 \\
 & \texttt{ampere\_sgemm\_32x128\_tn} (Dense) & 0.204 & 63 & 77 & 81 & 58 \\
 & \texttt{ampere\_sgemm\_64x32\_sliced1x4} (Dense) & 0.167 & 60 & 56 & 44 & 33 \\
 
\bottomrule
\end{tabular}
\end{table}

Movement and materialization kernels are the largest single class in seven of the eight structured Burgers and Darcy cases, at $35\text{--}58\%$ of profiled time, and on Darcy the top kernels include \texttt{CatArrayBatchedCopy}, \texttt{indexSelectLargeIndex}, and \texttt{scatter\_gather} operations reaching memory throughput of $89\%$ at high per-kernel duration, matching the dataset-dependent movement-heavy profile reported in Section~\ref{sec:law}.

\FloatBarrier
\subsection{Exploratory Prediction of Cross-Platform Latency}
\label{subsec:mechanism_law}

We test whether kernel-class shares predict cross-platform latency using an
exploratory regression. The assessment criterion was not preregistered.
This section reports the original fit using TorchScript timings on the
near-asset platform. The backend-matched fit in the main text
($R^2 = 0.30$, worst held-out $2.13\times$) is reported in Supplementary
Note~\ref{app:eager_campaign}.

The quantity to be predicted is the cost movement a path experiences when it is
relocated between hardware regimes. The predictor is a single number available
from an Nsight Systems trace on the near-asset platform: the share $\varphi$ of
profiled CUDA kernel time falling in selected classes, namely,
movement and materialization together with dense GEMM-like kernels. Writing $s$
for the ratio of near-asset to server-reference sustained median latency of the
same checkpoint and request path, the relation
\begin{equation}
\log s \;=\; \alpha + \beta\,\varphi + \varepsilon
\label{eq:mechanism_law}
\end{equation}
uses the natural logarithm and a fractional share $\varphi\in[0,1]$.
Here $\alpha$ is the intercept, $\beta$ the slope and $\varepsilon$ the residual in log space. The response is $s=J/G$, where $J$ and $G$ are the Jetson and GH200 latencies in the same units.
$R^2$ is evaluated in log space. A held-out factor is
$\exp(|\log\hat{s}-\log s|)$, where $\hat{s}=\exp(\alpha+\beta\varphi)$.
The model was fitted across the fourteen (family, problem, scale) configurations measured
under the sustained protocol on both platforms, with the three heat exchanger
pathway variants held out. The stated exploratory acceptance criterion was
$R^2\ge0.6$ together with held-out predictions within a factor of two.

Under the TorchScript near-asset rows of the long-form manuscript the fit
fails the first condition and only marginally meets the second. The
backend-matched refit reported in Supplementary Note~\ref{app:eager_campaign} fails both. The original mixed-backend fit returns $\beta=1.61$ with a percentile
bootstrap $95\%$ interval of $[0.27,\,3.16]$ over $10{,}000$ resamples,
$R^2=0.25$, and a largest held-out ratio-residual of $1.99\times$ on the
spectral-only heat exchanger variant. Restricting the fit to the Darcy
$141\times141$ configurations raises $R^2$ to $0.71$ but degrades the held-out
residual to $3.05\times$, indicating weaker transfer to the held-out cases. Equation~\eqref{eq:mechanism_law}
does not meet the forecasting criterion. The kernel profiles remain
descriptive measurements of the evaluated paths.

The failed fit motivates considering additional variables, without identifying their causal contributions.
The fit explains little variance within the Burgers $r=2048$ configurations
($R^2=0.05$, $n=6$) but more within the Darcy $141\times141$ configurations,
and the two groups differ in both workload size and kernel composition. The
Burgers paths complete in $1.0$ to $14.6$~ms on the server-reference platform,
where launch, occupancy and workload size are competing explanations that the reported counters do not isolate. The clearest instance
is the branch--trunk path, which carries $\varphi=0.81$ on Burgers and $\varphi=0.84$
on Darcy, against measured $s$ of
$1.6\times$ and $7.4\times$. Adding $\log$ near-asset latency as a second
regressor raises $R^2$ to $0.81$ and retains a positive $\varphi$ coefficient,
but the added predictor appears in the response itself, $\log s=\log J-\log G$. This mathematical coupling prevents interpreting the fit improvement as independent evidence that workload size causes the residuals.

The fit spans two
platforms and cannot resolve the contribution of the accompanying software-stack
change (Supplementary Note~\ref{app:platform_details}), so $\beta$ would absorb both. The near-asset and server-reference measurements of the Fourier and branch--trunk
paths were collected under different backends, TorchScript and eager
respectively, so $s$ for those two families carries a backend component as well. The current backend-matched fit uses measured eager rows where available and one explicitly imputed DeepONet large row (Supplementary Note~\ref{app:eager_fit}). It is distinct from the legacy short-run rescaling sensitivity.


\FloatBarrier
\section*{G. Per-family records}

\FloatBarrier
\section{FNO Supplementary Results}
\label{app:fno_supplementary}

The FNO records cover held-out error, short-run deployment, precision support,
sustained telemetry and the resolution frontier. Cross-family profiles appear
in Supplementary Note~\ref{app:extended_profiling}, with additional FNO
counters in Section~\ref{app:fno_profiling}.

\textit{Reporting conventions throughout the appendices.} Unless a table states otherwise, sustained measurements use batch size one over 120-second windows, and each entry averages $R=3$ repetitions. Power is mean \texttt{VDD\_IN}. System RAM and temperature are within-window maxima, with temperature taken across all recorded sensors. Telemetry is sampled at 100~ms (Section~\ref{subsec:telemetry_profiling}).

Short-run tables report synchronized latency and peak CUDA allocation. Sustained tables report energy and peak system RAM. RAM includes the operating system and other resident processes, so its baseline can differ between sessions. It is interpreted within each family and precision sweep.

The per-family Nsight Compute tables average captured invocations of each kernel. Table~\ref{tab:cache_branch_counters} instead selects the longest captured invocation. These profiler measurements describe executed kernels. Deployment latency comes from the separate synchronized inference harness.

\FloatBarrier
\subsection{Held-Out Checkpoint Error}
\label{app:fno_validity}

Table~\ref{tab:appendix_fno_resolution_validity} reports held-out errors for the resolution-ladder checkpoints used in Section~\ref{subsec:accuracy_conditioned}. The model-scale sweep in Table~\ref{tab:appendix_fno_fp32_full} compares the costs of selected checkpoints at different capacities. Table~\ref{tab:appendix_fno_ablation_validity} records the ablation checkpoints and their errors.

\begin{table}[!htbp]
\centering
\caption{FNO resolution-scaling checkpoints and mean held-out decoded-space relative $L_2$ error.}
\label{tab:appendix_fno_resolution_validity}
\small
\setlength{\tabcolsep}{4pt}
\renewcommand{\arraystretch}{1.08}
\begin{tabular*}{0.92\textwidth}{@{\extracolsep{\fill}}llrrr@{}}
\toprule
Task & Model group & Resolution & Params & Held-out relative $L_2$ \\
\midrule
Burgers & base\_r512  & 512  & 235,537 & 0.009102 \\
Burgers & base\_r1024 & 1024 & 235,537 & 0.001072 \\
Burgers & base\_r2048 & 2048 & 235,537 & 0.000847 \\
Burgers & base\_r4096 & 4096 & 235,537 & 0.000688 \\
Burgers & base\_r8192 & 8192 & 235,537 & 0.000608 \\
\midrule
Darcy & base\_r85  & $85\times85$   & 3,287,553 & 0.015723 \\
Darcy & base\_r141 & $141\times141$ & 3,287,553 & 0.015022 \\
Darcy & base\_r211 & $211\times211$ & 3,287,553 & 0.014317 \\
Darcy & base\_r281 & $281\times281$ & 3,287,553 & 0.013366 \\
Darcy & base\_r421 & $421\times421$ & 3,287,553 & 0.013308 \\
\bottomrule
\end{tabular*}
\end{table}

Table~\ref{tab:appendix_fno_ablation_validity} switches from resolution-specific checkpoints to architectural ablations.

\begin{table}[!htbp]
\centering
\caption{FNO ablation checkpoints, selected seeds and mean held-out decoded-space relative $L_2$ error.}
\label{tab:appendix_fno_ablation_validity}
\small
\setlength{\tabcolsep}{4pt}
\renewcommand{\arraystretch}{1.08}
\begin{tabular*}{0.92\textwidth}{@{\extracolsep{\fill}}llrrrr@{}}
\toprule
Task & Ablation & Resolution & Params & Selected seed & Held-out relative $L_2$ \\
\midrule
Burgers & modes12  & 2048 & 124,945 & 1 & 0.000916 \\
Burgers & modes16  & 2048 & 161,809 & 2 & 0.000914 \\
Burgers & modes32  & 2048 & 309,265 & 1 & 0.000824 \\
Burgers & nocoords & 2048 & 235,489 & 0 & 0.000944 \\
Burgers & pad0     & 2048 & 235,537 & 1 & 0.000545 \\
Burgers & pad40    & 2048 & 235,537 & 1 & 0.000927 \\
\midrule
Darcy & modes12  & $141\times141$ & 1,853,953 & 1 & 0.014766 \\
Darcy & modes24  & $141\times141$ & 7,383,553 & 1 & 0.014457 \\
Darcy & nocoords & $141\times141$ & 3,287,473 & 2 & 0.016576 \\
Darcy & pad0     & $141\times141$ & 3,287,553 & 1 & 0.013092 \\
Darcy & pad15    & $141\times141$ & 3,287,553 & 0 & 0.014260 \\
\bottomrule
\end{tabular*}
\end{table}
\subsection{FP32 Deployment Tables}
\label{app:fno_fp32_deployment}

Table~\ref{tab:appendix_fno_fp32_full} compares eager and TorchScript execution across scales and resolutions. Table~\ref{tab:appendix_fno_fp32_ablation_compact} reports the ablations.

\begin{table}[!htbp]
\centering
\caption{FNO short-run FP32 latency and peak CUDA allocation on Jetson at batch size one. Separate memory captures are identified in the accompanying text.}
\label{tab:appendix_fno_fp32_full}
\scriptsize
\setlength{\tabcolsep}{3pt}
\renewcommand{\arraystretch}{1.04}
\begin{tabular}{@{}lllrrrrr@{}}
\toprule
Experiment & Type & Backend & Params & Resolution & Median ms & P95 ms & Peak CUDA alloc.\ MiB \\
\midrule
burgers\_fno\_small & scale & eager & 72,033 & 2048 & 4.826 & 4.889 & 10.19 \\
burgers\_fno\_small & scale & TorchScript & 72,033 & 2048 & 3.168 & 3.244 & 9.93 \\
\addlinespace[2pt]
burgers\_fno\_base & scale & eager & 235,537 & 2048 & 4.794 & 4.864 & 12.17 \\
burgers\_fno\_base & scale & TorchScript & 235,537 & 2048 & 3.175 & 3.252 & 11.78 \\
\addlinespace[2pt]
burgers\_fno\_large & scale & eager & 820,033 & 2048 & 6.536 & 6.611 & 17.33 \\
burgers\_fno\_large & scale & TorchScript & 820,033 & 2048 & 4.343 & 4.501 & 16.82 \\
\midrule
darcy\_fno\_small & scale & eager & 667,713 & $141\times141$ & 6.767 & 6.883 & 27.78 \\
darcy\_fno\_small & scale & TorchScript & 667,713 & $141\times141$ & 5.866 & 5.945 & 25.52 \\
\addlinespace[2pt]
darcy\_fno\_base & scale & eager & 3,287,553 & $141\times141$ & 7.352 & 7.443 & 54.26 \\
darcy\_fno\_base & scale & TorchScript & 3,287,553 & $141\times141$ & 6.661 & 6.723 & 50.60 \\
\addlinespace[2pt]
darcy\_fno\_large & scale & eager & 28,345,217 & $141\times141$ & 25.955 & 27.140 & 265.50 \\
darcy\_fno\_large & scale & TorchScript & 28,345,217 & $141\times141$ & 25.112 & 25.313 & 260.93 \\
\midrule
burgers\_fno\_base\_r512 & resolution & eager & 235,537 & 512 & 4.705 & 4.829 & 10.97 \\
burgers\_fno\_base\_r512 & resolution & TorchScript & 235,537 & 512 & 3.167 & 3.269 & 10.97 \\
\addlinespace[2pt]
burgers\_fno\_base\_r1024 & resolution & eager & 235,537 & 1024 & 4.643 & 4.767 & 11.07 \\
burgers\_fno\_base\_r1024 & resolution & TorchScript & 235,537 & 1024 & 3.073 & 3.154 & 11.07 \\
\addlinespace[2pt]
burgers\_fno\_base\_r2048 & resolution & eager & 235,537 & 2048 & 4.898 & 4.981 & 12.17 \\
burgers\_fno\_base\_r2048 & resolution & TorchScript & 235,537 & 2048 & 3.279 & 3.350 & 11.78 \\
\addlinespace[2pt]
burgers\_fno\_base\_r4096 & resolution & eager & 235,537 & 4096 & 4.857 & 4.925 & 14.45 \\
burgers\_fno\_base\_r4096 & resolution & TorchScript & 235,537 & 4096 & 3.179 & 3.255 & 13.66 \\
\addlinespace[2pt]
burgers\_fno\_base\_r8192 & resolution & eager & 235,537 & 8192 & 4.720 & 4.799 & 18.99 \\
burgers\_fno\_base\_r8192 & resolution & TorchScript & 235,537 & 8192 & 3.349 & 3.398 & 17.43 \\
\midrule
darcy\_fno\_base\_r85 & resolution & eager & 3,287,553 & $85\times85$ & 6.480 & 6.610 & 41.66 \\
darcy\_fno\_base\_r85 & resolution & TorchScript & 3,287,553 & $85\times85$ & 4.722 & 4.757 & 40.58 \\
\addlinespace[2pt]
darcy\_fno\_base\_r141 & resolution & eager & 3,287,553 & $141\times141$ & 7.326 & 7.570 & 54.26 \\
darcy\_fno\_base\_r141 & resolution & TorchScript & 3,287,553 & $141\times141$ & 6.685 & 6.780 & 50.60 \\
\addlinespace[2pt]
darcy\_fno\_base\_r211 & resolution & eager & 3,287,553 & $211\times211$ & 14.816 & 16.025 & 78.43 \\
darcy\_fno\_base\_r211 & resolution & TorchScript & 3,287,553 & $211\times211$ & 14.075 & 14.622 & 70.47 \\
\addlinespace[2pt]
darcy\_fno\_base\_r281 & resolution & eager & 3,287,553 & $281\times281$ & 31.472 & 33.603 & 112.65 \\
darcy\_fno\_base\_r281 & resolution & TorchScript & 3,287,553 & $281\times281$ & 30.282 & 31.048 & 98.82 \\
\addlinespace[2pt]
darcy\_fno\_base\_r421 & resolution & eager & 3,287,553 & $421\times421$ & 79.263 & 82.440 & 205.68 \\
darcy\_fno\_base\_r421 & resolution & TorchScript & 3,287,553 & $421\times421$ & 76.095 & 76.903 & 175.31 \\
\bottomrule
\end{tabular}
\end{table}

Table~\ref{tab:appendix_fno_fp32_full} uses the following measurement conventions. Timing columns average three repetitions. For 14 TorchScript rows whose timing records omitted CUDA allocation, the allocation column comes from a separate single memory-capture run of the same configuration. The Burgers @2048 and Darcy @$141\times141$ resolution rows retain allocation in their timing records.

\begin{table}[!htbp]
\centering
\caption{Short-run TorchScript FP32 latency and peak CUDA allocation for FNO ablations.}
\label{tab:appendix_fno_fp32_ablation_compact}
\scriptsize
\setlength{\tabcolsep}{3pt}
\renewcommand{\arraystretch}{1.04}
\begin{tabular}{@{}lllrrrr@{}}
\toprule
Task & Experiment & Backend & Params & Median ms & P95 ms & Peak CUDA alloc.\ MiB \\
\midrule
Burgers & base\_modes12 & TorchScript & 124,945 & 3.120 & 3.179 & 10.93 \\
\addlinespace[2pt]
Burgers & base\_modes16 & TorchScript & 161,809 & 3.198 & 3.255 & 11.22 \\
\addlinespace[2pt]
Burgers & base\_modes32 & TorchScript & 309,265 & 3.215 & 3.265 & 12.34 \\
\addlinespace[2pt]
Burgers & base\_nocoords & TorchScript & 235,489 & 3.179 & 3.229 & 11.78 \\
\addlinespace[2pt]
Burgers & base\_pad0 & TorchScript & 235,537 & 2.984 & 3.092 & 11.76 \\
\addlinespace[2pt]
Burgers & base\_pad40 & TorchScript & 235,537 & 3.080 & 3.241 & 11.79 \\
\midrule
Darcy & base\_modes12 & TorchScript & 1,853,953 & 5.970 & 6.066 & 39.61 \\
\addlinespace[2pt]
Darcy & base\_modes24 & TorchScript & 7,383,553 & 8.248 & 8.523 & 82.27 \\
\addlinespace[2pt]
Darcy & base\_nocoords & TorchScript & 3,287,473 & 6.579 & 6.657 & 50.60 \\
\addlinespace[2pt]
Darcy & base\_pad0 & TorchScript & 3,287,553 & 9.438 & 9.604 & 51.54 \\
\addlinespace[2pt]
Darcy & base\_pad15 & TorchScript & 3,287,553 & 6.680 & 6.823 & 52.01 \\
\bottomrule
\end{tabular}
\end{table}

FP32 latency grows monotonically with resolution on Darcy and stays essentially flat on Burgers: eager Burgers latency remains under 5~ms up to $r=8192$, while Darcy scales from 6.5~ms at $85\times85$ to 79.3~ms at $421\times421$ under the base configuration. Ablation variants track the base configuration closely, indicating that mode count and coordinate encoding are secondary to resolution as an FP32 latency driver. Peak CUDA allocation grows from 10.97~MiB at Burgers $r=512$ to 18.99~MiB at $r=8192$, and from 41.66~MiB at Darcy $85\times85$ to 205.68~MiB at $421\times421$. Thus the allocated tensor working set grows even where latency remains nearly constant.

TorchScript reduces latency consistently but not uniformly: the benefit holds near one third across the entire Burgers ladder and on the Burgers scale group, then shrinks sharply with Darcy resolution, from $27\%$ at $85\times85$ to $9\%$ at $141\times141$ and at or under $5\%$ for $211\times211$ and larger.

TorchScript also modestly lowers peak CUDA allocation relative to eager execution at every resolution where the two differ (Burgers base: $12.17\rightarrow11.78$~MiB; Darcy base @$421\times421$: $205.68\rightarrow175.31$~MiB), though the two backends allocate identically at the smallest Burgers resolutions ($r=512$, $r=1024$), at the reported precision. The reduction grows monotonically along each ladder, reaching $8.2\%$ at Burgers $r=8192$ and $14.8\%$ at Darcy @$421\times421$. This differs in shape from DeepONet (Supplementary Note~\ref{app:deeponet_supplementary}), where backend choice moves peak allocation by under $1\%$ across most of the sweep and only becomes material at the two largest Darcy resolutions; for FNO, backend selection is therefore a workload-dependent optimization on both latency and memory across the whole ladder, not on latency alone.

\FloatBarrier
\subsection{Precision Support and Numerical Perturbation}
\label{app:fno_precision}

The admission gate defined in Section~\ref{sec:runtime-path-deployment} restricts precision-mode characterization to runtime paths that execute successfully. For FNO, only FP32 and TF32 are fully admitted among the five tested precision modes. The recorded failure classes combine distinct shape and datatype restrictions. Non-power-of-two transform lengths explain the representative padded Darcy FP16 failure, but not Burgers \texttt{pad0}@2048. The recorded failure instead occurs in spectral \texttt{einsum} with \texttt{expected scalar type ComplexFloat but found ComplexHalf}. BF16 is refused one stage earlier, before any cuFFT call is made, at a dispatch-level check in the installed PyTorch build (\texttt{Unsupported dtype BFloat16}); cuFFT's own user guide documents a bfloat16 transform mode (the \texttt{nv\_bfloat16} type, SM80 and above, under the same power-of-two restriction as half precision), so the refusal here is a property of this PyTorch build's operator coverage rather than of the underlying library's datatype support.

\begin{table}[!htbp]
\centering
\caption{FNO precision execution counts across 27 checkpoints and both backends.}
\label{tab:appendix_fno_precision_count}
\small
\setlength{\tabcolsep}{5pt}
\renewcommand{\arraystretch}{1.08}
\begin{tabular*}{0.75\textwidth}{@{\extracolsep{\fill}}lrrr@{}}
\toprule
Precision mode & Tested backend-config pairs & Success & Failure \\
\midrule
TF32 & 54 & 54 & 0 \\
BF16 autocast & 54 & 0 & 54 \\
FP16 autocast & 54 & 0 & 54 \\
FP16 native & 54 & 0 & 54 \\
\midrule
Total & 216 & 54 & 162 \\
\bottomrule
\end{tabular*}
\end{table}

The execution counts in Table~\ref{tab:appendix_fno_precision_count} establish which paths return an output. Table~\ref{tab:appendix_fno_precision_numerics_representative} then measures the admitted TF32 output against its FP32 reference.

\begin{table}[!htbp]
\centering
\caption{Representative FNO numerical perturbation relative to FP32 output.}
\label{tab:appendix_fno_precision_numerics_representative}
\small
\setlength{\tabcolsep}{4pt}
\renewcommand{\arraystretch}{1.08}
\begin{threeparttable}
\begin{tabular*}{0.92\textwidth}{@{\extracolsep{\fill}}llrrrr@{}}
\toprule
Case & Backend & TF32 & BF16 autocast & FP16 autocast & FP16 native \\
\midrule
Burgers base @2048 & TorchScript & 0.0000895 & N/A & N/A & N/A \\
\addlinespace[2pt]
Darcy base @$141\times141$ & TorchScript & 0.0000181 & N/A & N/A & N/A \\
\addlinespace[2pt]
Darcy base @$281\times281$ & TorchScript & 0.0000548 & N/A & N/A & N/A \\
\addlinespace[2pt]
Darcy large @$141\times141$ & TorchScript & 0.0000008 & N/A & N/A & N/A \\
\bottomrule
\end{tabular*}
\begin{tablenotes}[flushleft]\footnotesize
\item Values are relative-$L_2$ differences between reduced-precision and FP32 predictions on the deployment request bank, selected across the Burgers and Darcy operating points that anchor the main-text precision discussion. N/A marks precision modes for which the runtime path itself does not admit (Table~\ref{tab:appendix_fno_precision_count}), so no output pair exists to compare.
\end{tablenotes}
\end{threeparttable}

\end{table}

TF32 perturbation stays near or below $10^{-4}$ at every measured operating point, an order of magnitude tighter than the $10^{-3}$--$10^{-2}$ range observed for DeepONet's BF16/FP16 modes (Supplementary Note~\ref{app:deeponet_supplementary}, Table~\ref{tab:appendix_deeponet_precision_numerics_representative}), consistent with TF32's retained FP32 accumulation. The perturbation is not monotonic in resolution or parameter count: it is smallest for the large Darcy checkpoint ($8\times10^{-7}$ at $141\times141$) and largest, among the Darcy operating points, for the base checkpoint evaluated at $281\times281$ ($5.5\times10^{-5}$), so numerical fidelity under TF32 reflects the specific transform sizes exercised by a given checkpoint rather than a fixed property of the architecture.

The per-attempt JSON records resolve the aggregate failure classes. BF16 autocast fails with \texttt{Unsupported dtype BFloat16} in all 54 pairs. For each FP16 policy, 52 pairs report cuFFT non-power-of-two shapes and the eager and TorchScript Burgers \texttt{pad0}@2048 pairs report a ComplexFloat/ComplexHalf mismatch at spectral \texttt{einsum}. The archived precision sweep also contains one unsuccessful FP32 eager attempt (Burgers base seed 3, \texttt{CUBLAS\_STATUS\_ALLOC\_FAILED}). It is not counted as a reduced-precision failure in the table.

\begin{table}[!htbp]
\centering
\caption{BF16/FP16 failure classes for full-path FNO deployment across the 27 admitted checkpoints.}
\label{tab:appendix_fno_precision_failure_detail}
\small
\setlength{\tabcolsep}{4pt}
\renewcommand{\arraystretch}{1.08}
\begin{tabular*}{0.92\textwidth}{@{\extracolsep{\fill}}lllr@{}}
\toprule
Backend & Precision mode & Failure class & Count \\
\midrule
eager       & BF16 autocast & \texttt{fft\_bf16\_unsupported}          & 27 \\
TorchScript & BF16 autocast & \texttt{fft\_bf16\_unsupported}          & 27 \\
eager       & FP16 autocast & \texttt{fp16\_fft\_nonpow2\_or\_dtype}   & 27 \\
TorchScript & FP16 autocast & \texttt{fp16\_fft\_nonpow2\_or\_dtype}   & 27 \\
eager       & FP16 native   & \texttt{fp16\_fft\_nonpow2\_or\_dtype}   & 27 \\
TorchScript & FP16 native   & \texttt{fp16\_fft\_nonpow2\_or\_dtype}   & 27 \\
\bottomrule
\end{tabular*}
\end{table}

Table~\ref{tab:appendix_fno_precision_numerics_representative} reports perturbation for TF32; BF16 and FP16 return no output in the recorded sweep (Table~\ref{tab:appendix_fno_precision_failure_detail}).

\FloatBarrier
\subsection{Sustained Energy, Memory, and Thermal Measurements}
\label{app:fno_sustained_measurements}

Table~\ref{tab:appendix_fno_long_energy_full} records the sustained FNO operating points. Compare energy with both throughput and module power within each workload, and keep these measurements separate from the short-run timing tables.

\begin{table}[!htbp]
\centering
\caption{Sustained FNO latency, throughput, module power, energy per inference, peak system RAM and temperature on Jetson.}
\label{tab:appendix_fno_long_energy_full}
\scriptsize
\setlength{\tabcolsep}{3.0pt}
\renewcommand{\arraystretch}{1.08}
\begin{tabular}{@{}l l r r r r r r r r@{}}
\toprule
Case & Precision & \makecell[r]{Median\\(ms)} & \makecell[r]{P95\\(ms)} & \makecell[r]{Thrpt\\(inf/s)} & \makecell[r]{Avg pwr\\(W)} & \makecell[r]{P95 pwr\\(W)} & \makecell[r]{Energy\\(J/inf)} & \makecell[r]{Peak RAM\\(MB)} & \makecell[r]{Temp\\($^\circ$C)} \\
\midrule
Burgers base @2048 & FP32 strict & 3.399 & 3.463 & 293.88 & 10.901 & 11.001 & 0.0371 & 3923 & 65.8 \\
Burgers base @2048 & TF32 & 3.214 & 3.301 & 310.37 & 10.466 & 10.548 & 0.0337 & 3900 & 62.8 \\
Burgers base @8192 & FP32 strict & 4.598 & 4.684 & 216.18 & 17.300 & 17.446 & 0.0800 & 3889 & 74.0 \\
\addlinespace[4pt]
Darcy base @$85\times85$ & FP32 strict & 5.050 & 5.123 & 196.72 & 19.007 & 19.111 & 0.0966 & 4060 & 74.4 \\
Darcy base @$141\times141$ & FP32 strict & 7.599 & 8.192 & 129.07 & 21.529 & 21.628 & 0.1668 & 3947 & 74.6 \\
Darcy base @$141\times141$ & TF32 & 6.654 & 6.965 & 148.96 & 21.400 & 21.521 & 0.1437 & 3903 & 74.5 \\
Darcy base @$211\times211$ & FP32 strict & 15.591 & 16.700 & 63.58 & 21.756 & 21.857 & 0.3422 & 3944 & 74.5 \\
Darcy base @$281\times281$ & FP32 strict & 34.101 & 35.820 & 29.20 & 21.892 & 22.008 & 0.7497 & 3956 & 74.6 \\
Darcy base @$421\times421$ (trained) & FP32 strict & 83.711 & 87.178 & 11.89 & 22.097 & 22.208 & 1.8586 & 4092 & 74.5 \\
Darcy base @$421\times421$ frontier & FP32 strict & 82.871 & 86.342 & 12.01 & 21.923 & 22.018 & 1.8260 & 4402 & 74.6 \\
Darcy base @$421\times421$ frontier & TF32 & 77.921 & 80.510 & 12.81 & 21.995 & 22.115 & 1.7169 & 4425 & 74.6 \\
\addlinespace[4pt]
Darcy large @$141\times141$ & FP32 strict & 27.082 & 28.508 & 36.70 & 21.590 & 21.714 & 0.5882 & 3778 & 74.5 \\
Darcy large @$421\times421$ frontier & FP32 strict & 197.729 & 201.567 & 5.03 & 20.574 & 20.685 & 4.0869 & 4532 & 74.5 \\
Darcy large @$421\times421$ frontier & TF32 & 183.001 & 186.708 & 5.44 & 20.869 & 20.957 & 3.8357 & 4486 & 74.5 \\
\bottomrule
\end{tabular}
\end{table}

Average module power varies less than latency across the admitted Darcy cases, so energy per inference follows the change in throughput. At Darcy $141\times141$, TF32 reduces median latency from $7.599$~ms to $6.654$~ms and energy from $0.1668$~J to $0.1437$~J. The reported system-RAM peak changes from $3947$ to $3903$~MB at this operating point.

\FloatBarrier
\subsection{Spatial-Resolution Frontier}
\label{app:fno_spatial_frontier}

The frontier sweep pushes each admitted base or large checkpoint beyond its trained resolution and records whether latency crosses 200, 500, or 1000~ms (Table~\ref{tab:appendix_fno_soft_frontier}). Neither the base nor the large checkpoint hits a hard out-of-memory failure inside the tested range. The base checkpoint crosses the 200~ms budget between $561\times561$ and $701\times701$ and never reaches 500~ms. The large checkpoint crosses 200~ms one rung earlier, between $421\times421$ and $561\times561$, crosses 500~ms between $701\times701$ and $841\times841$, and reaches the 1000~ms boundary at $981\times981$. Latency is not monotone in resolution across this sweep; $701\times701$ is slower than $841\times841$ for the base checkpoint with different factorizations of the padded transform length that may affect FFT algorithm choice: the block adds nine samples to the length of each spatial axis, so the transforms run at $710 = 2\cdot5\cdot71$ and $850 = 2\cdot5^2\cdot17$. The frontier is nonetheless latency-shaped rather than memory-shaped for the tested spectral path.

The frontier cells are measured under the same unified short-run protocol as the rest of this appendix, with \texttt{torch.cuda.max\_memory\_allocated} captured over the timed window, so their latency and memory columns share a single axis with Tables~\ref{tab:appendix_fno_fp32_full} and~\ref{tab:appendix_fno_fp32_ablation_compact}. All ten cells completed all three repetitions. The largest cell, Darcy large at $981\times981$, allocates 1673.64~MiB of CUDA working set and reaches 1000.663~ms. It is the only tested cell that crosses every latency budget considered here.

\begin{table}[!htbp]
\centering
\caption{TorchScript FNO resolution sweep and latency-budget crossings. Latency is the mean of three per-repetition medians, with peak CUDA allocation measured in the same window. All tested configurations complete without OOM.}
\label{tab:appendix_fno_soft_frontier}
\footnotesize
\setlength{\tabcolsep}{4pt}
\renewcommand{\arraystretch}{1.08}
\begin{tabular}{@{}llrrrrr@{}}
\toprule
Case & Input resolution & Median ms & Peak CUDA alloc.\ MiB & $>$200 ms & $>$500 ms & $>$1000 ms \\
\midrule
Darcy base trained @281 & $421\times421$ & 76.698 & 175.31 & No & No & No \\
Darcy base trained @281 & $561\times561$ & 87.046 & 284.42 & No & No & No \\
Darcy base trained @281 & $701\times701$ & 222.316 & 422.89 & Yes & No & No \\
Darcy base trained @281 & $841\times841$ & 216.579 & 587.87 & Yes & No & No \\
Darcy base trained @281 & $981\times981$ & 269.977 & 786.84 & Yes & No & No \\
\midrule
Darcy large trained @141 & $421\times421$ & 182.053 & 500.93 & No & No & No \\
Darcy large trained @141 & $561\times561$ & 324.344 & 706.69 & Yes & No & No \\
Darcy large trained @141 & $701\times701$ & 361.561 & 971.79 & Yes & No & No \\
Darcy large trained @141 & $841\times841$ & 652.347 & 1294.80 & Yes & Yes & No \\
Darcy large trained @141 & $981\times981$ & 1000.663 & 1673.64 & Yes & Yes & Yes \\
\bottomrule
\end{tabular}
\end{table}
\subsection{Kernel-Level Counter Evidence}
\label{app:fno_profiling}

The FNO Nsight Systems operation-class shares and the selected-kernel counters underlying Figures~\ref{fig:deployment_kernel_mix} and~\ref{fig:ncu_compute_memory} are reported in Supplementary Note~\ref{app:extended_profiling} (Tables~\ref{tab:appendix_fno_nsys_full} and \ref{tab:appendix_fno_ncu_extended}). Table~\ref{tab:appendix_fno_kernel_evidence} retains additional per-kernel Nsight Compute counters that are not otherwise reproduced there. The counters are profiler-instrumented and are used only to interpret runtime mechanism.

The complex-float copy uses block $(128,1,1)$ and grid $(9216,1,1)$.
For Darcy large at $421\times421$, duration, throughput and eligible warps
come from the scheduler capture. L2 hit rate and copy-kernel occupancy
come from a separate capture of the same configuration. Shared counters
agree within $0.4\%$.

\begin{table}[!htbp]
\centering
\caption{Per-kernel Nsight Compute counters for representative FNO cases.}
\label{tab:appendix_fno_kernel_evidence}
\scriptsize
\hyphenpenalty=10000 \exhyphenpenalty=10000
\setlength{\tabcolsep}{3.8pt}
\renewcommand{\arraystretch}{1.10}
\begin{threeparttable}
\begin{tabular}{@{}p{0.15\linewidth}p{0.19\linewidth}p{0.10\linewidth}rrrrrr>{\RaggedRight\arraybackslash}p{0.18\linewidth}@{}}
\toprule
Case & Kernel & Class & ms & SM & Mem & L2 hit & Occ & Elig. & Reading \\
\midrule
\makecell[l]{Darcy base\\@$281\times281$} &
\texttt{prime\_fft\_factor} &
FFT &
0.53 & 82.84 & 76.35 & 55.53 & 96.54 & --- &
FFT, high occupancy \\
 &
\texttt{vector\_fft} &
FFT &
0.42 & 37.28 & 95.94 & 61.62 & 29.63 & --- &
Mem-skewed, low-occupancy FFT \\
 &
\makecell[l]{\texttt{cutlass::}\\\texttt{Kernel2}} &
Dense &
0.64 & 30.26 & 66.10 & 85.00 & 16.62 & --- &
Dense, low occupancy \\
 &
\texttt{fused\_add\_gelu} &
Fused &
0.86 & 31.91 & 72.37 & 27.50 & 79.26 & --- &
Large fused postprocess \\
\midrule
\makecell[l]{Darcy large\\@$421\times421$\\frontier} &
\makecell[l]{\texttt{regular\_}\\\texttt{bluestein\_fft}} &
FFT &
4.72 & 34.72 & 88.37 & 87.73 & 32.61 & 0.84 &
FFT, high memory throughput \\
 &
\makecell[l]{\texttt{ampere\_sgemm\_}\\\texttt{128x64\_nn}} &
Dense &
1.72 & 75.13 & 63.96 & 62.36 & 32.87 & 1.76 &
Dense, mixed throughput \\
 &
\makecell[l]{\texttt{direct\_copy\_}\\\texttt{kernel\_cuda}} &
Move &
0.70 & 12.46 & 89.78 & 78.06 & 91.65 & 0.15 &
Movement visible \\
 &
\makecell[l]{\texttt{FillFunctor<}\\\texttt{c10::complex<float>}} &
Fused &
1.00 & 4.99 & 93.14 & 100.00 & 94.97 & 0.07 &
Low eligible-warps count \\
\bottomrule
\end{tabular}
\begin{tablenotes}[flushleft]\footnotesize
\item SM: compute throughput. Mem: memory throughput. L2 hit: cache hit rate. Occ: achieved occupancy. Elig.: eligible warps per scheduler. Percentages use each counter's own denominator.
\item The copy row is complex-float. Capture selection is described in the accompanying text.
\end{tablenotes}
\end{threeparttable}
\end{table}

The counter values corroborate the mechanism reading in Section~\ref{sec:law}: the top spectral kernels remain high in reported memory throughput at high occupancy, while the dense GEMM tile executes at high memory throughput but under-occupied ($16.6\%$), an observation that does not distinguish register, shared-memory, launch-size or scheduling limits without additional counters. Near the Darcy frontier, FFT time is amplified but dense, fused-elementwise, and copy-like kernels remain materially visible, so the FNO spectral path is heterogeneous rather than FFT-only.

\FloatBarrier
\section{DeepONet Supplementary Results}
\label{app:deeponet_supplementary}

This appendix reports the DeepONet branch--trunk evidence under the conventions of Supplementary Note~\ref{app:fno_supplementary}. Cross-family operation-class shares are collected in Supplementary Note~\ref{app:extended_profiling}; Section~\ref{app:deeponet_profiling} retains only DeepONet-specific counter evidence.

\FloatBarrier
\subsection{Held-Out Checkpoint Error}
\label{app:deeponet_validity}

Held-out errors follow the data partitions of Supplementary Note~\ref{app:data_contract}. Table~\ref{tab:appendix_deeponet_resolution_validity} reproduces the held-out values.

\begin{table}[!htbp]
\centering
\caption{DeepONet resolution-scaling checkpoints and mean held-out decoded-space relative $L_2$ error.}
\label{tab:appendix_deeponet_resolution_validity}
\small
\setlength{\tabcolsep}{4pt}
\renewcommand{\arraystretch}{1.08}
\begin{tabular*}{0.92\textwidth}{@{\extracolsep{\fill}}llrrr@{}}
\toprule
Task & Model group & Resolution & Params & Held-out relative $L_2$ \\
\midrule
Burgers & base\_r512  & 512  & 395,777 & 0.015368 \\
Burgers & base\_r1024 & 1024 & 395,777 & 0.015312 \\
Burgers & base\_r2048 & 2048 & 461,313 & 0.019307 \\
Burgers & base\_r4096 & 4096 & 592,385 & 0.030641 \\
Burgers & base\_r8192 & 8192 & 854,529 & 0.041534 \\
\midrule
Darcy & base\_r85  & $85\times85$   & 1,717,761 & 0.070687 \\
Darcy & base\_r141 & $141\times141$ & 2,639,361 & 0.073327 \\
Darcy & base\_r211 & $211\times211$ & 4,911,105 & 0.076071 \\
Darcy & base\_r281 & $281\times281$ & 8,284,161 & 0.077343 \\
Darcy & base\_r421 & $421\times421$ & 17,692,161 & 0.079622 \\
\bottomrule
\end{tabular*}
\end{table}
\subsection{FP32 Deployment Tables}
\label{app:deeponet_fp32_deployment}

Table~\ref{tab:appendix_deeponet_fp32_full} compares the two backends across model scales and resolution-specific checkpoints.

\begin{table}[!htbp]
\centering
\caption{DeepONet short-run FP32 latency and peak CUDA allocation on Jetson at batch size one.}
\label{tab:appendix_deeponet_fp32_full}
\scriptsize
\setlength{\tabcolsep}{3pt}
\renewcommand{\arraystretch}{1.04}
\begin{tabular}{@{}lllrrrrr@{}}
\toprule
Experiment & Type & Backend & Params & Resolution & Median ms & P95 ms & Peak CUDA alloc.\ MiB \\
\midrule
burgers\_deeponet\_small & scale & eager & 82,945 & 2048 & 2.104 & 2.154 & 11.50 \\
burgers\_deeponet\_small & scale & TorchScript & 82,945 & 2048 & 1.091 & 1.132 & 11.48 \\
\addlinespace[2pt]
burgers\_deeponet\_base & scale & eager & 461,313 & 2048 & 2.505 & 2.544 & 14.94 \\
burgers\_deeponet\_base & scale & TorchScript & 461,313 & 2048 & 1.669 & 1.711 & 14.93 \\
\addlinespace[2pt]
burgers\_deeponet\_large & scale & eager & 2,365,441 & 2048 & 5.310 & 5.479 & 26.21 \\
burgers\_deeponet\_large & scale & TorchScript & 2,365,441 & 2048 & 4.440 & 4.601 & 26.19 \\
\midrule
darcy\_deeponet\_small & scale & eager & 514,433 & $141\times141$ & 3.772 & 3.996 & 31.93 \\
darcy\_deeponet\_small & scale & TorchScript & 514,433 & $141\times141$ & 2.748 & 2.828 & 31.70 \\
\addlinespace[2pt]
darcy\_deeponet\_base & scale & eager & 2,639,361 & $141\times141$ & 9.417 & 9.793 & 60.03 \\
darcy\_deeponet\_base & scale & TorchScript & 2,639,361 & $141\times141$ & 8.362 & 8.649 & 59.80 \\
\addlinespace[2pt]
darcy\_deeponet\_large & scale & eager & 7,603,713 & $141\times141$ & 22.994 & 24.277 & 99.55 \\
darcy\_deeponet\_large & scale & TorchScript & 7,603,713 & $141\times141$ & 22.084 & 22.554 & 99.33 \\
\midrule
burgers\_deeponet\_base\_r512 & resolution & eager & 395,777 & 512 & 2.448 & 2.508 & 11.65 \\
burgers\_deeponet\_base\_r512 & resolution & TorchScript & 395,777 & 512 & 1.263 & 1.349 & 11.65 \\
\addlinespace[2pt]
burgers\_deeponet\_base\_r1024 & resolution & eager & 395,777 & 1024 & 2.387 & 2.439 & 12.67 \\
burgers\_deeponet\_base\_r1024 & resolution & TorchScript & 395,777 & 1024 & 1.254 & 1.339 & 12.66 \\
\addlinespace[2pt]
burgers\_deeponet\_base\_r2048 & resolution & eager & 461,313 & 2048 & 2.504 & 2.563 & 14.94 \\
burgers\_deeponet\_base\_r2048 & resolution & TorchScript & 461,313 & 2048 & 1.669 & 1.738 & 14.93 \\
\addlinespace[2pt]
burgers\_deeponet\_base\_r4096 & resolution & eager & 592,385 & 4096 & 3.211 & 3.390 & 19.50 \\
burgers\_deeponet\_base\_r4096 & resolution & TorchScript & 592,385 & 4096 & 2.460 & 2.531 & 19.47 \\
\addlinespace[2pt]
burgers\_deeponet\_base\_r8192 & resolution & eager & 854,529 & 8192 & 4.552 & 4.681 & 28.61 \\
burgers\_deeponet\_base\_r8192 & resolution & TorchScript & 854,529 & 8192 & 3.782 & 3.881 & 28.54 \\
\midrule
darcy\_deeponet\_base\_r85 & resolution & eager & 1,717,761 & $85\times85$ & 4.740 & 4.952 & 30.10 \\
darcy\_deeponet\_base\_r85 & resolution & TorchScript & 1,717,761 & $85\times85$ & 3.624 & 3.717 & 30.01 \\
\addlinespace[2pt]
darcy\_deeponet\_base\_r141 & resolution & eager & 2,639,361 & $141\times141$ & 9.338 & 9.746 & 60.03 \\
darcy\_deeponet\_base\_r141 & resolution & TorchScript & 2,639,361 & $141\times141$ & 8.121 & 8.696 & 59.80 \\
\addlinespace[2pt]
darcy\_deeponet\_base\_r211 & resolution & eager & 4,911,105 & $211\times211$ & 18.058 & 19.096 & 93.89 \\
darcy\_deeponet\_base\_r211 & resolution & TorchScript & 4,911,105 & $211\times211$ & 16.762 & 17.481 & 93.38 \\
\addlinespace[2pt]
darcy\_deeponet\_base\_r281 & resolution & eager & 8,284,161 & $281\times281$ & 30.599 & 32.253 & 124.17 \\
darcy\_deeponet\_base\_r281 & resolution & TorchScript & 8,284,161 & $281\times281$ & 28.995 & 29.713 & 107.26 \\
\addlinespace[2pt]
darcy\_deeponet\_base\_r421 & resolution & eager & 17,692,161 & $421\times421$ & 66.618 & 69.873 & 164.56 \\
darcy\_deeponet\_base\_r421 & resolution & TorchScript & 17,692,161 & $421\times421$ & 64.099 & 65.862 & 146.53 \\
\bottomrule
\end{tabular}
\end{table}

TorchScript lowers latency across the tested branch--trunk deployments. The reduction is largest on small workloads (roughly $47\text{--}48\%$ at Burgers @512 and @1024, $33\%$ at @2048) and narrows to a few percent on the largest Darcy resolutions. Peak CUDA allocation grows monotonically with parameter count and resolution, and its dependence on backend choice is negligible over most of the sweep: tracing changes peak allocation by under $1\%$ at fourteen of the sixteen configurations.

The two exceptions are the largest Darcy resolutions, where tracing reduces peak allocation appreciably (@$281\times281$: $124.17\rightarrow107.26$~MiB; @$421\times421$: $164.56\rightarrow146.53$~MiB). These reductions show that backend choice has a larger effect on peak allocation at the largest output fields.

\FloatBarrier
\subsection{Precision Support and Numerical Perturbation}
\label{app:deeponet_precision}

Every tested DeepONet precision configuration completes successfully across both backends (Table~\ref{tab:appendix_deeponet_precision_count}), including TF32, BF16 autocast, FP16 autocast and FP16 native execution. The FNO failure classes are documented in Section~\ref{app:fno_precision}. The archived numerical-diagnostic CSV covers 14 of the 16 checkpoints (112 reduced-precision/backend pairs). The execution census covers all 16 (128 pairs).

The two later resolution checkpoints, Burgers @8192 and Darcy @$421\times421$, were numerically checked separately on 17 September 2026 using their retained checkpoints and eight-input banks, batch size one, on the Jetson with PyTorch 2.5.0a0+872d972e41.nv24.08 and CUDA 12.6. All 16 additional pairs returned finite outputs of the expected shape. Mean per-sample relative-$L_2$ perturbation ranged from $7.30\times10^{-5}$ to $3.98\times10^{-3}$. These are post-hoc numerical checks, not replacements for the original timing runs. The verification script and current checkpoint/bank hashes accompany the source data.

\begin{table}[!htbp]
\centering
\caption{DeepONet precision execution counts across 16 checkpoints and both backends.}
\label{tab:appendix_deeponet_precision_count}
\small
\setlength{\tabcolsep}{5pt}
\renewcommand{\arraystretch}{1.08}
\begin{tabular*}{0.75\textwidth}{@{\extracolsep{\fill}}lrrr@{}}
\toprule
Precision mode & Tested backend-config pairs & Success & Failure \\
\midrule
TF32 & 32 & 32 & 0 \\
BF16 autocast & 32 & 32 & 0 \\
FP16 autocast & 32 & 32 & 0 \\
FP16 native & 32 & 32 & 0 \\
\midrule
Total & 128 & 128 & 0 \\
\bottomrule
\end{tabular*}
\end{table}

All listed DeepONet precision policies execute, but their numerical perturbations differ. Table~\ref{tab:appendix_deeponet_precision_numerics_representative} quantifies those differences against FP32 on the recorded request banks.

\begin{table}[!htbp]
\centering
\caption{DeepONet output perturbation on representative Burgers and Darcy request banks. Values are relative $L_2$ differences from FP32 predictions.}
\label{tab:appendix_deeponet_precision_numerics_representative}
\small
\setlength{\tabcolsep}{4pt}
\renewcommand{\arraystretch}{1.08}
\begin{tabular*}{0.92\textwidth}{@{\extracolsep{\fill}}llrrrr@{}}
\toprule
Case & Backend & TF32 & BF16 autocast & FP16 autocast & FP16 native \\
\midrule
Burgers base @2048 & TorchScript & 0.000245 & 0.004201 & 0.003290 & 0.002065 \\
\addlinespace[2pt]
Darcy base @$141\times141$ & TorchScript & 0.000101 & 0.001955 & 0.001320 & 0.001455 \\
\addlinespace[2pt]
Darcy base @$281\times281$ & TorchScript & 0.000137 & 0.002045 & 0.001338 & 0.001252 \\
\addlinespace[2pt]
Darcy large @$141\times141$ & TorchScript & 0.000122 & 0.001906 & 0.001353 & 0.001562 \\
\bottomrule
\end{tabular*}
\end{table}

TF32 is the tightest reduced-precision mode across every measured case, with FP32-relative deviations near $10^{-4}$. BF16 and FP16 modes cluster near $10^{-3}$. BF16 autocast is the largest at every measured case, but the ordering between the two FP16 modes is case dependent: FP16 native deviates less than FP16 autocast on Burgers @2048 and Darcy @$281\times281$, and more at both $141\times141$ operating points. The perturbation values therefore reflect the executed kernel mixture at each operating point rather than mantissa width alone.

\FloatBarrier
\subsection{Sustained Energy, Memory, and Thermal Measurements}
\label{app:deeponet_sustained_measurements}

Table~\ref{tab:appendix_deeponet_long_energy_full} records sustained DeepONet inference across workloads and precision policies. The paired timing and energy columns show whether a precision change reduces the cost of repeated updates.

\begin{table}[!htbp]
\centering
\caption{Sustained DeepONet latency, throughput, module power, energy per inference, peak system RAM and temperature on Jetson Orin Nano SUPER 8~GB.}
\label{tab:appendix_deeponet_long_energy_full}
\scriptsize
\setlength{\tabcolsep}{3.0pt}
\renewcommand{\arraystretch}{1.08}
\begin{tabular}{@{}l l r r r r r r r r@{}}
\toprule
Case & Precision & \makecell[r]{Median\\(ms)} & \makecell[r]{P95\\(ms)} & \makecell[r]{Thrpt\\(inf/s)} & \makecell[r]{Avg pwr\\(W)} & \makecell[r]{P95 pwr\\(W)} & \makecell[r]{Energy\\(J/inf)} & \makecell[r]{Peak RAM\\(MB)} & \makecell[r]{Temp\\($^\circ$C)} \\
\midrule
Burgers base @2048 & FP32 strict & 1.674 & 1.719 & 532.46 & 15.849 & 15.934 & 0.0298 & 3673 & 74.2 \\
Burgers base @2048 & TF32 & 1.251 & 1.293 & 696.52 & 12.605 & 12.678 & 0.0181 & 3702 & 69.3 \\
Burgers base @2048 & BF16 autocast & 1.769 & 1.839 & 511.83 & 10.467 & 10.551 & 0.0205 & 3796 & 64.7 \\
Burgers base @2048 & FP16 autocast & 1.847 & 1.916 & 492.98 & 10.298 & 10.370 & 0.0210 & 3822 & 62.6 \\
Burgers base @2048 & FP16 native & 1.234 & 1.280 & 687.75 & 10.419 & 10.499 & 0.0152 & 3839 & 62.5 \\
\midrule
Burgers base @4096 & FP32 strict & 2.449 & 2.822 & 360.70 & 18.615 & 18.684 & 0.0516 & 3716 & 74.4 \\
Burgers base @4096 & TF32 & 1.594 & 1.786 & 548.65 & 16.001 & 16.069 & 0.0292 & 3724 & 74.1 \\
Burgers base @4096 & BF16 autocast & 1.959 & 2.012 & 465.49 & 12.059 & 12.120 & 0.0259 & 3818 & 68.3 \\
Burgers base @4096 & FP16 autocast & 1.741 & 1.807 & 517.93 & 12.383 & 12.448 & 0.0239 & 3815 & 66.3 \\
Burgers base @4096 & FP16 native & 1.275 & 1.315 & 667.91 & 12.560 & 12.610 & 0.0188 & 3808 & 66.7 \\
\midrule
Burgers base @8192 & FP32 strict & 3.841 & 3.995 & 242.42 & 19.516 & 19.600 & 0.0805 & 3744 & 74.5 \\
Burgers base @8192 & TF32 & 2.243 & 2.573 & 391.41 & 17.914 & 18.011 & 0.0458 & 3742 & 74.3 \\
Burgers base @8192 & BF16 autocast & 2.375 & 2.445 & 387.24 & 14.640 & 14.725 & 0.0378 & 3841 & 72.4 \\
Burgers base @8192 & FP16 autocast & 2.499 & 2.564 & 369.11 & 14.383 & 14.468 & 0.0390 & 3859 & 71.1 \\
Burgers base @8192 & FP16 native & 1.710 & 1.753 & 513.58 & 15.597 & 15.675 & 0.0304 & 3859 & 73.5 \\
\midrule
Darcy base @$141\times141$ & FP32 strict & 8.450 & 9.411 & 113.14 & 21.457 & 21.588 & 0.1896 & 3710 & 74.5 \\
Darcy base @$141\times141$ & TF32 & 4.641 & 4.819 & 204.65 & 20.655 & 20.866 & 0.1009 & 3709 & 74.5 \\
Darcy base @$141\times141$ & BF16 autocast & 4.464 & 4.736 & 211.96 & 17.389 & 17.491 & 0.0820 & 3810 & 74.3 \\
Darcy base @$141\times141$ & FP16 autocast & 4.356 & 4.648 & 216.21 & 17.685 & 17.778 & 0.0818 & 3821 & 74.3 \\
Darcy base @$141\times141$ & FP16 native & 3.342 & 3.512 & 276.51 & 18.592 & 18.697 & 0.0672 & 3842 & 74.4 \\
\midrule
Darcy base @$281\times281$ & FP32 strict & 29.847 & 32.818 & 32.70 & 22.783 & 22.916 & 0.6968 & 3882 & 74.9 \\
Darcy base @$281\times281$ & TF32 & 15.774 & 16.742 & 61.94 & 23.164 & 23.264 & 0.3739 & 3750 & 74.6 \\
Darcy base @$281\times281$ & BF16 autocast & 24.829 & 26.100 & 39.73 & 20.814 & 20.899 & 0.5238 & 3887 & 74.5 \\
Darcy base @$281\times281$ & FP16 autocast & 24.225 & 25.483 & 40.72 & 21.131 & 21.194 & 0.5189 & 3922 & 74.5 \\
Darcy base @$281\times281$ & FP16 native & 10.242 & 10.556 & 93.98 & 21.380 & 21.475 & 0.2275 & 3855 & 74.5 \\
\midrule
Darcy base @$421\times421$ & FP32 strict & 66.017 & 69.902 & 14.93 & 22.934 & 23.009 & 1.5366 & 3799 & 74.9 \\
Darcy base @$421\times421$ & TF32 & 34.171 & 35.894 & 28.84 & 23.704 & 23.787 & 0.8218 & 3791 & 74.6 \\
Darcy base @$421\times421$ & BF16 autocast & 54.747 & 57.321 & 18.04 & 20.983 & 21.047 & 1.1629 & 3876 & 74.5 \\
Darcy base @$421\times421$ & FP16 autocast & 53.870 & 56.135 & 18.37 & 21.250 & 21.314 & 1.1570 & 3899 & 74.5 \\
Darcy base @$421\times421$ & FP16 native & 21.766 & 22.824 & 45.08 & 22.247 & 22.391 & 0.4935 & 3904 & 74.6 \\
\midrule
Darcy large @$141\times141$ & FP32 strict & 21.944 & 23.857 & 44.35 & 22.572 & 22.703 & 0.5090 & 3755 & 74.9 \\
Darcy large @$141\times141$ & TF32 & 9.738 & 10.251 & 98.97 & 22.665 & 22.806 & 0.2290 & 3725 & 74.6 \\
Darcy large @$141\times141$ & BF16 autocast & 8.608 & 8.900 & 112.08 & 20.067 & 20.177 & 0.1791 & 3865 & 74.5 \\
Darcy large @$141\times141$ & FP16 autocast & 8.422 & 8.781 & 113.94 & 20.451 & 20.714 & 0.1795 & 3931 & 74.4 \\
Darcy large @$141\times141$ & FP16 native & 6.111 & 6.404 & 151.72 & 21.350 & 21.536 & 0.1407 & 3881 & 74.5 \\
\bottomrule
\end{tabular}
\end{table}

On Burgers @2048, both autocast modes execute more slowly than FP32 strict. At @4096 and @8192, every admitted reduced-precision mode is faster. TF32 and FP16 native improve latency by $1.5$--$2.2\times$ at these larger resolutions, compared with $1.3$--$1.4\times$ at @2048.

The ordering also changes with Darcy resolution. At $141\times141$, both autocast modes are faster than TF32. At $281\times281$ and $421\times421$, TF32 is faster than either. FP32 strict is slowest and FP16 native fastest at every Darcy resolution. On Darcy @$281\times281$, native FP16 reduces energy per inference from $0.6968$~J to $0.2275$~J while cutting median latency by roughly $2.9\times$.

\FloatBarrier
\subsection{Kernel-Level Counter Evidence}
\label{app:deeponet_profiling}

The DeepONet Nsight Systems operation-class shares and the selected-kernel counters underlying Figures~\ref{fig:deployment_kernel_mix} and~\ref{fig:ncu_compute_memory} are reported in Supplementary Note~\ref{app:extended_profiling} (Tables~\ref{tab:appendix_deeponet_nsys_full} and \ref{tab:appendix_deeponet_ncu_extended}), where Dense/GEMM accounts for $80\text{--}88\%$ of profiled kernel time across the tested Burgers and Darcy cases. This section retains the native-FP16 aggregate of Table~\ref{tab:appendix_deeponet_ncu_class_aggregate_fp16} and the per-kernel counters of Table~\ref{tab:appendix_deeponet_representative_kernels}, which are not otherwise reproduced there. All counter values are profiler-instrumented and are used only for mechanism diagnosis.

\begin{table}[!htbp]
\centering
\caption{DeepONet native-FP16 kernel classes at Darcy base @$281\times281$. Shares sum the captured NCU invocation durations, and counters are duration-weighted means over that capture.}
\label{tab:appendix_deeponet_ncu_class_aggregate_fp16}
\scriptsize
\setlength{\tabcolsep}{3.8pt}
\renewcommand{\arraystretch}{1.05}
\begin{tabular*}{0.92\textwidth}{@{\extracolsep{\fill}}lrrrrrr@{}}
\toprule
Class & Calls & Total ms & Share \% & SM \% & Mem \% & L2 hit \% \\
\midrule
Dense/GEMM & 19 & 5.014 & 58.00 & 49.67 & 76.11 & 80.90 \\
Activation & 21 & 3.508 & 40.58 & 62.06 & 57.74 & 50.84 \\
Materialization & 3 & 0.080 & 0.93 & 46.32 & 36.24 & 74.71 \\
Cast/interpolation & 1 & 0.012 & 0.14 & 15.86 & 27.01 & 27.54 \\
Other & 2 & 0.031 & 0.36 & 40.85 & 19.31 & 50.18 \\
\bottomrule
\end{tabular*}
\end{table}

The native-FP16 NCU capture assigns $58.0\%$ of captured kernel time to Dense/GEMM and $40.6\%$ to activation/elementwise kernels. Its capture scope differs from the FP32 Nsight Systems census, so these shares do not establish a matched before/after precision effect.

\begin{table}[!htbp]
\centering
\caption{Selected DeepONet Nsight Compute kernel counters. Within each displayed kernel prefix, rows select the full-name/launch-geometry group with the largest mean duration. All counters are means over that same group.}
\label{tab:appendix_deeponet_representative_kernels}
\scriptsize
\setlength{\tabcolsep}{3.6pt}
\renewcommand{\arraystretch}{1.05}
\begin{tabular}{@{}llrrrr@{}}
\toprule
Case & Kernel class / representative kernel & NCU ms & SM \% & Mem \% & L2 hit \% \\
\midrule
Burgers @2048 FP32 & Dense: \texttt{ampere\_sgemm\_64x64\_tn} & 0.255 & 69.44 & 70.77 & 86.23 \\
Burgers @2048 FP32 & Activation: \texttt{vectorized\_GELU} & 0.049 & 36.55 & 70.27 & 49.96 \\
Burgers @2048 FP32 & Materialization: \texttt{CatArrayBatchedCopy} & 0.008 & 3.20 & 7.78 & 63.09 \\
\midrule
Darcy @$141\times141$ FP32 & Dense: \texttt{ampere\_sgemm\_128x64\_tn} & 2.509 & 75.47 & 65.93 & 96.82 \\
Darcy @$141\times141$ FP32 & Activation: \texttt{vectorized\_GELU} & 0.432 & 36.30 & 77.49 & 50.00 \\
Darcy @$141\times141$ FP32 & Materialization: \texttt{CatArrayBatchedCopy} & 0.021 & 42.42 & 37.44 & 89.24 \\
\midrule
Darcy @$281\times281$ FP32 & Dense: \texttt{ampere\_sgemm\_128x64\_tn} & 4.531 & 75.83 & 66.25 & 96.24 \\
Darcy @$281\times281$ FP32 & Activation: \texttt{vectorized\_GELU} & 0.711 & 36.75 & 77.61 & 50.00 \\
Darcy @$281\times281$ FP32 & Interpolation: \texttt{upsample\_bilinear2d} & 0.017 & 9.54 & 39.14 & 27.79 \\
Darcy @$281\times281$ FP32 & Materialization: \texttt{CatArrayBatchedCopy} & 0.045 & 56.19 & 67.36 & 89.86 \\
\midrule
Darcy @$281\times281$ FP16 & Dense: \texttt{ampere\_fp16\_s16816gemm} & 0.555 & 51.88 & 77.48 & 89.90 \\
Darcy @$281\times281$ FP16 & Activation: \texttt{vectorized\_GELU} & 0.456 & 63.06 & 60.46 & 50.00 \\
Darcy @$281\times281$ FP16 & Cast/interp.: \texttt{upsample\_bilinear2d<Half>} & 0.012 & 15.86 & 27.01 & 27.54 \\
\midrule
Darcy large @$141\times141$ FP32 & Dense: \texttt{ampere\_sgemm\_64x64\_tn} & 6.609 & 72.40 & 70.06 & 99.20 \\
Darcy large @$141\times141$ FP32 & Dense: \texttt{ampere\_sgemm\_128x64\_tn} & 3.911 & 75.38 & 64.65 & 96.49 \\
Darcy large @$141\times141$ FP32 & Activation: \texttt{vectorized\_GELU} & 0.655 & 36.50 & 76.69 & 50.00 \\
\bottomrule
\end{tabular}
\end{table}

The largest FP32 kernels are GEMM tiles operating at high SM and memory throughput, consistent with the operation shares in Section~\ref{sec:law}. Activation and interpolation kernels show lower L2 locality but smaller time shares. Native FP16 uses FP16 GEMM kernels, and activation is a substantial component of its captured kernel time (Table~\ref{tab:appendix_deeponet_ncu_class_aggregate_fp16}).

\FloatBarrier
\section{WNO Supplementary Results}
\label{app:wno_supplementary}

This appendix reports the WNO wavelet-path evidence under the conventions of Supplementary Note~\ref{app:fno_supplementary}. The wavelet decomposition and reconstruction path is evaluated under the eager backend; TorchScript tracing does not execute for this runtime path, because of a failure in the reflection-padding helper of the reference wavelet transform, which compares a NumPy array against a tensor (Supplementary Note~\ref{app:backend_admission}). Cross-family operation-class shares are collected in Supplementary Note~\ref{app:extended_profiling}; Section~\ref{app:wno_profiling} retains only WNO-specific counter evidence.

\FloatBarrier
\subsection{Held-Out Checkpoint Error}
\label{app:wno_validity}

Held-out errors follow the data partitions of Supplementary Note~\ref{app:data_contract}. Table~\ref{tab:appendix_wno_resolution_validity} reproduces the held-out values. The error evaluation identifies a Burgers~@512 checkpoint whose relative $L_2$ is roughly $3\times$ higher than the other Burgers resolutions. The tables retain this checkpoint and its higher error alongside the other operating points.

\begin{table}[!htbp]
\centering
\caption{WNO resolution-scaling checkpoints and mean held-out decoded-space relative $L_2$ error.}
\label{tab:appendix_wno_resolution_validity}
\small
\setlength{\tabcolsep}{4pt}
\renewcommand{\arraystretch}{1.08}
\begin{tabular*}{0.92\textwidth}{@{\extracolsep{\fill}}llrrr@{}}
\toprule
Task & Model group & Resolution & Params & Held-out relative $L_2$ \\
\midrule
Burgers & base\_r512  & 512  & 242,457 & 0.077451 \\
Burgers & base\_r1024 & 1024 & 242,457 & 0.024300 \\
Burgers & base\_r2048 & 2048 & 242,457 & 0.022046 \\
Burgers & base\_r4096 & 4096 & 242,457 & 0.023878 \\
Burgers & base\_r8192 & 8192 & 242,457 & 0.023762 \\
\midrule
Darcy & base\_r85  & $85\times85$   & 174,657 & 0.043028 \\
Darcy & base\_r141 & $141\times141$ & 232,001 & 0.052206 \\
Darcy & base\_r211 & $211\times211$ & 202,305 & 0.039759 \\
Darcy & base\_r281 & $281\times281$ & 232,001 & 0.029507 \\
Darcy & base\_r421 & $421\times421$ & 202,305 & 0.035030 \\
\bottomrule
\end{tabular*}
\end{table}
\subsection{FP32 Deployment Tables}
\label{app:wno_fp32_deployment}

Table~\ref{tab:appendix_wno_fp32_full} reports the WNO scale and resolution sweeps. Sustained measurements are reported separately in Table~\ref{tab:appendix_wno_long_energy_full}.

\begin{table}[!htbp]
\centering
\caption{WNO eager FP32 short-run latency and peak CUDA allocation on Jetson at batch size one. Values average $R=3$ repetitions (Section~\ref{subsec:runtime_configurations}).}
\label{tab:appendix_wno_fp32_full}
\scriptsize
\setlength{\tabcolsep}{3pt}
\renewcommand{\arraystretch}{1.04}
\begin{tabular}{@{}llrrrrr@{}}
\toprule
Experiment & Type & Params & Resolution & Median ms & P95 ms & Peak CUDA alloc.\ MiB \\
\midrule
burgers\_wno\_small & scale & 74,859  & 2048 & 47.058 & 47.534 & 10.61 \\
burgers\_wno\_base  & scale & 242,457 & 2048 & 48.071 & 48.271 & 11.39 \\
burgers\_wno\_large & scale & 820,695 & 2048 & 52.340 & 52.667 & 15.10 \\
darcy\_wno\_small & scale & 91,037  & $141\times141$ & 65.093 & 65.573 & 28.66 \\
darcy\_wno\_base  & scale & 232,001 & $141\times141$ & 69.746 & 70.151 & 29.43 \\
darcy\_wno\_large & scale & 813,197 & $141\times141$ & 75.724 & 76.245 & 32.77 \\
\midrule
burgers\_wno\_base\_r512  & resolution & 242,457 & 512  & 37.691 & 38.137 & 10.14 \\
burgers\_wno\_base\_r1024 & resolution & 242,457 & 1024 & 41.856 & 42.153 & 10.23 \\
burgers\_wno\_base\_r2048 & resolution & 242,457 & 2048 & 48.071 & 48.271 & 11.39 \\
burgers\_wno\_base\_r4096 & resolution & 242,457 & 4096 & 54.452 & 54.782 & 13.71 \\
burgers\_wno\_base\_r8192 & resolution & 242,457 & 8192 & 59.971 & 60.323 & 18.49 \\
darcy\_wno\_base\_r85  & resolution & 174,657 & $85\times85$   & 68.038  & 68.384  & 16.22 \\
darcy\_wno\_base\_r141 & resolution & 232,001 & $141\times141$ & 69.746  & 70.151  & 29.43 \\
darcy\_wno\_base\_r211 & resolution & 202,305 & $211\times211$ & 82.991  & 84.070  & 55.12 \\
darcy\_wno\_base\_r281 & resolution & 232,001 & $281\times281$ & 88.588  & 89.999  & 90.06 \\
darcy\_wno\_base\_r421 & resolution & 202,305 & $421\times421$ & 126.088 & 127.686 & 190.80 \\
\bottomrule
\end{tabular}
\end{table}

FP32 latency grows steadily with resolution across both benchmarks: Burgers scales from $37.7$~ms at $r=512$ to $60.0$~ms at $r=8192$, and Darcy scales from $68.0$~ms at $85\times85$ to $126.1$~ms at $421\times421$. Peak CUDA allocation on Darcy expands from $16$~MiB to $191$~MiB across the same resolution ladder, reflecting the intermediate multiresolution representations traversed by the wavelet path. Model-scale variation is comparatively minor: on Burgers @2048, latency moves only from $47.1$~ms (small) to $52.3$~ms (large), so the deployment cost is dominated by the wavelet path rather than by parameter count.

\FloatBarrier
\subsection{Precision Behavior}
\label{app:wno_precision}

TF32 and BF16 autocast execute and satisfy the numerical admission criterion across every admitted WNO checkpoint under the eager runtime path.

Native FP16 fails to execute. The six inspected representative traces stop at \texttt{fc0}, before the wavelet transform: an FP32 coordinate grid is concatenated with the input, promoting it to FP32, while the first linear layer has FP16 weights. The exception is \texttt{mat1 and mat2 must have the same dtype}. The dynamically created transform modules lie beyond this first failure.

FP16 autocast reaches a different boundary: the runtime path executes without error at every admitted checkpoint, but its predictive output is non-finite (\texttt{NaN}) on the Burgers~@512 checkpoint and on every tested Darcy resolution (@85, @141, @211, @281, @421, both \texttt{base} and \texttt{large}). These outputs fail the finiteness component of $A(\mathcal{R}) = A_{\mathrm{exec}}(\mathcal{R}) \wedge A_{\mathrm{fin}}(\mathcal{R})$ (Section~\ref{sec:runtime-path-deployment}). FP16 autocast remains admitted only on the four regular Burgers resolutions, @1024 through @8192. Section~\ref{app:wno_sustained_measurements} reports sustained telemetry exclusively for admitted precision modes. Table~\ref{tab:appendix_wno_long_energy_full} marks the non-admitted FP16-autocast cases.

\FloatBarrier
\subsection{Sustained Energy, Memory, and Thermal Measurements}
\label{app:wno_sustained_measurements}

Table~\ref{tab:appendix_wno_long_energy_full} records sustained WNO inference and retains rejected numerical outcomes. Read the marked rows with the precision discussion above before comparing admitted latency and energy values.

\begin{table}[!htbp]
\centering
\caption{Sustained WNO latency, throughput, module power, energy per inference, peak system RAM and temperature on Jetson. Marked rows identify numerical rejection.}
\label{tab:appendix_wno_long_energy_full}
\scriptsize
\setlength{\tabcolsep}{3.0pt}
\renewcommand{\arraystretch}{1.08}
\begin{threeparttable}
\begin{tabular}{@{}l l r r r r r r r@{}}
\toprule
Case & Precision & \makecell[r]{Median\\(ms)} & \makecell[r]{P95\\(ms)} & \makecell[r]{Thrpt\\(inf/s)} & \makecell[r]{Avg pwr\\(W)} & \makecell[r]{Energy\\(J/inf)} & \makecell[r]{Peak RAM\\(MB)} & \makecell[r]{Temp\\($^\circ$C)} \\
\midrule
Burgers base @512 & FP32 strict & 39.173 & 39.606 & 25.50 & 8.783 & 0.3444 & 3789 & 64.1 \\
Burgers base @512 & TF32 & 39.365 & 39.849 & 25.37 & 8.683 & 0.3424 & 3778 & 59.1 \\
Burgers base @512 & BF16 autocast & 43.144 & 43.500 & 23.17 & 8.671 & 0.3744 & 3844 & 58.6 \\
Burgers base @512 & FP16 autocast$^\dagger$ & --- & --- & --- & --- & --- & --- & --- \\
\midrule
Burgers base @1024 & FP32 strict & 44.281 & 44.635 & 22.57 & 8.729 & 0.3868 & 3733 & 58.5 \\
Burgers base @1024 & TF32 & 43.701 & 43.984 & 22.88 & 8.734 & 0.3819 & 3727 & 58.4 \\
Burgers base @1024 & BF16 autocast & 48.848 & 49.217 & 20.46 & 8.709 & 0.4257 & 3825 & 58.3 \\
Burgers base @1024 & FP16 autocast & 48.002 & 48.470 & 20.83 & 8.714 & 0.4186 & 3829 & 58.2 \\
\midrule
Burgers base @2048 & FP32 strict & 48.654 & 49.431 & 20.53 & 8.836 & 0.4306 & 3733 & 58.5 \\
Burgers base @2048 & TF32 & 49.202 & 49.701 & 20.31 & 8.816 & 0.4342 & 3730 & 58.4 \\
Burgers base @2048 & BF16 autocast & 54.002 & 54.543 & 18.51 & 8.776 & 0.4743 & 3823 & 58.3 \\
Burgers base @2048 & FP16 autocast & 53.809 & 54.277 & 18.57 & 8.779 & 0.4728 & 3827 & 58.3 \\
\midrule
Burgers base @4096 & FP32 strict & 54.971 & 55.591 & 18.18 & 9.041 & 0.4976 & 3733 & 58.8 \\
Burgers base @4096 & TF32 & 54.877 & 55.291 & 18.22 & 9.008 & 0.4948 & 3726 & 58.8 \\
Burgers base @4096 & BF16 autocast & 60.947 & 61.415 & 16.40 & 8.915 & 0.5439 & 3826 & 58.6 \\
Burgers base @4096 & FP16 autocast & 59.052 & 59.628 & 16.94 & 8.918 & 0.5271 & 3828 & 58.5 \\
\midrule
Burgers base @8192 & FP32 strict & 60.588 & 61.192 & 16.49 & 9.474 & 0.5745 & 3745 & 59.5 \\
Burgers base @8192 & TF32 & 60.678 & 61.053 & 16.48 & 9.419 & 0.5718 & 3737 & 59.6 \\
Burgers base @8192 & BF16 autocast & 64.715 & 65.163 & 15.45 & 9.226 & 0.5975 & 3840 & 59.3 \\
Burgers base @8192 & FP16 autocast & 66.375 & 66.918 & 15.06 & 9.203 & 0.6113 & 3899 & 59.1 \\
\midrule
Darcy base @$85\times85$ & FP32 strict & 68.768 & 69.495 & 14.53 & 8.971 & 0.6177 & 3846 & 58.8 \\
Darcy base @$85\times85$ & TF32 & 68.134 & 68.862 & 14.66 & 8.966 & 0.6118 & 3836 & 58.6 \\
Darcy base @$85\times85$ & BF16 autocast & 66.279 & 66.875 & 15.07 & 8.844 & 0.5867 & 3949 & 58.4 \\
Darcy base @$85\times85$ & FP16 autocast$^\dagger$ & --- & --- & --- & --- & --- & --- & --- \\
\midrule
Darcy base @$141\times141$ & FP32 strict & 70.199 & 71.246 & 14.22 & 9.490 & 0.6675 & 3877 & 59.4 \\
Darcy base @$141\times141$ & TF32 & 70.214 & 70.858 & 14.23 & 9.480 & 0.6664 & 3880 & 59.6 \\
Darcy base @$141\times141$ & BF16 autocast & 64.488 & 64.937 & 15.50 & 9.215 & 0.5945 & 3972 & 59.1 \\
Darcy base @$141\times141$ & FP16 autocast$^\dagger$ & --- & --- & --- & --- & --- & --- & --- \\
\midrule
Darcy base @$211\times211$ & FP32 strict & 81.541 & 82.973 & 12.23 & 10.268 & 0.8396 & 3936 & 60.9 \\
Darcy base @$211\times211$ & TF32 & 81.392 & 82.695 & 12.26 & 10.275 & 0.8384 & 3942 & 61.2 \\
Darcy base @$211\times211$ & BF16 autocast & 77.687 & 79.013 & 12.85 & 9.717 & 0.7565 & 4012 & 60.4 \\
Darcy base @$211\times211$ & FP16 autocast$^\dagger$ & --- & --- & --- & --- & --- & --- & --- \\
\midrule
Darcy base @$281\times281$ & FP32 strict & 89.211 & 90.655 & 11.18 & 11.296 & 1.0105 & 3986 & 62.8 \\
Darcy base @$281\times281$ & TF32 & 89.842 & 91.980 & 11.09 & 11.323 & 1.0207 & 3986 & 63.4 \\
Darcy base @$281\times281$ & BF16 autocast & 81.411 & 82.819 & 12.25 & 10.439 & 0.8521 & 4067 & 62.1 \\
Darcy base @$281\times281$ & FP16 autocast$^\dagger$ & --- & --- & --- & --- & --- & --- & --- \\
\midrule
Darcy base @$421\times421$ & FP32 strict & 127.281 & 130.183 & 7.83 & 12.735 & 1.6274 & 4540 & 65.9 \\
Darcy base @$421\times421$ & TF32 & 127.023 & 129.876 & 7.84 & 12.783 & 1.6299 & 4220 & 66.6 \\
Darcy base @$421\times421$ & BF16 autocast & 114.642 & 116.139 & 8.70 & 11.505 & 1.3219 & 4331 & 64.7 \\
Darcy base @$421\times421$ & FP16 autocast$^\dagger$ & --- & --- & --- & --- & --- & --- & --- \\
\midrule
Darcy large @$141\times141$ & FP32 strict & 76.124 & 76.479 & 13.13 & 10.065 & 0.7664 & 3982 & 61.7 \\
Darcy large @$141\times141$ & TF32 & 75.942 & 76.459 & 13.16 & 10.046 & 0.7634 & 3975 & 60.8 \\
Darcy large @$141\times141$ & BF16 autocast & 67.451 & 67.876 & 14.82 & 9.628 & 0.6497 & 4096 & 60.1 \\
Darcy large @$141\times141$ & FP16 autocast$^\dagger$ & --- & --- & --- & --- & --- & --- & --- \\
\bottomrule
\end{tabular}
\begin{tablenotes}[flushleft]\footnotesize
\item Rows marked~$^\dagger$ execute without a runtime error but fail the numerical component of the admission gate (non-finite output) and are not admitted runtime paths; telemetry is omitted for these rows, since reporting it would characterize a rejected path.
\end{tablenotes}
\end{threeparttable}

\end{table}

Average WNO module power sits between $8.7$ and $12.8$~W across every admitted case, well below the $\sim$20~W envelope observed for FNO and DeepONet on the same platform. Across the FP32 Darcy ladder from $85\times85$ to $421\times421$, energy per inference rises from $0.62$~J to $1.63$~J as throughput falls and average module power increases from $8.971$ to $12.735$~W. Both changes contribute to the energy increase.

TF32 sustained latency stays within $\pm1.5\%$ of FP32 across the two benchmarks, providing no consistent speed-up. The recorded system-RAM peaks vary across modes; at Darcy $421\times421$ they differ by $7\%$ (4540 versus 4220~MB). These RAM values include co-resident system memory. Output perturbation is reported separately in Table~\ref{tab:precision_perturbation}.

BF16 autocast is the only half-precision mode admitted on Darcy, where it reduces energy relative to FP32 by $5\text{--}19\%$ across the resolution ladder (for example, Darcy @$281\times281$ falls from $1.0105$~J to $0.8521$~J, a $16\%$ reduction), while on Burgers @1024--@8192 it instead raises both latency and energy relative to FP32. For the admitted Burgers @1024--@8192 cases, FP16 autocast also increases
latency and energy relative to FP32. Numerical rejections follow
Section~\ref{app:wno_precision}.

\FloatBarrier
\subsection{Kernel-Level Counter Evidence}
\label{app:wno_profiling}

Tables~\ref{tab:appendix_wno_nsys_full} and~\ref{tab:appendix_wno_ncu_extended}
report the WNO profiles used in Fig.~\ref{fig:deployment_kernel_mix}.
Conv/Wavelet contributes $50\text{--}70\%$ of profiled CUDA time on Burgers
and $74\text{--}86\%$ on Darcy. Dominant convolution kernels report
$12\text{--}15\%$ memory throughput, with secondary Burgers depthwise kernels
at $26\text{--}28\%$. These profiles identify transform kernels as targets
for implementation-level analysis.

\FloatBarrier
\section{\texorpdfstring{Sp$^2$GNO}{Sp2GNO} Supplementary Results}
\label{app:sp2gno_supplementary}

This appendix reports the Sp$^2$GNO graph-path evidence under the conventions of Supplementary Note~\ref{app:fno_supplementary}. The graph-Fourier and graph-spatial layers are evaluated under the eager backend. TorchScript tracing does execute for this runtime path and is faster (Supplementary Note~\ref{app:backend_admission}), and binds the graph cache and eigenbasis of one checkpoint at one resolution. Since each rung already has a distinct checkpoint, a separately traced artefact per rung is a valid comparison. The ladder reports the eager baseline, with the faster traced path documented in the backend probe. Cross-family operation-class shares are collected in Supplementary Note~\ref{app:extended_profiling}; Section~\ref{app:sp2gno_profiling} retains only Sp$^2$GNO-specific counter evidence.

\FloatBarrier
\subsection{Held-Out Checkpoint Error}
\label{app:sp2gno_validity}

Held-out errors follow the data partitions of Supplementary Note~\ref{app:data_contract}. Table~\ref{tab:appendix_sp2gno_resolution_validity} reproduces the held-out values. Each admitted checkpoint is bound to its own graph cache and eigenbasis, and the values below are those recorded with the checkpoint under the data contract of Supplementary Note~\ref{app:data_contract}. These recorded held-out values and the deployment request-bank errors are separate evaluations. Table~\ref{tab:sp2gno_deployed_error} reports the latter by precision mode.

\begin{table}[!htbp]
\centering
\caption{Sp$^2$GNO resolution-scaling checkpoints and mean held-out decoded-space relative $L_2$ error.}
\label{tab:appendix_sp2gno_resolution_validity}
\small
\setlength{\tabcolsep}{4pt}
\renewcommand{\arraystretch}{1.08}
\begin{tabular*}{0.92\textwidth}{@{\extracolsep{\fill}}llrrr@{}}
\toprule
Task & Model group & Resolution & Params & Held-out relative $L_2$ \\
\midrule
Burgers & base\_r512  & 512  & 234,347 & 0.005405 \\
Burgers & base\_r1024 & 1024 & 234,347 & 0.005080 \\
Burgers & base\_r2048 & 2048 & 234,347 & 0.005267 \\
Burgers & base\_r4096 & 4096 & 234,347 & 0.005384 \\
Burgers & base\_r8192 & 8192 & 234,347 & 0.004041 \\
\midrule
Darcy & small\_r141 & $141\times141$ & 70,658  & 0.012642 \\
Darcy & base\_r85   & $85\times85$   & 234,371 & 0.009728 \\
Darcy & base\_r141  & $141\times141$ & 234,371 & 0.009682 \\
Darcy & base\_r211  & $211\times211$ & 234,371 & 0.008401 \\
Darcy & base\_r281  & $281\times281$ & 234,371 & 0.010911 \\
Darcy & base\_r421  & $421\times421$ & 234,371 & 0.011505 \\
Darcy & large\_r141 & $141\times141$ & 814,370 & 0.007576 \\
\bottomrule
\end{tabular*}
\end{table}
\subsection{FP32 Deployment Tables}
\label{app:sp2gno_fp32}

Table~\ref{tab:appendix_sp2gno_fp32_full} reports the structured-grid sweeps. Table~\ref{tab:appendix_sp2gno_virso_fp32} reports the heat-exchanger configurations, and Table~\ref{tab:appendix_sp2gno_long_energy_full} gives sustained telemetry.

\begin{table}[!htbp]
\centering
\caption{Sp$^2$GNO eager FP32 short-run latency and peak CUDA allocation on Jetson at batch size one. Values average $R=3$ repetitions (Section~\ref{subsec:runtime_configurations}).}
\label{tab:appendix_sp2gno_fp32_full}
\scriptsize
\setlength{\tabcolsep}{3pt}
\renewcommand{\arraystretch}{1.04}
\begin{tabular}{@{}llrrrrr@{}}
\toprule
Experiment & Type & Params & Resolution & Median ms & P95 ms & Peak CUDA alloc.\ MiB \\
\midrule
burgers\_sp2gno\_small & scale & 70,645  & 2048 & 12.092 & 12.297 & 17.57 \\
burgers\_sp2gno\_base  & scale & 234,347 & 2048 & 12.239 & 12.544 & 19.29 \\
burgers\_sp2gno\_large & scale & 814,325 & 2048 & 12.314 & 12.511 & 24.52 \\
darcy\_sp2gno\_small & scale & 70,658  & $141\times141$ & 84.548  & 86.247  & 208.41 \\
darcy\_sp2gno\_base  & scale & 234,371 & $141\times141$ & 81.932  & 84.765  & 229.20 \\
darcy\_sp2gno\_large & scale & 814,370 & $141\times141$ & 128.758 & 130.580 & 293.78 \\
\midrule
burgers\_sp2gno\_base\_r512  & resolution & 234,347 & 512  & 12.091 & 12.339 & 12.15 \\
burgers\_sp2gno\_base\_r1024 & resolution & 234,347 & 1024 & 12.163 & 12.270 & 14.23 \\
burgers\_sp2gno\_base\_r2048 & resolution & 234,347 & 2048 & 12.239 & 12.544 & 19.29 \\
burgers\_sp2gno\_base\_r4096 & resolution & 234,347 & 4096 & 12.483 & 12.675 & 29.39 \\
burgers\_sp2gno\_base\_r8192 & resolution & 234,347 & 8192 & 17.137 & 17.222 & 50.59 \\
darcy\_sp2gno\_base\_r85  & resolution & 234,371 & $85\times85$   & 31.180  & 31.398  & 90.35 \\
darcy\_sp2gno\_base\_r141 & resolution & 234,371 & $141\times141$ & 81.932  & 84.765  & 229.20 \\
darcy\_sp2gno\_base\_r211 & resolution & 234,371 & $211\times211$ & 184.274 & 187.208 & 499.55 \\
darcy\_sp2gno\_base\_r281 & resolution & 234,371 & $281\times281$ & 332.182 & 333.770 & 877.84 \\
darcy\_sp2gno\_base\_r421 & resolution & 234,371 & $421\times421$ & 748.151 & 751.033 & 1954.36 \\
\bottomrule
\end{tabular}
\end{table}

The graph path scales differently on the two benchmarks. On Burgers, latency stays between $12.1$ and $12.5$~ms from $r=512$ to $r=4096$ and only rises to $17.1$~ms at $r=8192$; peak CUDA allocation grows from $12$~MiB to $51$~MiB across the same span, showing a small latency change over the lower-resolution portion of this 1D ladder. On Darcy, the same base configuration scales from $31.2$~ms at $85\times85$ to $748.2$~ms at $421\times421$, and peak CUDA allocation expands from $90$~MiB to $1954$~MiB. The Darcy ladder therefore shows increasing tensor allocation with graph size. The separate system RAM peak is $5{,}308$~MB at $421^2$; neither peak establishes an allocation-failure threshold. Latency first exceeds the illustrative $100$~ms budget at $211^2$.

\FloatBarrier
\subsection{Heat-exchanger configuration comparison}
\begin{figure}[!htbp]
\centering
\includegraphics[width=\linewidth]{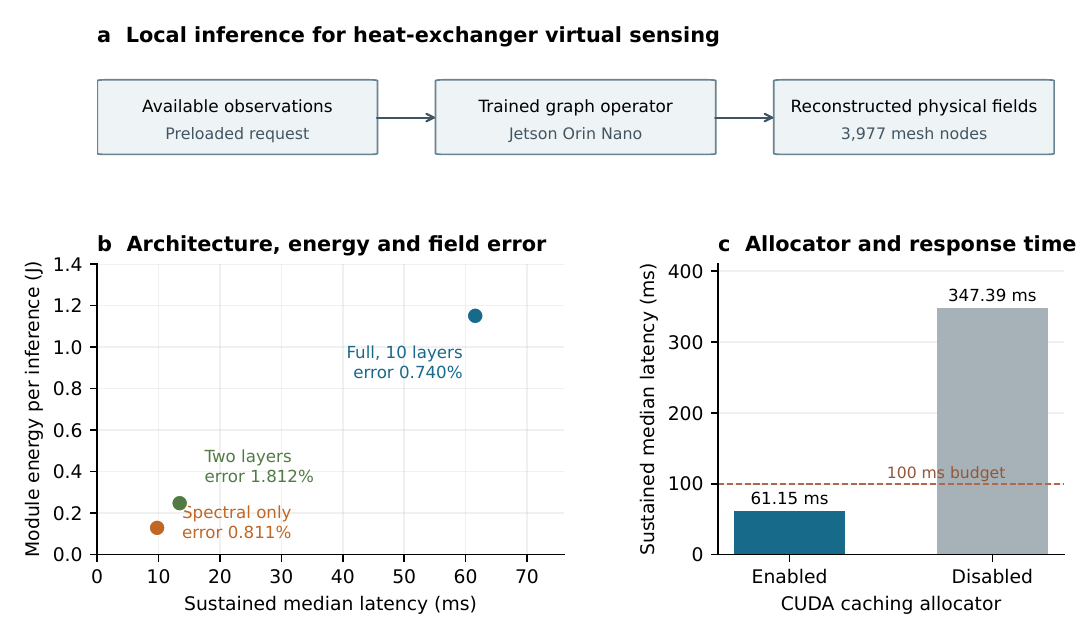}
\caption{\textbf{Heat-exchanger inference task and measured operating points.} \textbf{a}, Inference boundary with preloaded requests. \textbf{b}, Three existing VIRSO configurations under the present protocol. Labels give held-out field error. \textbf{c}, Means of per-run sustained median latencies for the fixed full model with and without allocator caching. The $100$\,ms line is illustrative.}
\label{fig:heat_configuration_overview}
\end{figure}

The heat-exchanger configurations originate from VIRSO~\cite{howes2026virso}. Table~\ref{tab:appendix_sp2gno_virso_fp32} compares their reconstruction error and sustained cost under the present protocol. Figure~\ref{fig:heat_configuration_overview} connects these operating points to the local inference task and the separate fixed-model allocator comparison.

\begin{table}[!htbp]
\centering
\caption{Sustained latency, peak CUDA allocation and held-out error for the Sp$^2$GNO heat-exchanger configurations.}
\label{tab:appendix_sp2gno_virso_fp32}
\scriptsize
\setlength{\tabcolsep}{3pt}
\renewcommand{\arraystretch}{1.04}
\begin{threeparttable}
\begin{tabular}{@{}llrrrrr@{}}
\toprule
Experiment & Configuration & Params & Median ms & P95 ms & Peak CUDA alloc.\ MiB & Held-out rel.\ $L_2$ \\
\midrule
heat\_exch\_full & 10-layer, spectral+spatial & 1,661,828 & 61.571 & 62.224 & 108.92 & 0.007398 \\
heat\_exch\_spectral & 10-layer, spectral-only & 1,584,782 & 9.756 & 9.945 & 28.68 & 0.008114 \\
heat\_exch\_layer2 & 2-layer, spectral+spatial & 256,460 & 13.431 & 14.174 & 103.52 & 0.018124 \\
\bottomrule
\end{tabular}
\begin{tablenotes}[flushleft]\footnotesize
\item Jetson Orin Nano SUPER 8~GB, eager backend, 120-second sustained window on the fixed 3,977-node CFD mesh of the companion study. This is a configuration sweep rather than a resolution sweep. Held-out relative $L_2$ is the mean over the four output fields of the $310$-sample split, recorded on the same checkpoints in a separate evaluation pass.
\end{tablenotes}
\end{threeparttable}

\end{table}

The spectral-only configuration retains lower error than the two-layer configuration while using less energy in these measurements. These are different learned models. The allocator comparison instead holds the full checkpoint fixed, as detailed in Supplementary Note~\ref{app:allocator_campaign}.

\FloatBarrier

The allocator bars summarize the interleaved runs. The main-text application figure shows the individual repetitions, including drift in the disabled-cache arm. The diagram describes a computational component, with sensor acquisition and a closed monitoring loop outside the measured boundary.

\FloatBarrier
\subsection{Precision Behavior}
\label{app:sp2gno_precision}

TF32, BF16 autocast, FP16 autocast, and FP16 native execute across the admitted Sp$^2$GNO checkpoints on the structured Burgers and Darcy workloads under the eager runtime path; native FP16 fails at a datatype mismatch on the irregular-mesh Heat Exchanger request path, as marked in Table~\ref{tab:appendix_sp2gno_long_energy_full}. Sustained latency and energy under each admitted mode are reported in Section~\ref{app:sp2gno_sustained}, where precision behavior is interpreted alongside module-level telemetry, and the heat-exchanger request path is tabulated in Table~\ref{tab:appendix_sp2gno_virso_fp32}.

\FloatBarrier
\subsection{Sustained Energy, Memory, and Thermal Measurements}
\label{app:sp2gno_sustained}

The sustained sweep in Table~\ref{tab:appendix_sp2gno_long_energy_full} spans every admitted Sp$^2$GNO checkpoint and precision mode. The precision response differs by workload. On Burgers, median latency clusters near $12$~ms across FP32 strict and TF32 for every resolution below $r=8192$, and reduced-precision autocast modes raise latency by $29\text{--}36\%$. Autocast therefore provides no latency benefit in this regime. Native FP16 gives the largest latency reduction at $r=8192$ ($17.1\rightarrow14.4$~ms, about $16\%$). At smaller resolutions, the measured changes are a few percent in either direction, including a decrease from $12.408$ to $12.080$~ms at $r=512$.

On Darcy, native FP16 improves performance. Latency and energy scale sharply with graph size (Darcy $421\times421$ under FP32 strict reaches $752.3$~ms and $14.65$~J per inference), and FP16 native reduces latency and energy: on Darcy $141\times141$ it reduces energy from $1.6244$~J to $1.2579$~J and median latency from $82.3$~ms to $72.6$~ms, and on Darcy $421\times421$ it reduces energy from $14.6491$~J to $11.4196$~J. TF32 does not help on Darcy either: it costs $7$--$11\%$ relative to FP32 strict at every resolution from $141\times141$ upward, while remaining neutral on Burgers and at $85\times85$. Above $85\times85$, FP16 native is therefore the only mode that accelerates the graph path at all; TF32, BF16 autocast, and FP16 autocast cost $7$--$37\%$ between them. Dense kernels carry $18$--$25\%$ of profiled Sp$^2$GNO time on Darcy (Supplementary Note~\ref{app:extended_profiling}).

Table~\ref{tab:sp2gno_deployed_error} reports error against ground truth on the deployment request bank. Relative to FP32, BF16 autocast increases this error by $32\%$ on Burgers $r=2048$ and $54\%$ on Darcy $141\times141$. The other policies change it by at most $4.2\%$.

\begin{table}[!htbp]
\centering
\caption{Sp$^2$GNO relative-$L_2$ error against ground truth on the deployment request bank under each admitted precision mode.}
\label{tab:sp2gno_deployed_error}
\small
\setlength{\tabcolsep}{6pt}
\begin{threeparttable}
\begin{tabular*}{0.92\linewidth}{@{\extracolsep{\fill}}lrrrrr@{}}
\toprule
Case & FP32 strict & TF32 & BF16 autocast & FP16 autocast & FP16 native \\
\midrule
Burgers base @2048 & 0.004696 & 0.004694 & 0.006205 & 0.004687 & 0.004695 \\
Darcy base $141\times141$ & 0.010821 & 0.010854 & 0.016688 & 0.011209 & 0.011273 \\
\bottomrule
\end{tabular*}
\begin{tablenotes}[flushleft]\footnotesize
\item Measured on the deployment request bank in the sustained sweep of Table~\ref{tab:appendix_sp2gno_long_energy_full}. These are request-bank values and are not interchangeable with the held-out errors of Table~\ref{tab:appendix_sp2gno_resolution_validity}, which are recorded on the held-out subset of Supplementary Note~\ref{app:data_contract}.
\end{tablenotes}
\end{threeparttable}

\end{table}

{\scriptsize
\setlength{\tabcolsep}{4pt}
\renewcommand{\arraystretch}{1.08}
\FloatBarrier
\begin{longtable}{@{}l l r r r r r r r@{}}
\caption{Sustained Sp$^2$GNO latency, throughput, module power, energy, peak system RAM and temperature on Jetson Orin Nano SUPER 8~GB. Heat-exchanger rows vary architecture on a fixed mesh. $^\ddagger$ marks native-FP16 dtype failure.}
\label{tab:appendix_sp2gno_long_energy_full}\\
\toprule
Case & Precision & \makecell[r]{Median\\(ms)} & \makecell[r]{P95\\(ms)} & \makecell[r]{Thrpt\\(inf/s)} & \makecell[r]{Avg pwr\\(W)} & \makecell[r]{Energy\\(J/inf)} & \makecell[r]{Peak system RAM\\(MB)} & \makecell[r]{Temp\\($^\circ$C)} \\
\midrule
\endfirsthead
\multicolumn{9}{c}{\tablename\ \thetable\ -- continued from previous page}\\
\toprule
Case & Precision & \makecell[r]{Median\\(ms)} & \makecell[r]{P95\\(ms)} & \makecell[r]{Thrpt\\(inf/s)} & \makecell[r]{Avg pwr\\(W)} & \makecell[r]{Energy\\(J/inf)} & \makecell[r]{Peak system RAM\\(MB)} & \makecell[r]{Temp\\($^\circ$C)} \\
\midrule
\endhead
\midrule
\multicolumn{9}{r}{\textit{continued on next page}}\\
\endfoot
\bottomrule
\endlastfoot
Burgers small @2048 & FP32 strict & 12.042 & 12.148 & 82.94 & 11.870 & 0.1431 & 3770 & 63.6 \\
Burgers small @2048 & TF32 & 12.178 & 12.318 & 81.96 & 11.919 & 0.1454 & 3788 & 64.4 \\
Burgers small @2048 & BF16 autocast & 15.966 & 16.272 & 62.46 & 11.572 & 0.1854 & 4321 & 63.8 \\
Burgers small @2048 & FP16 autocast & 16.004 & 16.330 & 62.34 & 11.129 & 0.1786 & 4453 & 62.9 \\
Burgers small @2048 & FP16 native & 12.913 & 13.101 & 77.20 & 10.867 & 0.1408 & 3840 & 62.3 \\
\midrule
Burgers base @2048 & FP32 strict & 11.895 & 12.036 & 83.92 & 11.826 & 0.1409 & 3205 & 64.7 \\
Burgers base @2048 & TF32 & 12.082 & 12.230 & 82.60 & 11.658 & 0.1411 & 3709 & 63.2 \\
Burgers base @2048 & BF16 autocast & 15.952 & 16.446 & 62.45 & 11.313 & 0.1812 & 3863 & 63.1 \\
Burgers base @2048 & FP16 autocast & 15.753 & 15.900 & 63.39 & 10.930 & 0.1724 & 3876 & 62.4 \\
Burgers base @2048 & FP16 native & 12.367 & 12.476 & 80.77 & 10.651 & 0.1319 & 3881 & 61.9 \\
\midrule
Burgers large @2048 & FP32 strict & 12.035 & 12.182 & 82.90 & 13.932 & 0.1681 & 3739 & 68.3 \\
Burgers large @2048 & TF32 & 12.317 & 12.593 & 80.96 & 13.659 & 0.1687 & 3743 & 69.2 \\
Burgers large @2048 & BF16 autocast & 15.805 & 16.019 & 63.14 & 13.387 & 0.2120 & 3868 & 69.1 \\
Burgers large @2048 & FP16 autocast & 15.647 & 15.823 & 63.81 & 12.380 & 0.1940 & 3894 & 67.0 \\
Burgers large @2048 & FP16 native & 12.510 & 12.671 & 79.75 & 12.273 & 0.1539 & 3903 & 66.5 \\
\midrule
Burgers base @512 & FP32 strict & 12.408 & 12.657 & 80.32 & 9.288 & 0.1156 & 3758 & 62.1 \\
Burgers base @512 & TF32 & 12.241 & 12.473 & 81.50 & 9.287 & 0.1140 & 3774 & 60.3 \\
Burgers base @512 & BF16 autocast & 16.045 & 16.278 & 62.19 & 9.206 & 0.1480 & 3895 & 60.3 \\
Burgers base @512 & FP16 autocast & 15.977 & 16.420 & 62.37 & 9.105 & 0.1460 & 3887 & 60.1 \\
Burgers base @512 & FP16 native & 12.080 & 12.221 & 82.63 & 9.077 & 0.1099 & 3874 & 60.2 \\
\midrule
Burgers base @1024 & FP32 strict & 12.268 & 12.407 & 81.38 & 10.065 & 0.1237 & 3745 & 62.1 \\
Burgers base @1024 & TF32 & 11.987 & 12.111 & 83.29 & 10.138 & 0.1217 & 3764 & 62.7 \\
Burgers base @1024 & BF16 autocast & 16.182 & 16.369 & 61.76 & 9.876 & 0.1601 & 3908 & 62.3 \\
Burgers base @1024 & FP16 autocast & 16.152 & 16.343 & 61.83 & 9.690 & 0.1568 & 3896 & 62.0 \\
Burgers base @1024 & FP16 native & 12.615 & 12.785 & 79.11 & 9.583 & 0.1212 & 3904 & 62.0 \\
\midrule
Burgers base @4096 & FP32 strict & 12.131 & 12.269 & 82.25 & 15.297 & 0.1860 & 3829 & 72.7 \\
Burgers base @4096 & TF32 & 12.376 & 12.520 & 80.62 & 15.226 & 0.1889 & 3836 & 74.1 \\
Burgers base @4096 & BF16 autocast & 16.135 & 16.503 & 61.81 & 14.390 & 0.2329 & 3983 & 73.3 \\
Burgers base @4096 & FP16 autocast & 16.525 & 16.695 & 60.43 & 13.436 & 0.2224 & 4002 & 71.1 \\
Burgers base @4096 & FP16 native & 12.349 & 12.475 & 80.84 & 13.236 & 0.1637 & 4008 & 70.6 \\
\midrule
Burgers base @8192 & FP32 strict & 17.106 & 18.142 & 58.08 & 18.305 & 0.3152 & 3884 & 74.3 \\
Burgers base @8192 & TF32 & 17.245 & 18.335 & 57.60 & 18.347 & 0.3185 & 3895 & 74.4 \\
Burgers base @8192 & BF16 autocast & 22.998 & 24.213 & 43.19 & 16.818 & 0.3894 & 4029 & 74.3 \\
Burgers base @8192 & FP16 autocast & 19.317 & 20.447 & 51.44 & 16.996 & 0.3304 & 4027 & 74.3 \\
Burgers base @8192 & FP16 native & 14.369 & 15.135 & 69.15 & 16.749 & 0.2422 & 4021 & 74.4 \\
\midrule
Darcy base @$85\times85$ & FP32 strict & 31.042 & 32.707 & 31.97 & 18.870 & 0.5902 & 2585 & 74.4 \\
Darcy base @$85\times85$ & TF32 & 30.775 & 32.407 & 32.25 & 18.877 & 0.5853 & 2592 & 74.5 \\
Darcy base @$85\times85$ & BF16 autocast & 42.890 & 44.693 & 23.16 & 17.100 & 0.7384 & 2700 & 74.3 \\
Darcy base @$85\times85$ & FP16 autocast & 34.657 & 36.354 & 28.66 & 17.530 & 0.6117 & 2706 & 74.3 \\
Darcy base @$85\times85$ & FP16 native & 27.023 & 28.369 & 36.75 & 17.087 & 0.4650 & 2659 & 74.3 \\
\midrule
Darcy small @$141\times141$ & FP32 strict & 84.459 & 88.363 & 11.75 & 18.582 & 1.5810 & 2837 & 74.4 \\
Darcy small @$141\times141$ & TF32 & 93.339 & 97.202 & 10.64 & 18.170 & 1.7070 & 2831 & 74.4 \\
Darcy small @$141\times141$ & BF16 autocast & 114.315 & 118.102 & 8.69 & 17.037 & 1.9598 & 2941 & 74.4 \\
Darcy small @$141\times141$ & FP16 autocast & 94.697 & 98.530 & 10.49 & 17.242 & 1.6437 & 2970 & 74.4 \\
Darcy small @$141\times141$ & FP16 native & 77.179 & 80.624 & 12.87 & 16.475 & 1.2803 & 2825 & 74.3 \\
\midrule
Darcy base @$141\times141$ & FP32 strict & 82.346 & 83.461 & 12.12 & 19.680 & 1.6244 & 3301 & 74.4 \\
Darcy base @$141\times141$ & TF32 & 90.391 & 94.140 & 10.99 & 19.118 & 1.7401 & 2900 & 74.5 \\
Darcy base @$141\times141$ & BF16 autocast & 109.403 & 113.137 & 9.08 & 17.650 & 1.9436 & 2964 & 74.4 \\
Darcy base @$141\times141$ & FP16 autocast & 91.974 & 95.587 & 10.80 & 17.839 & 1.6519 & 2977 & 74.4 \\
Darcy base @$141\times141$ & FP16 native & 72.557 & 75.595 & 13.69 & 17.223 & 1.2579 & 2859 & 74.3 \\
\midrule
Darcy large @$141\times141$ & FP32 strict & 128.583 & 132.780 & 7.72 & 18.545 & 2.4012 & 2983 & 74.4 \\
Darcy large @$141\times141$ & TF32 & 137.605 & 141.501 & 7.22 & 18.197 & 2.5202 & 2973 & 74.4 \\
Darcy large @$141\times141$ & BF16 autocast & 176.694 & 180.442 & 5.63 & 16.866 & 2.9971 & 2998 & 74.3 \\
Darcy large @$141\times141$ & FP16 autocast & 138.711 & 142.505 & 7.16 & 16.946 & 2.3653 & 3014 & 74.2 \\
Darcy large @$141\times141$ & FP16 native & 116.945 & 120.731 & 8.50 & 16.460 & 1.9369 & 2914 & 74.4 \\
\midrule
Darcy base @$211\times211$ & FP32 strict & 184.546 & 188.918 & 5.39 & 19.657 & 3.6472 & 3429 & 74.5 \\
Darcy base @$211\times211$ & TF32 & 204.890 & 208.669 & 4.86 & 19.077 & 3.9271 & 3424 & 74.4 \\
Darcy base @$211\times211$ & BF16 autocast & 245.539 & 249.546 & 4.05 & 17.717 & 4.3710 & 3442 & 74.4 \\
Darcy base @$211\times211$ & FP16 autocast & 207.361 & 211.309 & 4.80 & 17.900 & 3.7325 & 3457 & 74.3 \\
Darcy base @$211\times211$ & FP16 native & 163.113 & 166.934 & 6.09 & 17.425 & 2.8591 & 3161 & 74.3 \\
\midrule
Darcy base @$281\times281$ & FP32 strict & 332.982 & 337.989 & 2.99 & 19.470 & 6.5022 & 3768 & 74.6 \\
Darcy base @$281\times281$ & TF32 & 367.809 & 371.810 & 2.71 & 18.968 & 6.9888 & 3767 & 74.4 \\
Darcy base @$281\times281$ & BF16 autocast & 441.627 & 445.307 & 2.26 & 17.569 & 7.7726 & 3905 & 74.3 \\
Darcy base @$281\times281$ & FP16 autocast & 373.879 & 378.062 & 2.67 & 17.772 & 6.6590 & 3921 & 74.3 \\
Darcy base @$281\times281$ & FP16 native & 291.128 & 295.797 & 3.42 & 17.414 & 5.0905 & 3609 & 74.4 \\
\midrule
Darcy base @$421\times421$ & FP32 strict & 752.347 & 755.644 & 1.33 & 19.432 & 14.6491 & 5308 & 74.5 \\
Darcy base @$421\times421$ & TF32 & 830.577 & 831.691 & 1.20 & 18.880 & 15.7094 & 5299 & 74.5 \\
Darcy base @$421\times421$ & BF16 autocast & 987.975 & 988.624 & 1.01 & 17.605 & 17.4282 & 5132 & 74.4 \\
Darcy base @$421\times421$ & FP16 autocast & 838.030 & 839.119 & 1.19 & 17.812 & 14.9480 & 5152 & 74.4 \\
Darcy base @$421\times421$ & FP16 native & 658.723 & 660.924 & 1.52 & 17.334 & 11.4196 & 4362 & 74.3 \\
\midrule
Heat Exch. -- Full (10L) & FP32 strict & 61.571 & 62.224 & 16.22 & 18.663 & 1.1506 & 4452 & 74.3 \\
Heat Exch. -- Full (10L) & TF32 & 60.295 & 60.934 & 16.57 & 18.738 & 1.1311 & 4465 & 74.4 \\
Heat Exch. -- Full (10L) & BF16 autocast & 84.408 & 84.936 & 11.84 & 17.068 & 1.4417 & 4618 & 74.3 \\
Heat Exch. -- Full (10L) & FP16 autocast & 67.173 & 69.169 & 14.82 & 17.427 & 1.1756 & 4771 & 74.3 \\
Heat Exch. -- Full (10L) & FP16 native$^\ddagger$ & -- & -- & -- & -- & -- & -- & -- \\
\midrule
Heat Exch. -- Spectral-only & FP32 strict & 9.756 & 9.945 & 102.43 & 13.208 & 0.1290 & 4511 & 68.5 \\
Heat Exch. -- Spectral-only & TF32 & 10.045 & 10.161 & 99.54 & 12.286 & 0.1235 & 4535 & 65.9 \\
Heat Exch. -- Spectral-only & BF16 autocast & 12.678 & 12.855 & 78.83 & 11.679 & 0.1482 & 4626 & 64.7 \\
Heat Exch. -- Spectral-only & FP16 autocast & 12.745 & 12.994 & 78.45 & 11.444 & 0.1460 & 4621 & 63.8 \\
Heat Exch. -- Spectral-only & FP16 native$^\ddagger$ & -- & -- & -- & -- & -- & -- & -- \\
\midrule
Heat Exch. -- 2-layer & FP32 strict & 13.431 & 14.174 & 73.82 & 18.297 & 0.2478 & 4652 & 74.3 \\
Heat Exch. -- 2-layer & TF32 & 13.169 & 13.872 & 75.28 & 18.242 & 0.2423 & 4725 & 74.3 \\
Heat Exch. -- 2-layer & BF16 autocast & 18.203 & 19.181 & 54.56 & 16.521 & 0.3028 & 4966 & 74.2 \\
Heat Exch. -- 2-layer & FP16 autocast & 15.028 & 15.747 & 66.13 & 16.565 & 0.2505 & 4977 & 74.2 \\
Heat Exch. -- 2-layer & FP16 native$^\ddagger$ & -- & -- & -- & -- & -- & -- & -- \\
\end{longtable}
}

\FloatBarrier
\subsection{Kernel-Level Counter Evidence}
\label{app:sp2gno_profiling}

The Sp$^2$GNO Nsight Systems operation-class shares and the selected-kernel counters underlying Figures~\ref{fig:deployment_kernel_mix} and~\ref{fig:ncu_compute_memory} are reported in Supplementary Note~\ref{app:extended_profiling} (Tables~\ref{tab:appendix_sp2gno_nsys_full} and \ref{tab:appendix_sp2gno_ncu_extended}). Movement and materialization kernels are the largest single class in seven of the eight structured Burgers and Darcy cases, at $35\text{--}58\%$ of profiled CUDA time, and the dominant per-kernel observations on Darcy include $\texttt{CatArrayBatchedCopy}$, $\texttt{indexSelectLargeIndex}$, and $\texttt{scatter\_gather}$ kernels reaching memory throughput of $89\%$ at high per-kernel duration. The full and two-layer heat-exchanger variants have nearly identical top-kernel times in separate captures. Both retain the aggregation branch on the same fixed $k=30$ graph, and the counters report individual invocations. These observations motivate testing graph aggregation and data movement as optimization targets.

\FloatBarrier
\section*{H. Extended limitations}

\FloatBarrier
\section{Limitations}
\label{sec:limitations}

The measurement protocol of this benchmark targets batch-size-one scientific inference under near-asset constraints, where latency, energy, memory footprint, backend support, precision executability, and sustained behavior determine whether a validated checkpoint can be used as an operational request path. This corresponds to latency-critical virtual-sensing and supervisory-control settings, in which individual requests must be served without relying on request aggregation. Training cost, architecture search, online microbatching, pipelined multi-stream scheduling, distributed serving, multi-tenant scheduling, large-batch offline throughput, and cloud-cost optimization exercise different bottlenecks and lie outside the present scope. They are natural directions for extending the same benchmark interface to other deployment regimes.

Jetson energy includes module idle draw, while GH200 NVML measures the GPU
(Section~\ref{subsec:telemetry_domains}). We compare latency across platforms
and report their power domains separately. Matched idle-subtracted
measurements would be needed to quantify idle power's effect on cross-family
energy ratios.

Numerical admission requires executable, finite decoded outputs and records FP32-relative perturbation. Application acceptance additionally requires validation against physical measurements and task-specific accuracy, uncertainty and reliability criteria.

The cross-family comparisons characterize the evaluated runtime paths under
common admission, timing, telemetry and profiling conventions. Each family
contributes its archived checkpoints. Predictive errors are reported alongside
cost, without establishing a common accuracy--cost frontier
(Section~\ref{subsec:accuracy_conditioned}).

Each family is represented by one published implementation, and the platforms use different framework versions. FNO seed selection uses test error (Supplementary Note~\ref{app:data_contract}). Architectural
mechanisms and software maturity contribute jointly to the measurements.
At Darcy $141\times141$, the largest graph-path kernel copies concatenated
tensors. The wavelet compiler failure occurs in a third-party padding helper.
These observations identify implementation-specific optimization targets.
The profiles measure current cost, without establishing the minimum cost
achievable by alternative implementations. The spectral path already uses
vendor-library transform kernels.

A companion study applies the same admission, timing, telemetry, and mechanism conventions to spike-sparse operator paths~\cite{yoo2026spikesparsity}, and a second companion study develops the architectural design of the graph operator used for the irregular-mesh sparse-to-dense sensing task discussed in Section~\ref{sec:application}~\cite{howes2026virso}. The present work extends the shared runtime-path and measurement conventions to cross-family compiler/precision admission, structured-grid evaluation and a cross-platform exploratory comparison.

Additional measurement limits concern thermal behavior, memory and device variability. The larger workloads reach a temperature plateau near $74^\circ$C, but a plateau alone does not demonstrate thermal throttling. Sensor-specific traces, clocks, thermal trips, ambient/fan conditions and power/current-limit events are needed to distinguish cooling equilibrium from a governor constraint. At Darcy $421^2$, the graph path has peak PyTorch CUDA allocation $1{,}954.36$~MiB and separately measured system RAM $5{,}308$~MB. The experiment completed. These peak values do not determine the remaining allocation headroom. One device per platform was measured, so device-to-device variability is not characterized.

The precision results apply to the whole-path policy declared in Section~\ref{subsec:runtime_configurations}. Hand-partitioned mixed-precision schedules that retain transform or filter-bank stages in FP32 while reducing precision elsewhere would change the admissibility pattern of Table~\ref{tab:precision_executability}. Such schedules can be specified in a broader common policy with operator-specific exclusions. They lie outside the original uniform whole-path sweep; Supplementary Note~\ref{app:wno_minimal_followup} reports two selective WNO numerical checks and the matched cost measurement for the final-block intervention.

Backend coverage is defined by the tested software stack. PyTorch~\cite{paszke2019pytorch} eager, TorchScript, TF32, autocast modes, and native FP16 provide a reproducible baseline for the measured stack. The ONNX~\cite{onnxruntime}/TensorRT~\cite{nvidia_tensorrt} and \texttt{torch.compile} paths were probed under the same admission criterion and are reported in Section~\ref{sec:reach} and Supplementary Note~\ref{app:backend_admission}: only the unmodified branch--trunk path reached TensorRT in that probe. The real-GEMM FNO rewrite also reached TensorRT, and Sp$^2$GNO reached ONNX Runtime CUDA. That probe covers one toolchain version at FP32 and two operating points, so it establishes which paths are reachable rather than a full backend-conditioned envelope. Reduced-precision and INT8 TensorRT builds were not evaluated. CUDA graph capture, custom fused kernels, vendor libraries, CPU-only execution, FPGAs~\cite{xu2025edgeaifpga,zhang2025hydrogenfpga}, AMD accelerators, and neural accelerators each define further distinct request paths whose deployment envelopes cannot be inferred from the numbers reported here.


\clearpage
\section{Follow-up numerical and runtime checks}
\label{app:minimal_followup}
These additional checks retain the source checkpoints and are reported separately from the original measurement campaigns. Raw records, scripts and artifact hashes are retained with the supplementary measurement inventory. 

\subsection{WNO failure localization}
\label{app:wno_minimal_followup}
At Darcy $141^2$, the retained WNO checkpoint was evaluated on $200$ inputs at batch one. For sample~0 under FP16 autocast, the first non-finite output occurs in \texttt{conv.3.mul2d}, the final wavelet block's coarse-coefficient contraction. Both recorded operands are finite. Replaying them in float64 gives values from $-305{,}101$ to $305{,}643$: $28$ entries exceed the binary16 finite range ($65{,}504$), exactly matching the $28$ observed infinities. Subsequent reconstruction propagates non-finite values to the decoded field. The traced failure is coefficient overflow.

Native FP16 first fails because FP32 coordinates reach FP16 \texttt{fc0} weights. Repairing coordinate dtype exposes FP32 dynamically constructed DWT filters; repairing both dtypes allows execution but leaves all $200$ outputs non-finite. In contrast, retaining the original FP32 checkpoint and disabling FP16 autocast around the final wavelet block, with its input promoted to FP32, restores finite fields on the entire bank. Its output is retained in FP32 through the local branch addition. Table~\ref{tab:wno_minimal_followup} also reports the intervention retaining all four wavelet blocks in FP32. The numerical checks in this table precede the matched sustained measurements below. The final-block intervention is measured in Table~\ref{tab:wno_repair_cost}; the all-block intervention remains a numerical check only.

\begin{table}[!htbp]
\centering\small
\caption{WNO follow-up on $200$ Darcy inputs. Finiteness requires every decoded field entry to be finite. Differences and errors are means of per-sample relative $L_2$ norms.}
\label{tab:wno_minimal_followup}
\begin{tabularx}{\linewidth}{@{}Xrrr@{}}
\toprule
Policy / intervention & Finite fields & Difference vs FP32 & Error vs truth \\
\midrule
Strict FP32 & $200/200$ & $0$ & $0.052230$ \\
BF16 autocast & $200/200$ & $0.020535$ & $0.055154$ \\
FP16 autocast & $0/200$ & undefined & undefined \\
Native FP16, coordinates and filters repaired & $0/200$ & undefined & undefined \\
FP16 autocast, final wavelet block FP32 & $200/200$ & $0.001624$ & $0.052193$ \\
FP16 autocast, all wavelet blocks FP32 & $200/200$ & $0.000425$ & $0.052211$ \\
\bottomrule
\end{tabularx}
\end{table}

\subsection{Matched cost of the recovered WNO path}
\label{app:wno_repair_cost}
Strict FP32, BF16 autocast and FP16 autocast with only the final wavelet block retained in FP32 were measured together on the same Darcy $141^2$ checkpoint. Each path uses the same $200$ device-resident inputs, cycled in bank order at batch size one, and returns decoded physical-space fields. Numerical checks cover all $200$ fields before timing in each fresh process. A separate strict-FP32 pass over this bank supplies the common numerical reference; small differences between fresh FP32 processes are retained in the table. Errors and differences are means of per-sample relative $L_2$ norms computed in float64 with a $10^{-12}$ denominator floor.

Each of the nine runs uses $20$~s warmup and a $120$~s synchronized measurement window, four CPU threads, the default CUDA caching allocator, MAXN\_SUPER mode and pinned CPU/GPU clocks verified before each run. TF32 is disabled. The three blocks use the orders FP32/BF16/repaired, BF16/repaired/FP32 and repaired/FP32/BF16, with $10$~s between fresh processes. Diagnostic hooks and intermediate logging are absent from the timed path. The repair disables autocast only around the final wavelet block, promotes its input to FP32 and preserves its FP32 output through the local addition; all remaining eligible operations retain FP16 autocast.

\begin{table}[!htbp]
\centering\small
\caption{Matched sustained WNO cost after numerical recovery, Darcy $141^2$, $R=3$. Each run passes all $200$ whole-field finiteness checks. Numerical quantities average the three bank-wise means; latency averages the three run medians, and energy averages the three per-run power/throughput ratios.}
\label{tab:wno_repair_cost}
\setlength{\tabcolsep}{3pt}
\begin{tabularx}{\linewidth}{@{}Xrrrrr@{}}
\toprule
Path & \makecell{Finite\\fields} & \makecell{Difference\\vs FP32} & \makecell{Error\\vs truth} & \makecell{Median\\(ms)} & \makecell{Energy\\(J/field)} \\
\midrule
Strict FP32 & $200/200$ & $2.50\times10^{-7}$ & $0.052230$ & $66.203$ & $0.5986$ \\
BF16 autocast & $200/200$ & $0.020535$ & $0.055154$ & $61.489$ & $0.5374$ \\
FP16 autocast, final wavelet block FP32 & $200/200$ & $0.001624$ & $0.052193$ & $64.983$ & $0.5705$ \\
\bottomrule
\end{tabularx}
\end{table}

Module power is sampled from \texttt{VDD\_IN} at $100$~ms. Only samples whose host timestamps fall inside the measurement window enter the mean. Per-run energy is that mean power divided by full-loop throughput. These new measurements compare the three paths within this campaign; they are not pooled with the original WNO timing or telemetry rows.

The three mean module powers are $9.030$, $8.731$ and $8.767$~W for FP32, BF16 and the recovered FP16 path, respectively. The corresponding latency CVs across repetitions are $0.85\%$, $2.55\%$ and $1.82\%$.

\subsection{Inductor with a compatible Triton installation}
\label{app:inductor_minimal_followup}
The original NVIDIA PyTorch build is retained. Its upstream commit \texttt{872d972e41} pins Triton revision \texttt{dedb7bdf}\allowbreak\texttt{339a3546}\allowbreak\texttt{896d4820}\allowbreak\texttt{366ca562}\allowbreak\texttt{c586bfa0}. That unmodified revision was built as an aarch64 Triton~3.0.0 wheel, with the optional Proton profiler disabled, and installed in an isolated directory. A generated-kernel sanity check precedes checkpoint comparisons. Settings are default Inductor, \texttt{dynamic=False}, \texttt{fullgraph=False}, \texttt{suppress\_errors=False}, evaluation mode, \texttt{no\_grad}, one CPU thread, and matmul/cuDNN TF32 disabled.

Each checkpoint case runs in a fresh process. After bank-wise numerical checks, sample~0 is timed in three within-process blocks ordered eager/Inductor, Inductor/eager, eager/Inductor, with $30$ warmup and $100$ timed synchronized calls per path per block. Tables report means of the three medians. Compilation, loading and staging are excluded; decoding is included. Repetition denotes timing blocks within one process. All checked decoded fields are finite; relative norms use float64 and a $10^{-12}$ denominator floor.

\begin{table}[!htbp]
\centering\small
\caption{Matched FP32 eager/Inductor follow-up. Times are milliseconds; $n$ is the numerical-check bank size and $\Delta$ is the mean difference from eager. WNO uses graph breaks and eager fallbacks.}
\label{tab:inductor_minimal_followup}
\setlength{\tabcolsep}{4pt}
\begin{tabular}{@{}llrrrrr@{}}
\toprule
Model & Task & $n$ & Eager & Inductor & Eager/Inductor & Mean $\Delta$ \\
\midrule
FNO & Burgers & 8 & 4.877 & 5.468 & $0.89\times$ & $1.09\times10^{-7}$ \\
FNO & Darcy & 200 & 9.328 & 11.183 & $0.83\times$ & $5.84\times10^{-8}$ \\
DeepONet & Burgers & 8 & 2.508 & 1.743 & $1.44\times$ & $1.81\times10^{-7}$ \\
DeepONet & Darcy & 8 & 9.149 & 8.299 & $1.10\times$ & $7.28\times10^{-8}$ \\
WNO & Burgers & 205 & 49.887 & 61.693 & $0.81\times$ & $0$ \\
WNO & Darcy & 200 & 72.255 & 64.584 & $1.12\times$ & $2.63\times10^{-7}$ \\
Sp$^2$GNO & Burgers & 205 & 12.512 & 6.356 & $1.97\times$ & $1.55\times10^{-7}$ \\
Sp$^2$GNO & Darcy & 200 & 94.401 & 35.317 & $2.67\times$ & $3.54\times10^{-7}$ \\
Real FNO & Darcy & 200 & 16.245 & 15.226 & $1.07\times$ & $6.25\times10^{-8}$ \\
\bottomrule
\end{tabular}
\end{table}

FNO, DeepONet, Sp$^2$GNO and real FNO each capture one Dynamo graph and generate kernels; external library calls, including complex transforms, remain part of execution. WNO captures $65$ graphs on Burgers and $55$ on Darcy, with wavelet-helper graph breaks and cache-limit eager fallback. These timings describe the hybrid compiled/eager path. The Sp$^2$GNO Burgers process emits an NvMap allocation warning but completes numerical checks and timing; the warning is retained in its log.

A further process compares six Fourier paths on the same $200$ raw Darcy inputs and checkpoint, with input normalization and output decoding included. Three interleaved blocks use the same warmup, call count and device-synchronized host timer. TensorRT reuses its preallocated output buffer and a dedicated non-default CUDA stream with explicit input/output dependencies. The existing engine retains its device-compatibility warning; it was not rebuilt for this check. All $200$ outputs per path are finite. Compilation and numerical checks precede timing, and the results are separate from the historical sustained $1.23\times$ comparison.

\begin{table}[!htbp]
\centering\small
\caption{Matched short-run Fourier comparison at Darcy $141^2$. Differences use the same complex-eager FP32 reference for all six paths.}
\label{tab:fourier_minimal_followup}
\begin{tabular}{@{}lrrr@{}}
\toprule
Path & Median (ms) & Mean difference & Maximum difference \\
\midrule
Complex eager & 9.286 & $0$ & $0$ \\
Complex TorchScript & 8.764 & $3.63\times10^{-8}$ & $3.98\times10^{-8}$ \\
Complex Inductor & 11.103 & $5.84\times10^{-8}$ & $6.41\times10^{-8}$ \\
Real eager & 16.212 & $9.04\times10^{-8}$ & $1.48\times10^{-7}$ \\
Real Inductor & 15.185 & $9.27\times10^{-8}$ & $1.52\times10^{-7}$ \\
Real TensorRT, TF32 off & 6.656 & $1.15\times10^{-7}$ & $1.80\times10^{-7}$ \\
\bottomrule
\end{tabular}
\end{table}

\subsection{Order-balanced allocator replication}
\label{app:allocator_minimal_followup}
Two subsequent sessions use the same full heat-exchanger checkpoint, cached sample~0, strict FP32 and split-size setting ($64$~MiB), with pinned clocks. Each run starts a fresh process, uses $20$~s warmup and at least $120$~s continuous inference. Session~1 orders caching on/off/off/on; session~2 orders off/on/on/off. There are at least $20$~s between runs and an additional $60$~s between sessions. Both sessions use the same device boot. No compiler build or other benchmark runs concurrently.

\begin{table}[!htbp]
\centering\small
\caption{Order-balanced allocator follow-up. Entries are means of the two run medians per arm within each session; these are not pooled with the original campaign.}
\label{tab:allocator_minimal_followup}
\begin{tabular}{@{}lrrr@{}}
\toprule
Session & Cache on (ms) & Cache off (ms) & Off/on \\
\midrule
1 & 68.967 & 406.602 & $5.896\times$ \\
2 & 69.002 & 406.006 & $5.884\times$ \\
\bottomrule
\end{tabular}
\end{table}

Across four runs per arm, enabled-cache medians span $68.959$--$69.030$~ms and disabled-cache medians $404.110$--$409.095$~ms. Observed requests above $100$~ms number $0/6{,}950$ and $1{,}192/1{,}192$, respectively, on the repeated cached input. All saved final predictions are finite, with maximum relative differences $3.0\times10^{-7}$ overall and $6.2\times10^{-7}$ channelwise against the first enabled run. Only the final prediction of each process was checked. Module energy spans $1.179$--$1.194$~J with caching and $4.056$--$4.079$~J without caching.

Separate Nsight Systems traces cover ten warmed requests per arm. Enabled caching incurs no \texttt{cudaMalloc} and \texttt{cudaFree} calls; disabled caching incurs $3{,}780$/$3{,}680$ calls, with total API durations $2.397$/$1.274$~s. Both arms launch $3{,}220$ kernels. API durations include waiting and profiling overhead, so these traces establish repeated allocation/free activity but are not an additive decomposition of unprofiled latency. Avoiding repeated allocation and synchronization is the documented purpose of the CUDA caching allocator~\cite{pytorch25allocator}.

\end{document}